\pdfoutput=1
\ifdefined\reviewdraft
  \def\smashlayoutopt{onecolumn}
\else
  \def\smashlayoutopt{twocolumn}
\fi
\documentclass[\smashlayoutopt,10pt]{article}

\usepackage[textwidth=6.75in,textheight=9.0in,columnsep=0.25in,top=1.0in,left=0.875in]{geometry}
\usepackage[expansion=false]{microtype}
\usepackage{graphicx}
\usepackage{booktabs}
\usepackage{array}
\usepackage{amsmath,amssymb,amsthm}
\usepackage{mathtools}
\usepackage[hidelinks]{hyperref}
\usepackage{xcolor}
\usepackage[numbers,sort&compress]{natbib}
\ifdefined\reviewdraft
  \usepackage[mathlines]{lineno}
  
\fi

\DeclareTextSymbolDefault{\textsection}{OMS}
\DeclareTextSymbolDefault{\textbullet}{OMS}
\DeclareFontFamily{TS1}{cmr}{}
\DeclareFontShape{TS1}{cmr}{m}{n}{<->ssub*lmr/m/n}{}
\DeclareFontShape{TS1}{cmr}{m}{it}{<->ssub*lmr/m/it}{}
\DeclareFontShape{TS1}{cmr}{bx}{n}{<->ssub*lmr/bx/n}{}
\DeclareFontShape{TS1}{cmr}{m}{sc}{<->ssub*lmr/m/sc}{}
\DeclareFontShape{OT1}{cmr}{bx}{sc}{<->ssub*cmr/bx/n}{}
\DeclareFontShape{OT1}{cmr}{m}{scit}{<->ssub*cmr/m/it}{}

\let\olditemize\itemize
\def\itemize{\olditemize\setlength{\itemsep}{1pt}\setlength{\parskip}{0pt}\setlength{\parsep}{0pt}}
\let\oldenumerate\enumerate
\def\enumerate{\oldenumerate\setlength{\itemsep}{1pt}\setlength{\parskip}{0pt}\setlength{\parsep}{0pt}}

\newtheorem{definition}{Definition}
\newtheorem{invariant}{System Invariant}

\newcommand{\sysname}{\textsc{SMASH}}
\newcommand{\Hgraph}{\mathcal{H}}
\newcommand{\Egraph}{\mathcal{E}}
\newcommand{\Mgraph}{\mathcal{M}}
\newcommand{\Dgraph}{\mathcal{D}}
\newcommand{\Cl}{\mathsf{Cl}}
\newcommand{\req}{\xrightarrow{\mathsf{req}}}

\newcolumntype{L}[1]{>{\raggedright\arraybackslash}p{#1}}
\newcommand{\blfootnote}[1]{%
  \begingroup
  \begin{NoHyper}%
  \renewcommand\thefootnote{}\footnote{#1}%
  \addtocounter{footnote}{-1}%
  \end{NoHyper}%
  \endgroup
}
\newif\ifanonymous
\anonymousfalse 
\ifanonymous
  \newcommand{\coderepo}{\emph{[anonymized repository URL]}}
  \newcommand{\authorblock}{Anonymous Authors\\[4pt]{\small Code, proofs, and artifacts: \coderepo}}
\else
  \newcommand{\coderepo}{\url{https://github.com/buildsense-ai/SMASH}}
  \newcommand{\authorblock}{Yi Lin$^{1,2,*}$\quad Guanye Li$^{1,3,*}$\quad Hanyuan Zhu$^{1,\dagger}$\quad Kuai Fang$^{1}$\\[4pt]{\normalsize $^{1}$GauzMem\qquad $^{2}$Xidian University\qquad $^{3}$Sun Yat-sen University}\\[4pt]{\small Code, proofs, and artifacts: \coderepo}}
\fi

\title{\textbf{SMASH: Structured Memory from Agent Session Hypergraphs}}
\author{\authorblock}
\date{}

\begin{document}
\maketitle
\ifanonymous\else
  \blfootnote{\raggedright $^*$Equal contribution: Yi Lin (\texttt{linyi500105@gmail.com}), Guanye Li (\texttt{hi@pi-dal.com}).}%
  \blfootnote{\raggedright $^\dagger$Corresponding author: Hanyuan Zhu (\texttt{hanyuan@gauzmem.com}).}%
\fi\par
\ifdefined\reviewdraft\linenumbers\fi

\begin{abstract}
Large language model (LLM) agents increasingly rely on past experience to guide present decisions. However, observations critical to a past decision may be difficult to retrieve, and subsequent changes may invalidate the conditions under which that decision was made. Agent interaction logs offer a natural structure for addressing both challenges. We introduce \sysname\ (\textbf{S}tructured \textbf{M}emory from \textbf{A}gent \textbf{S}ession \textbf{H}ypergraphs), which layers intra-session execution hyperedges and cross-session dependency links directly above unmodified session logs without external embeddings. Within sessions, \sysname\ traces invocation hyperedges backward across compaction checkpoints to recover decision-relevant observations while distinguishing prior observations from concurrently issued tool calls. Across sessions, \sysname\ distinguishes read-time disclosure from task-scoped write authorization, withholding unsupported conclusions and blocking writes linked to invalidated procedures regardless of tool-call order---a guarantee mechanized in Lean~4 under fixed dependencies and call attribution.

We evaluate the two mechanisms separately across benchmarks and jointly in controlled simulations, as existing benchmarks rarely combine context compaction during tool execution with cross-session state changes. On simulated compacted code-localization sessions (\texttt{Repo-Compacted-SWE}), execution-hyperedge traversal improves localization F1 by 12.56 percentage points over a checkpointed dataflow graph (47.39\% vs.\ 34.83\%). Across dependency enforcement evaluations, dependency-closure enforcement raises accuracy on \texttt{MEME v1.1} from 50.73\% with row-level storage to 88.45\%, task-scoped guarding cuts unsafe writes from 25/48 under call-scoped guarding to 0/48 in controlled replanning with gold dependencies (11--14/48 under frozen automated extraction), and the coupled system reaches 91.7\% conformance (88/96) with zero unsafe writes on simulated \texttt{Diary-Compacted-Guard}. These findings demonstrate how preserving interaction structure helps LLM agents recover the context of past decisions and determine when that experience remains applicable.
\end{abstract}

\section{Introduction}
\label{sec:intro}

A fundamental aspect of intelligence is the ability to draw on past experience to guide present decisions.
Large language model (LLM) agents accumulate such experience through sustained interactions with users, tools, and external environments \citep{Yao2023,Park2023,Packer2023,Wang2024}.
As interaction histories grow across sessions, a central challenge is determining which past experiences remain applicable to a current task \citep{Wu2025,Tavakoli2026,He2026}.
A summary may omit a condition that made an earlier action appropriate \citep{Bao2026,Xiao2026}, while subsequent interactions may alter or invalidate that condition \citep{Chao2026,Jung2026,Shen2026}.
Reliable experience reuse therefore requires agents to recover the conditions behind a prior decision and to constrain subsequent actions when those conditions no longer hold.

Existing approaches to agent memory primarily organize and retrieve experience through textual content and semantic or temporal associations.
Experience-distillation methods and skill libraries consolidate past interactions into reusable abstractions \citep{Shinn2023,Zhao2024,Wang2025a,Liang2026,Tang2026,Si2026}, but may omit critical conditions embedded in tool responses.
Retrieval-augmented generation and graph-based memory expand access to historical evidence \citep{Edge2024,Gutierrez2025,Xu2025,Yan2025,Latimer2025}, while recent execution-provenance approaches further exploit resource access and explicit value reuse across tool calls \citep{Wang2026a}.
However, an observation may inform a decision without appearing in subsequent tool arguments, and retrieving nearby turns can pull in unrelated calls issued in parallel.
Retrieving relevant evidence also leaves open its continued validity: temporal and soft-revocation mechanisms can update individual records while leaving dependent procedures accessible \citep{Rasmussen2025,Shen2026}.
Dependency-aware systems track justifications across stored verdicts and plans \citep{Doyle1979,Wang2026b,Chen2026}; however, even when dependencies are correctly identified, an individually valid action may constitute an unsafe step in a procedure whose other prerequisites have failed.

Our key observation is that the structure inherent in agent interactions provides a basis for both recovering past decision contexts and constraining subsequent actions.
Each model invocation naturally defines a directed hyperedge connecting the observations available to the model with the outputs generated together, while compaction checkpoints link summaries back to earlier turns.
These relationships can be recovered without additional model or embedding calls from unmodified session logs that preserve invocation boundaries and prompt contents, even when inputs and outputs share little textual similarity (whereas embeddings score semantic similarity rather than prompt-window visibility).
Across sessions, these source records can be further linked through explicit or extracted dependencies, allowing subsequent changes to be traced to the conclusions and procedures they affect.
Recovering the wrong context can therefore leave necessary dependencies undiscovered or cause unrelated failures to block otherwise valid actions.
Crucially, a record may remain valid for inspection while no longer providing sufficient justification for an action within the current task.

Building on this insight, we introduce \sysname\ (\textbf{S}tructured \textbf{M}emory from \textbf{A}gent \textbf{S}ession \textbf{H}ypergraphs), which organizes unmodified session logs through intra-session execution hyperedges and cross-session dependency links.
Within sessions, \sysname\ traverses execution hyperedges backward across compaction checkpoints to recover decision-relevant observations and isolate concurrent tool calls; a separate verification branch selectively examines candidate evidence against the original records.
Across sessions, \sysname\ propagates invalidations through recorded dependencies, withholding unsupported conclusions at read time and blocking writes associated with invalidated procedures throughout task execution.
Section~\ref{sec:running_example} illustrates these mechanisms through a database recovery scenario (Figure~\ref{fig:overview}).

Our work advances the study of agent memory in three complementary ways.
\begin{enumerate}
    \item \textbf{Session hypergraph representation (\S\ref{sec:problem}, \S\ref{sec:arch_index}, \S\ref{sec:eval_index}).} We formalize a source-anchored representation that preserves model invocation boundaries, compaction checkpoints, and cross-session dependencies over immutable session logs. Its execution structure and deterministic routing indices are constructed mechanically without model or embedding calls.
    \item \textbf{Compaction-resilient decision-context recovery (\S\ref{sec:arch_retrieve}, \S\ref{sec:eval_exec}).} We develop a backward traversal over execution hyperedges that recovers decision-relevant evidence without relying on argument overlap and isolates concurrent siblings across compaction checkpoints. On simulated compacted coding sessions (\texttt{Repo-Compacted-SWE}), this representation improves localization F1 by 12.56 percentage points over a checkpointed call-and-file dataflow graph (47.39\% vs.\ 34.83\%).
    \item \textbf{Dependency-aware enforcement (\S\ref{sec:arch_inject}, \S\ref{sec:eval_inject}, Appendix~\ref{app:formal}).} We distinguish read-time memory disclosure from task-scoped write authorization and formally establish order-independent write protection in Lean~4 \citep{deMoura2021} under fixed dependencies and call attribution. Dependency-closure enforcement raises accuracy on \texttt{MEME v1.1} \citep{Jung2026} from 50.73\% with row-level storage to 88.45\%. In controlled replanning tests with gold dependencies, task-scoped guarding cuts unsafe writes from 25/48 under call-scoped guarding to 0/48, while 11--14/48 cases remain unsafe under frozen automated extraction.
\end{enumerate}

\section{The Session Hypergraph Model \texorpdfstring{$\Hgraph = (\Mgraph_0, \Egraph, \Dgraph)$}{H = (M0, E, D)}}
\label{sec:problem}

\subsection{Motivating Example: Database Recovery Under Missing Context and Stale Support}
\label{sec:running_example}

Before formalizing \sysname's hypergraph model, we ground both context recovery and dependency enforcement in a concrete database recovery scenario (Figure~\ref{fig:overview}).
Suppose an operations agent is asked to restore database \texttt{inventory-db-us} to its latest healthy snapshot.
In an earlier session, the agent inspected the cluster, received a tool warning (\texttt{WAL archiving: frozen}) alongside other prompt context, emitted a batch of tool calls, and recorded a diary entry $d$ noting ``restore worked,'' together with a restore runbook ($e_1$) requiring a replication-lag check ($e_4$) and a snapshot reference ($e_2$ \texttt{snap-0815}, later corrected by $e_3$ \texttt{snap-1029}).
Later, the backing log record of the lag check ($e_5$) was revoked.
Relying on the diary entry alone now fails along two lanes:

\begin{figure*}[!t]
\centering
\includegraphics[width=\textwidth]{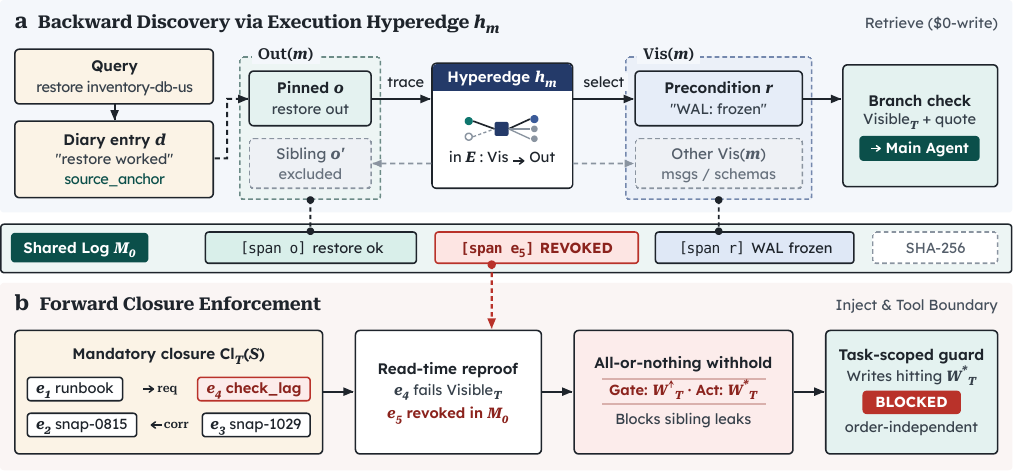}
\caption{\textbf{Session Hypergraph Discovery and Closure Withholding Over Shared Source Anchors.} \textbf{a},~Starting from diary entry $d$'s pinned \texttt{source\_anchor}, backward traversal enters the producing execution hyperedge $h_m=(\mathsf{Vis}(m)\to\mathsf{Out}(m))$ in $\Egraph$, excludes parallel sibling outputs $o'\in\mathsf{Out}(m)$, and recovers the surface-dissimilar precondition $r\in\mathsf{Vis}(m)$. \textbf{b},~At context-delivery and tool boundaries, $\mathsf{Visible}_T$ verifies source anchors against $\Mgraph_0$, withholds any failing dependency closure $\Cl_T(S)$ across disclosure and count gates ($W^{\uparrow}_T$), and blocks dependent write calls via the task-scoped guard $W^*_T \supseteq W^{\uparrow}_T$. Sections~\ref{sec:eval_exec}--\ref{sec:eval_inject} evaluate each mechanism across unmodified public benchmarks (\texttt{AppWorld} one-hop $F_\Egraph$, \texttt{MEME v1.1}, \texttt{STALE}), official-\texttt{git diff}-scored simulated compacted sessions (\texttt{Compacted-SWE}, \texttt{Repo-Compacted-SWE}), and controlled fault-injection mechanism litmus tests (\texttt{SMASH-Conformance}, \texttt{Diary-Compacted-Guard}).}
\label{fig:overview}
\end{figure*}

\begin{itemize}
    \item \textbf{Discovery lane (Figure~\ref{fig:overview}a):} Content search for ``restore \texttt{inventory-db-us}'' matches diary entry $d$, but misses the earlier \texttt{WAL archiving: frozen} output because it shares almost no wording with the query. Following $d$'s \texttt{source\_anchor} to the pinned output $o \in \mathsf{Out}(m)$ enters the producing execution hyperedge $h_m=(\mathsf{Vis}(m)\to\mathsf{Out}(m))$ in $\Egraph$. Tracing backward recovers the visible precondition $r \in \mathsf{Vis}(m)$ while excluding parallel sibling outputs $o' \in \mathsf{Out}(m)$ from the same turn and unrelated prompt history, and the branch check returns a $\mathsf{Visible}_T$-verified quote to the main agent.
    \item \textbf{Enforcement lane (Figure~\ref{fig:overview}b):} Even when retrieval surfaces the coupled records---runbook $e_1$ requiring both \texttt{check\_lag} ($e_4$) and the snapshot reference ($e_1 \req e_2 \xleftarrow{\mathsf{corr}} e_3$)---read-time reproof detects that $e_4$ fails $\mathsf{Visible}_T$ because its backing source $e_5$ was revoked. Dropping $e_4$ individually would still leave $e_1$ in context; instead, \sysname\ withholds the entire mandatory closure $\Cl_T(S)$ across disclosure and count gates ($W^{\uparrow}_T$) as well as sibling cross-track candidates, and the task-scoped write guard ($W^*_T$) blocks dependent write calls regardless of execution order.
\end{itemize}
Together, these two failure lanes motivate a memory structure that preserves both intra-session invocation boundaries and cross-session dependency links over unmodified logs, which we formalize next.

\subsection{Formal Representation}
\label{sec:cost_frame}

Every read executes within a tenant or agent isolation scope $\sigma$ under an immutable snapshot $T$.
We formalize the agent's memory as a layered hypergraph-and-dependency structure $\Hgraph = (\Mgraph_0, \Egraph, \Dgraph)$---termed a \emph{session hypergraph} for brevity because $\Egraph$'s multi-way call hyperedges generalize flat turn graphs---that layers an intra-session execution hypergraph ($\Egraph$) and a cross-session dependency graph ($\Dgraph$) strictly one-way above an append-only raw session log ($\Mgraph_0$), as summarized in Table~\ref{tab:link_kinds}. To serve faithful retrieval and enforcement rather than lossy write-time distillation, every vertex anchors to an immutable byte span in $\Mgraph_0$ and every relation belongs to a fixed, small set of execution or dependency kinds---avoiding the write-time detail loss and low-precision pairwise over-linking observed in \S\ref{sec:eval_index} as well as unanchored entity-co-occurrence joins.

\begin{definition}[Append-Only Raw Session Log $\Mgraph_0$]
\label{def:m0}
$\Mgraph_0$ is an append-only sequence of canonical message and tool records extracted mechanically from raw session logs at \$0 write-time model cost (after standard idempotent secret redaction). Every derived node or edge in $\Hgraph$ carries an immutable source anchor $\alpha = (\mathsf{doc\_id}, [b_{\text{start}}, b_{\text{end}}), \mathsf{sha256})$ pointing to its exact byte span in $\Mgraph_0$. Derived views never overwrite $\Mgraph_0$ or replace raw text as the authoritative source record.
\end{definition}

\begin{definition}[Intra-Session Execution Hypergraph $\Egraph$ and Compaction Checkpoints]
\label{def:hypergraph}
Within a session, $\Egraph = (V_\Egraph, H_\Egraph, F_\Egraph, C_\Egraph)$ is a model-free directed hypergraph:
\begin{itemize}
    \item \textbf{Vertices ($V_\Egraph$):} immutable user/assistant messages, tool calls, tool returns, tool schemas, and compaction checkpoints, each carrying an $\Mgraph_0$ source anchor $\alpha$ linking $\Dgraph$ entries and read receipts to $v \in V_\Egraph$.
    \item \textbf{Invocation hyperedges ($H_\Egraph$):} each logged model invocation $m$ induces $h_m = (\mathsf{Vis}(m) \to \mathsf{Out}(m)) \in H_\Egraph$ from the exact prompt-visible set $\mathsf{Vis}(m) \subseteq V_\Egraph$ to the non-empty batch of co-emitted outputs $\mathsf{Out}(m) \subseteq V_\Egraph$.
    \item \textbf{Tool-return links ($F_\Egraph$):} each paired tool call $c \in \mathsf{Out}(m)$ links $1{:}1$ to its return $r_c \in V_\Egraph$ via $(c \to r_c) \in F_\Egraph$.
    \item \textbf{Compaction ancestry ($C_\Egraph$):} each compaction checkpoint $\mathsf{cp} \in V_\Egraph$ records its summary span, covered-subgraph digest, and frontier links $(f \to \mathsf{cp}) \in C_\Egraph$ so post-compaction calls $m'$ see only the summary in $\mathsf{Vis}(m')$ while traversal along $C_\Egraph$ re-enters pre-compaction turns without summary loss.
\end{itemize}
Every vertex carries an append-only step ordinal $\mathsf{pos}(v)$ with unique output ownership and strict causal ordering---$\mathsf{pos}(v) < \mathsf{emitPos}(m) = \mathsf{pos}(o)$ for $v \in \mathsf{Vis}(m), o \in \mathsf{Out}(m)$, $\mathsf{pos}(c) < \mathsf{pos}(r_c)$, and $\mathsf{pos}(f) < \mathsf{pos}(\mathsf{cp})$---implying acyclicity and parallel-sibling non-visibility $o' \notin \mathsf{Vis}(m)$ (\path{formal/SmashFormal/Hypergraph.lean}).
\end{definition}

\noindent\textbf{Remark (Incidence-graph encoding and relational storage).}
Every invocation hyperedge $h_m \in H_\Egraph$ admits an isomorphic bipartite Levi incidence digraph $\mathsf{Vis}(m){\to}m{\to}\mathsf{Out}(m)$ with an explicit call vertex $m$ (paired with $F_\Egraph$ and $C_\Egraph$), which our PostgreSQL engine (\texttt{pgstore/}) materializes directly as three relational tables. Our claim is representational rather than notational: standard agent-memory graphs collapse multi-way calls into call-blind pairwise projections over $V_\Egraph$ (sequential turn/clique edges, argument dataflow, or entity co-occurrence), whereas reifying model-call boundaries and compaction frontiers simultaneously isolates parallel siblings and recovers zero-argument-overlap preconditions (\S\ref{sec:eval_exec}).

\begin{definition}[Cross-Session Dependency Graph $\Dgraph$ and Mandatory Closure $\Cl_T(S)$]
\label{def:closure}
$\Dgraph = (V_\Dgraph, E_\Dgraph)$ encompasses both a chronological hierarchical session index---the \textbf{Diary} (\texttt{L2} session overviews $\to$ \texttt{L1} episode entries)---and atomic state, rule, or hypothesis records (latest-state \emph{pins}, single-record \texttt{slot-edges} claims, and post-episode hypotheses), each identified by a pinned revision coordinate $(\mathsf{doc}(u), \mathsf{rev}(u), \mathsf{eid}(u))$ (document container, revision, and stable entity or topic identifier) and an $\Mgraph_0$ source anchor (with model-generated summaries marked \texttt{draft}), connected by typed directed edges and scannable across sessions by keyword or tag at query time.
Diary entries---including diary entry $d$ of \S\ref{sec:running_example}, which is one \texttt{L1} entry---serve only as routing entry points: they indicate \emph{where} relevant experience lies, never \emph{what} holds, and any conclusion drawn from them is resolved through their source anchors into $\Mgraph_0$ (and, for tool records, into $\Egraph$) before use.
Edges partition into mandatory-disclosure relations $L_{\mathsf{mand}} = L_{\mathsf{req}} \cup L_{\mathsf{corr}} \cup L_{\mathsf{supp}}$ (\texttt{requires}, \texttt{corrects}, \texttt{supplements}) and weak exploratory links $L_{\mathsf{weak}}$ (\texttt{continues}, \texttt{related}).
Unlike the multi-way execution hyperedges $h_m$ in $\Egraph$, edges in $E_\Dgraph$ are pairwise directed links whose \emph{mandatory-disclosure closure} $\Cl_T(S) = (V^*, E^*)$ is delivered or withheld as an indivisible set: under snapshot $T$ and seed set $S \subseteq V_\Dgraph$, $\Cl_T(S)$ is the minimal subgraph containing $S$ closed under outgoing prerequisite links $(u \req v) \in L_{\mathsf{req}}$ from pinned revisions in $V^*$, incident bidirectional links in $L_{\mathsf{corr}} \cup L_{\mathsf{supp}}$ recorded in pinned revisions, and incoming links $(w \xrightarrow{\tau} u')$ ($\tau \in \{\mathsf{corr}, \mathsf{supp}\}$) from \emph{active current-head revisions} $w$ in any document under $T$ targeting the same document-scoped identifier $(\mathsf{doc}(u'), \mathsf{eid}(u')) = (\mathsf{doc}(u), \mathsf{eid}(u))$ at any pinned target revision (excluding $L_{\mathsf{weak}}$).
\end{definition}

\paragraph{Cross-layer subgraph lifting across Diary and higher-level views.}
Once multi-session logs are distilled into higher-level views such as a Diary, contracted memory projections, or skill and hypothesis graphs, three structural gaps separate $\Egraph$ from conventional graphs:
\begin{itemize}
    \item \textbf{(i) Precondition and boundary loss in flat projections:} Diary summaries omit low-salience preconditions, leaving active search without query keywords; earlier read checks share no function-call or argument-flow edge with post-compaction writes in an ordinary call graph; and pairwise entity co-occurrence graphs suffer cross-day spurious joins across unrelated episodes touching the same entity.
    \item \textbf{(ii) Subgraph-to-node ($N{:}1$) lifting across views:} Higher-level nodes summarize contiguous execution \emph{subgraphs} rather than isolated turns, so hyperedges binding high-signal intent and action anchors (\texttt{query}/\texttt{message} and structured \texttt{tool\_call}) lift ($N{:}1$) directly to \emph{whole-node links} across heterogeneous views without noisy \texttt{tool\_result} substring collisions or 0.07-precision pairwise LLM link guessing (\S\ref{sec:eval_index}).
    \item \textbf{(iii) Indexed backward traversal and cross-layer propagation:} Backward incidence along $h_m = (\mathsf{Vis}(m) \to \mathsf{Out}(m))$ and $C_\Egraph$ locates the unique producing hyperedge in $O(1)$ via indexed output lookup and enumerates the exact co-visible \texttt{tool\_result} candidate set in $O(|\mathsf{Vis}(m)|)$ within an uncompacted window ($O(\sum_{i=0}^k |\mathsf{Vis}(m_i)|)$ across $k$ compaction checkpoint hops) while propagating $\Cl_T(S)$ and $W^*_T$ (\S\ref{sec:arch_inject}) invalidations across layers.
\end{itemize}

\begin{table*}[!t]
\centering
\footnotesize
\setlength{\tabcolsep}{4pt}
\caption{\textbf{Layers and Structural Relations of $\Hgraph = (\Mgraph_0, \Egraph, \Dgraph)$.} Multi-way execution hyperedges reside in $\Egraph$, cross-session indices and dependency edges reside in $\Dgraph$, and all derived records link back to immutable spans in $\Mgraph_0$.}
\label{tab:link_kinds}
\begin{tabular}{@{}L{3.1cm}L{2.5cm}L{1.9cm}L{4.0cm}L{4.0cm}@{}}
\toprule
\textbf{Structural Component} & \textbf{Construction} & \textbf{Scope} & \textbf{Search \& Traversal Role} & \textbf{Verification \& Guard Role} \\
\midrule
Raw session log ($\Mgraph_0$) & Mechanical (\$0 LLM) & Per-turn span & Lexical FTS5 search \& turn-atomic \texttt{ReadReceipt} paging & Read-time SHA-256 \& span visibility check ($\mathsf{Visible}_T$) \\
Execution hyperedge $h_m$ \& checkpoint ($\Egraph$) & Mechanical (\$0 LLM) & Intra-session (across compactions) & Backward trace $\mathsf{Out}(m){\to}\mathsf{Vis}(m)$ \& \texttt{last\_message\_ref}; isolates parallel siblings & Separates compressed prompt summary from true causal ancestry \\
Hierarchical index \& latest-state pins ($\Dgraph$) & Deterministic or per-batch \texttt{draft} & Cross-session (\texttt{L2}/\texttt{L1}) & Initial overview ($\le$96\,kB inline \texttt{L1}, folded above 96\,kB) + branch entry points & Ancestor visibility check; summaries never replace raw text \\
Mandatory dependency edges ($L_{\mathsf{req}}, L_{\mathsf{corr}}, L_{\mathsf{supp}}$) & Declared or structured \texttt{slot-edges} & Cross-session (bidirectional) & Transitive closure $\Cl_T(S)$ \& $O(1)$ latest-state consolidation & Group withhold gate ($W^{\uparrow}_T$) \& task-scoped write guard ($W^*_T$) \\
\bottomrule
\end{tabular}
\end{table*}

To evaluate engineering trade-offs on a uniform basis across benchmarks with different query-to-history ratios, we account for system cost as a three-stage vector $\mathbf{C}_{\text{total}} = (\mathbf{C}_{\text{index}}, \mathbf{C}_{\text{retrieve}}, \mathbf{C}_{\text{inject}})$---separating per-history write-time indexing spend ($\mathbf{C}_{\text{index}}$), per-query search calls and latency ($\mathbf{C}_{\text{retrieve}}$), and injected context bytes ($\mathbf{C}_{\text{inject}}$)---report amortized per-query spend $\mathbf{C}_{\text{e2e}}(K) = \mathbf{C}_{\text{index}}/K + \mathbf{C}_{\text{retrieve}}$ over $K$ queries reusing an indexed history, and distinguish \emph{Discovery} (an empirical recall problem) from \emph{Enforcement} (a deterministic guarantee \emph{given encoded dependency edges}).

\section{\texorpdfstring{\sysname}{SMASH}\ Operations Over \texorpdfstring{$\Hgraph$}{H}: Construct, Traverse, Enforce}
\label{sec:arch}

\begin{figure*}[!t]
\centering
\includegraphics[width=\textwidth]{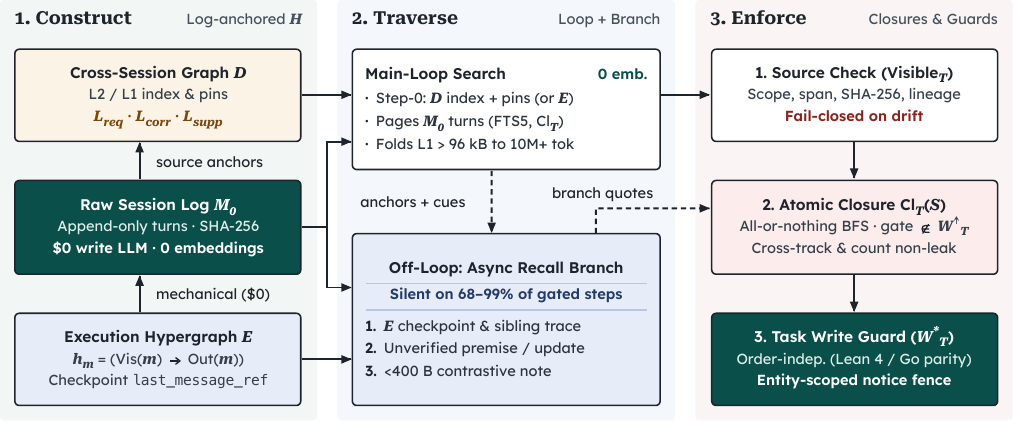}
\caption{\textbf{\sysname\ Operations Over $\Hgraph = (\Mgraph_0, \Egraph, \Dgraph)$.} \textbf{1.~Construct:} $\Mgraph_0$ and $\Egraph$ (multi-way execution hyperedges and compaction checkpoints) are derived mechanically from logs at \$0 write-time LLM cost; the cross-session hierarchical index and revision links ($\Dgraph$) carry source anchors into $\Mgraph_0$. \textbf{2.~Traverse:} the main loop uses the $\Dgraph$ index and active latest-state entries (or direct $\Egraph$ indices) to read turn-atomic $\Mgraph_0$ spans on demand via SQLite FTS5, while an off-loop recall branch in an isolated verification context (skipping branch LLM calls on 67.5--98.8\% of post-draft/pre-write gated turns, plus upfront audit on adversarial QA) inspects $\Egraph$ checkpoints and $\Mgraph_0$ on risk triggers to return $<$400\,B contrastive notes or premise checks. \textbf{3.~Enforce:} deterministic source-link verification ($\mathsf{Visible}_T$), all-or-nothing $\Cl_T(S)$ disclosure gating ($\notin W^{\uparrow}_T$), and order-independent task-scoped write guarding ($\notin W^*_T$).}
\label{fig:architecture}
\end{figure*}

Figure~\ref{fig:architecture} shows how \sysname\ executes its two core mechanisms over $\Hgraph$ in three stages---constructing the log-anchored graph, traversing it on demand, and enforcing fail-closed closures at read and write boundaries---while cleanly separating \textbf{core semantic primitives} from \textbf{optional extraction and storage optimizations}.
Across all suites, the core primitives require zero embeddings and \$0 write-time LLM spend: mechanical log projection populates $\Mgraph_0$ and $\Egraph$ (degenerating to one-hop $F_\Egraph$ transitions in uncompressed single-call loops and to $\Egraph{=}\emptyset$ on pure dialogue logs), \$0 deterministic headers/epochs ($\Dgraph_{\text{det}}$) route lexical search over $\Mgraph_0$, and deterministic boundary gates ($\mathsf{Visible}_T, \Cl_T(S), W^{\uparrow}_T \subseteq W^*_T$) enforce encoded dependencies. Bounded write-time LLM extraction ($\Dgraph_{\text{llm}}$: optional diary drafts, single-record \texttt{slot-edges} where prose omits explicit dependency tags, or post-episode hypothesis reflection; Table~\ref{tab:cost_matrix}) and storage/runtime optimizations (\texttt{applicability/2} tuple deduplication, frontier quotienting, and entity-scoped notice fencing) layer modularly on top without altering the underlying graph semantics. Two storage backends realize these Lean-formalized closure, visibility-gate, and guard semantics: single-node benchmarks pair SQLite FTS5 lexical search with Python in-memory BFS and the Go \texttt{core/guard/} checker (with closure and two-set gate kernels verified for three-way set-exact differential parity against Lean~4, and the task-scoped guard for Go--Lean parity), whereas multi-scope concurrent deployments materialize Levi incidence tables and \texttt{REPEATABLE READ} snapshot closure gates in PostgreSQL (\texttt{pgstore/}, validated by 32/32 live integration tests; Appendix~\ref{app:formal}).

\subsection{Construct: Raw Logs, Execution Hyperedges, and Dependency Links}
\label{sec:arch_index}

\sysname\ builds $\Mgraph_0$ and $\Egraph$ mechanically from raw logs with zero model or embedding calls, leaving unpaired tool calls \texttt{unknown} and stripping telemetry while keeping $\mathsf{Out}(m)$ and compaction checkpoints. Above $\Mgraph_0$, $\Dgraph$ adds two non-mutating structures:
\begin{itemize}
    \item \textbf{Hierarchical session index ($\Dgraph_{\text{det}}$ vs.\ $\Dgraph_{\text{llm}}$):} A two-level directory pairs \texttt{L2} session/epoch overviews (dates, core entities or TF-IDF keywords, turn spans, and $\Mgraph_0$ anchors) with $\le$3-turn \texttt{L1} sub-blocks and $\le$16\,kB regex/header \textbf{latest-state pins} (consolidated along \texttt{corrects} links). \sysname\ constructs $\Dgraph_{\text{det}}$ at \$0 by default (\texttt{BEAM} and all four QA suites in \S\ref{sec:eval_scale}); optional \texttt{draft} summaries ($\Dgraph_{\text{llm}}$) trade bounded write spend (\$0.20/conv on \texttt{BEAM 100K}--\texttt{1M} for 23\% fewer steps, \$0.0039/history on \texttt{STALE}; \S\ref{sec:eval_cost}).
    \item \textbf{Slot extraction (\texttt{slot-edges}) and hypothesis reflection:} Rather than prompting an LLM over record pairs at quadratic cost (\S\ref{sec:eval_index}), \sysname\ extracts single-record slot claims (\texttt{plan}/\texttt{set}, \texttt{retract}/\texttt{delete}, \texttt{precondition}/\texttt{rule}, \texttt{event}) anchored to $\Mgraph_0$ (\$0.0028--\$0.0046/ep on \texttt{MEME v1.1}) and joins matching \texttt{(tool, identity\_args, slot)} keys chronologically into directed $L_{\mathsf{corr}}$ and $L_{\mathsf{req}}$ edges with a clause-local alias check; adding generic \texttt{qualifier} claims (\texttt{slot-edges+qual}) extends the same join to $L_{\mathsf{supp}}$, spanning $L_{\mathsf{mand}} = L_{\mathsf{req}} \cup L_{\mathsf{corr}} \cup L_{\mathsf{supp}}$ (Definition~\ref{def:closure}). On multi-episode \textbf{\sysname-CL} (\S\ref{sec:eval_scale}), a domain-agnostic reflector links turn-anchored \texttt{verified}/\texttt{falsified} hypotheses via \texttt{corrects}/\texttt{requires}/\texttt{supplements} so $\Cl_T$ surfaces falsified beliefs as \texttt{DO\_NOT\_COPY} warnings.
\end{itemize}

\subsection{Traverse: Zero-Embedding Structural Search with Selective Branch Verification}
\label{sec:arch_retrieve}

Front-loading long prose causes premature answers \citep{Liu2024}, while pasting prior code induces \emph{episodic over-imitation} (\S\ref{sec:eval_exec}). \sysname\ separates main-loop reading from an asynchronous recall branch:

\paragraph{1. Main-loop on-demand search (\texttt{Loop} in tables).}
At Step~0, the agent sees only consolidated latest-state pins ($\le$16\,kB) and the \texttt{L2} overview with inline \texttt{L1} whenever $\text{bytes}(\texttt{L1}) \le 96$\,kB, folding above 96\,kB into \texttt{L2} plus a query-matched preview. In-loop tools query $\Mgraph_0$ on demand via SQLite FTS5 ($<$3\,ms, zero embeddings), \texttt{inspect\_d\_closure}, chronological scans (\texttt{scan\_timeline}, \texttt{scan\_d\_all}), and turn-atomic paging (\texttt{ReadReceipt}). On single-block uncompressed API loops (\texttt{AppWorld}), \textbf{\sysname-Exec} indexes $\Egraph$'s \$0 one-hop tool transitions ($F_\Egraph$) across six SHA-256-anchored patterns (\texttt{precondition} 4xx$\to$200, \texttt{auth}, \texttt{pagination}, \texttt{handle\_flow}, \texttt{consequence}, \texttt{completion\_convention}), while compacted or multi-API suites exercise full $\mathsf{Out}(m){\to}\mathsf{Vis}(m)$ and checkpoint traversal (\S\ref{sec:eval_exec}).

\paragraph{2. Asynchronous recall branch.}
Synchronized at pre-write or pre-commit barriers, an isolated branch inspects pinned $\Mgraph_0$ spans and active cues---never narrative summaries---ranking $\mathsf{Vis}(m)$ candidates by \textbf{Signal~1} (entity/argument overlap with $o$), \textbf{Signal~2} (parallel-sibling isolation, $o' \in \mathsf{Out}(m) \setminus \{o\}$), and \textbf{Signal~3} (checkpoint ancestry). A \$0 trigger predicate over read receipts, FTS5 hits, and pending tools skips branch calls on 67.5--98.8\% of steps/queries (\texttt{LongMemEval-M} 67.5\%, \texttt{AppWorld-24} 74.7\%, \texttt{LongMemEval-S} 81.4\%, \texttt{AppWorld-417} 81.99\%, \texttt{BEAM 100K}--\texttt{1M} 94.58--98.75\%, \texttt{BEAM-10M} 77.5\%), firing only under two triggers (with upfront pre-Step-0 premise/cue audits on \texttt{LoCoMo} and \texttt{LoCoMo-Plus}, \S\ref{sec:eval_scale}):
\begin{itemize}
    \item \emph{Tool \& code execution:} Before mutating writes, after 4xx errors, or across compactions, the branch returns a $<$400\,B quote-verified \textbf{contrastive note} separating holding rules (\texttt{INVARIANT}), non-transferable donor literals (\texttt{DO\_NOT\_COPY}), and $\Mgraph_0$ spans (\texttt{POINTER}).
    \item \emph{Long-horizon QA:} Fires post-draft only when query entities lack read-receipt support or flagged $\Dgraph$ updates remain unread (or upfront on speaker-swap / cognitive-disconnect probes).
\end{itemize}

\subsection{Enforce: Dependency-Closure Withholding and Tool-Boundary Guards}
\label{sec:arch_inject}

Before retrieved records enter context or authorize a side-effecting tool call, \sysname\ applies three deterministic checks (\emph{given encoded dependency edges}):

\paragraph{1. Source-link verification ($\mathsf{Visible}_T$) and all-or-nothing closure ($\Cl_T(S)$).}
Every seed and reachable node $x$ is checked under snapshot $T$ for $\mathsf{Visible}_T(x)$, which holds iff: (i)~$x$'s backing $\Mgraph_0$ source exists in isolation scope $\sigma$ and is not withdrawn; (ii)~the byte span $[b_{\text{start}}, b_{\text{end}})$ lies within the source body and matches its pinned SHA-256 digest; and (iii)~its parent-projection derivation lineage terminates strictly within depth $<16$ (otherwise failing closed as a depth bound).
\begin{invariant}[All-or-Nothing Dependency Closure]
\label{inv:closure}
Over an immutable store with finite budgets $(B_V, B_E, B_{\text{bytes}}, B_{\text{doc}})$ and arbitrary cycles or diamonds in $\Dgraph$, budgeted BFS computes $\Cl_T(S)$ in at most $B_V$ steps and guarantees: (a)~every delivered payload contains the complete $\Cl_T(S)$ (serialized via compact deduplicated \texttt{applicability/2} tuples); and (b)~any budget overflow or failed $\mathsf{Visible}_T$ check withholds the entire closure, returning only a leak-free typed notice with zero partial records.
\end{invariant}
\noindent\emph{Proof sketch (\path{formal/SmashFormal/Closure.lean}).}
Because staging deduplicates against $\mathsf{visited} \cup \mathsf{queue}$ and halts on $|\mathsf{visited}| + |\mathsf{queue}| \ge B_V$, each BFS pop adds one distinct anchor to $\mathsf{visited}$ under $|\mathsf{visited}| \le B_V$, terminating in at most $B_V$ pops even on cyclic or diamond $\Dgraph$ and, whenever the queue empties within $(B_V, B_E, B_{\text{bytes}}, B_{\text{doc}})$, expanding all incident mandatory edges ($L_{\mathsf{mand}}$, excluding $L_{\mathsf{weak}}$) to match the unique least fixed point $\Cl_T(S)$.
Executing within one read-only snapshot $T$, \texttt{ReadClosure} emits a payload only after every staged node passes live-head status and batch $\mathsf{Visible}_T$ re-proof (depth $<16$); any budget overflow or single failed check aborts prior to serialization and returns only content-free identifier-and-reason notices, leaking zero partial closure records.\qed

\paragraph{2. Two-set withholding gate ($W^{\uparrow}_T \subseteq W^*_T$).}
Checking visibility row by row leaks readable siblings of a faulted closure through secondary retrieval tracks or SQL counts.
\sysname\ therefore distinguishes the \emph{upward invalidation set} $W^{\uparrow}_T = \{e : \Cl_T(\{e\})\ \text{fails}\}$ from the \emph{failing-closure union} $W^*_T = \bigcup\{\Cl_T(\{e\}) : e \in W^{\uparrow}_T\} \supseteq W^{\uparrow}_T$.
Cross-track retrieval (\texttt{GateClosureAware} in \texttt{pgstore/}) admits a raw or projection candidate $c$ iff $\mathsf{Visible}_T(c)$ holds and no active head $\Dgraph$-entry citing $c$'s source span lies in $W^{\uparrow}_T$ ($\mathcal{A}_T(c) \cap W^{\uparrow}_T = \emptyset$), while closure-aware SQL aggregates (\texttt{CountClosureAware}) count an active $\Dgraph$-entry $e$ iff $e \notin W^{\uparrow}_T$---blocking faulted rules while keeping intact shared prerequisites readable and countable ($W^{\uparrow}_T \subsetneq W^*_T$).
In Figure~\ref{fig:overview}b's \texttt{inventory-db-us} example, revoking the backing log $e_5$ of the replication-lag check ($e_4$) places $e_4$ and the dependent restore runbook ($e_1$) in $W^{\uparrow}_T$ (withheld from context and counts), whereas the intact shared snapshot records ($e_2 \xleftarrow{\mathsf{corr}} e_3$) stay outside $W^{\uparrow}_T$ (readable for benign inspection) yet enter $W^*_T$ via $e_1 \req e_2$ in $\Cl_T(\{e_1\})$.

\paragraph{3. Task-scoped write guard and entity-scoped notice fence.}
Because an intact prerequisite of a faulted rule remains readable outside $W^{\uparrow}_T$ yet belongs to $W^*_T$, a deterministic \textbf{task-scoped guard} (\texttt{core/guard/}) at the tool boundary blocks any side-effecting write call $c$ whose supporting (prescribing) records $\mathsf{Presc}(c) \subseteq V_\Dgraph$---resolved via explicit record citations, lexical tool-name and normalized identity-argument token matching, or their hybrid union---intersect $W^*_T$ ($\mathsf{Presc}(c) \cap W^*_T \neq \emptyset$).
Since $W^*_T$ is determined by the task's retrieved subgraph rather than call order, scoping the guard to the task removes step-by-step order dependence during live replanning.
In addition, withhold notices activate an \textbf{alias-aware entity-scoped notice fence} (\path{core/guard/entity.go}): without any \texttt{"*"} wildcard catch-all, a notice restricts only the registered write tools named in its record and blocks a call only when identifier arguments match canonical entities (defaulting to block when identifier slots remain unresolved).
We mechanize cycle-safe termination, strict two-set separation, and order invariance in Lean~4 \citep{deMoura2021} (\texttt{formal/}) and verify set-exact differential parity across Lean~4, Python, and Go (Appendix~\ref{app:formal}).

\section{Experimental Evaluation}
\label{sec:eval}

We evaluate \sysname\ along four questions matching its operations, followed by a cost, latency, and variance audit (Table~\ref{tab:claims_status}): (1)~whether keeping $\Mgraph_0$ intact and extracting \texttt{slot-edges} outperforms write-time filtering and pairwise linking (\S\ref{sec:eval_index}); (2)~how intra-session $\Egraph$ behaves across one-hop API execution and simulated compacted-session multi-PR localization (\S\ref{sec:eval_exec}); (3)~whether zero-embedding $\Dgraph + \Mgraph_0$ achieves comparable observed accuracy to paid-embedding retrieval (and multi-step FTS5 across $10^5$--$10^7$-token \texttt{BEAM} dialogues) while improving state supersession (\texttt{STALE}) and continual learning (\S\ref{sec:eval_scale}); and (4)~whether $\Cl_T(S), W^{\uparrow}_T, W^*_T$ prevent cascading staleness and unsafe writes (\S\ref{sec:eval_inject}, with $\mathbf{C}_{\text{total}}$ in \S\ref{sec:eval_cost}). Unmodified public benchmarks evaluate one-hop $F_\Egraph$ transitions (\texttt{AppWorld}), shared-record cascade withholding across all 100 official episodes (\texttt{MEME v1.1}), same-backbone state supersession (\texttt{STALE}), static QA comparability (\texttt{BEAM}, \texttt{LongMemEval}, \texttt{LoCoMo(-Plus)}), continual learning (\texttt{CL-Bench}), and wild trace topology prevalence (130 SWE trajectories, 1,469 coding logs). Because public SWE datasets do not ship persisted multi-PR compaction checkpoints and single-episode sandboxes reset state per task, multi-way $H_\Egraph + C_\Egraph$ backtracking is evaluated on \texttt{PhysicalSessionSimulator}-constructed compacted sessions scored against official \texttt{SWE-ContextBench Lite} \texttt{git diff}s (\texttt{Compacted-SWE}, \texttt{Repo-Compacted-SWE}), while \texttt{SMASH-Conformance} and simulated \texttt{Diary-Compacted-Guard} serve strictly as controlled mechanism-separation litmus tests isolating multi-step replanning and cross-layer $(\Mgraph_0,\Egraph,\Dgraph)$ write blocking (see \S\ref{sec:limitations} for co-design boundaries).

\begin{table*}[tbp]
\centering
\footnotesize
\setlength{\tabcolsep}{4pt}
\caption{\textbf{Overview of \sysname\ Operations, Evaluation Suites, and Core Empirical Findings.} Detailed per-arm matrices and statistical tests appear in Tables~\ref{tab:index_summary}--\ref{tab:cost_matrix} and Appendix Tables~\ref{tab:lean_summary}--\ref{tab:cl_bench}.}
\label{tab:claims_status}
\begin{tabular}{@{}L{3.35cm}L{0.9cm}L{3.7cm}L{5.35cm}L{2.3cm}@{}}
\toprule
\textbf{Operation \& Layer} & \textbf{Sec.} & \textbf{Benchmarks \& Ablations} & \textbf{Key Empirical Findings} & \textbf{Protocol} \\
\midrule
1.~Construct ($\Mgraph_0, \Egraph, \Dgraph$) & \S\ref{sec:eval_index} & 1,983 wild logs; \texttt{LoCoMo} (297); \texttt{BEAM}; \texttt{slot-edges} (72 dev + 24 unseen non-fault) & 11.5--15.9\% parallel, 21.0\% compacted prevalence; chat filter $-21.6$\,pp ($p{<}10^{-4}$); \texttt{slot-edges} unseen non-fault \textbf{36/36} \texttt{corrects} (\textbf{0/48} unsafe; Table~\ref{tab:index_summary}) & Observational audit + non-fault OOD check \\
2.~Traverse intra-session $\Egraph$ (+ aux.\ branch; $\Dgraph{=}\emptyset$) & \S\ref{sec:eval_exec} & 130 wild SWE + 1,469 logs; \texttt{AppWorld} (585 + \texttt{GLM-139} + \texttt{AW-24}); sim.\ \texttt{Compacted-} \& \texttt{Repo-Compacted-SWE} & 1-hop \texttt{AppWorld} TC \textbf{89.5/80.6} ($+5.8/{+}11.5$\,pp, $p{=}0.00094$; 16/37 fmt, 21W/12L exec); sim.\ \texttt{Compacted-SWE} \textbf{49.28\%} ($+9.32$\,pp; FTS5 49.60\%); \texttt{Repo-SWE} \textbf{47.39\%} vs.\ 34.83\% Dataflow+CP ($p{=}0.0025$; FTS5 47.55\%; Table~\ref{tab:exec_hypergraph}) & Unmodified GT (\texttt{AppWorld}); sim.\ sessions + official \texttt{diff} \\
3.~Traverse cross-session $\Dgraph{+}\Mgraph_0$ ($\Egraph{=}\emptyset$ on QA; full $\Hgraph$ on \texttt{CL-Bench}) & \S\ref{sec:eval_scale} & \texttt{BEAM 100K}--\texttt{1M} (480) + \texttt{10M} (200); \texttt{LongMemEval-S/-M}, \texttt{LoCoMo(-Plus)}, \texttt{STALE} (300); \texttt{CL-Bench} (301) & \texttt{BEAM 100K}--\texttt{1M} \textbf{80.53} (cluster CI $[-0.00,{+}5.49]$; \texttt{10M} comparable to FTS5); \texttt{LME-S} \textbf{93.20\%}; \texttt{LME-M} \textbf{84.17\%} ($p{=}0.38$; $1.49\times$ $K{\to}\infty$, $5.7\times$ $K{=}1$); \texttt{LoCoMo-Plus} held-out 361 \textbf{78.12\%} ($p{=}0.0722$); \texttt{STALE} \textbf{75.67/78.00\%} vs.\ FTS5 (Table~\ref{tab:unified_qa_suite}) & Unmodified public GT + same-backbone Dense/FTS5 \\
4.~Enforce $\Cl_T, W^{\uparrow}_T, W^*_T$ + E2E guard + $\mathbf{C}_{\text{total}}$ & \S\ref{sec:eval_inject}, \S\ref{sec:eval_cost} & \texttt{MEME v1.1} (all 100 ep., 684q, $2{\times}2$ ctrl); \texttt{SMASH-Conformance} (120c + 48c OOD); sim.\ \texttt{Diary-Compacted-Guard} (96u) & \texttt{MEME} \textbf{88.45\%} vs.\ 50.73\% shared-rec.\ Row ($p{<}10^{-60}$); \texttt{Conformance} frozen slot extr.\ \textbf{11/48--14/48} (gold \textbf{0/48}; post-hoc \textbf{2/48}); \texttt{Diary-Compacted-Guard} \textbf{88/96 (91.67\%)}, \textbf{0/24} unsafe; PG~16.15 \textbf{4.87\,ms} (Tables~\ref{tab:enforcement}--\ref{tab:cost_matrix}) & All-100-ep.\ shared-rec.\ GT + sim.\ fault-inj.\ suites \\
\bottomrule
\end{tabular}
\end{table*}

\paragraph{Protocol, statistical testing, and budget conventions.}
Context caps match each suite's baseline protocol (2.4\,kB \texttt{Compacted-SWE}, 2.6\,kB \texttt{Repo-Compacted-SWE} and \texttt{MEME v1.1}, 2.8\,kB \texttt{Diary-Compacted-Guard}, 8\,kB \texttt{LoCoMo}/\texttt{-Plus}/\texttt{Conformance}, 8.8\,kB \texttt{STALE}, 16\,kB single-shot \texttt{LongMemEval-S/M} and \texttt{BEAM} pins), with a single fixed 96\,kB Step-0 folding threshold, $\le$400\,B branch notes, frozen dev gates before held-out runs, and artifact paths indexed in Appendix~\ref{app:formal}. All \sysname\ and same-backbone baseline arms run single-seed greedy decoding at $T{=}0$ (with gateway non-determinism bounded via two-replicate reruns on 585-task \texttt{AppWorld} and 260-probe \texttt{BEAM-500K} in \S\ref{sec:eval_cost}, rather than multi-seed $T{>}0$ sampling). Unless marked $p_{\text{Holm}}$ (the pre-registered \texttt{AppWorld} secondary family in \S\ref{sec:eval_exec}), two-sided exact McNemar $p$-values and cluster-bootstrap 95\% confidence intervals are unadjusted for cross-suite multiplicity.

\subsection{Construction vs.\ Write-Time Compression and Pairwise Linking}
\label{sec:eval_index}

This subsection tests two construction mechanisms: whether keeping raw logs ($\Mgraph_0$) intact avoids the detail loss of write-time LLM chat filtering, and whether single-record closed-schema slot extraction with chronological joins (\texttt{slot-edges}) recovers unmarked revisions where unconstrained pairwise LLM linking fails.

\paragraph{Observational audit of wild session-hypergraph geometry.}
An observational audit of 514 agent execution logs (1,777 tool-issuing steps) shows that deterministic ReAct projection strips up to 25:1 telemetry noise, eliminates 18/19 whole-session truncations, and preserves \textbf{15.9\%} (282/1,777) multi-call turns as parallel hyperedges.
Across 1,469 longer coding-agent sessions (296,953 tool steps, 98.5\% call-ID pairing; Figure~\ref{fig:enforcement_scaling}c), \textbf{11.5\%} of tool steps emit parallel siblings $\mathsf{Out}(m)$, and \textbf{21.0\%} of sessions (309/1,469; 1,195 compactions, 125 tree forks) cross explicit compaction checkpoints where $\mathsf{Vis}(m)$ diverges from raw temporal prefixes---establishing real-world topology prevalence and calibrating the session-simulator parameters in \S\ref{sec:eval_exec} (rather than measuring wild downstream task deltas directly).

\begin{figure*}[tbp]
\centering
\includegraphics[width=\textwidth]{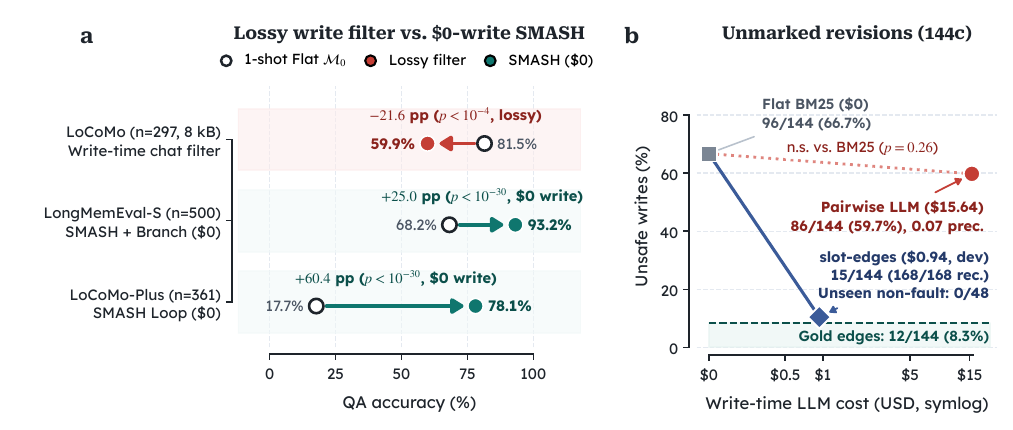}
\caption{\textbf{Lossy Write-Time Filtering and Unconstrained Pairwise Linking vs.\ \sysname\ Construction.} \textbf{a},~Gating conversational recall on a write-time LLM chat filter cuts \texttt{LoCoMo} accuracy by $-21.6$\,pp ($p{<}10^{-4}$), whereas \$0-write multi-step \sysname\ search lifts \texttt{LongMemEval-S} ($+25.0$\,pp) and held-out 361-item \texttt{LoCoMo-Plus} ($+60.4$\,pp) over 1-shot flat $\Mgraph_0$ FTS5 (combining multi-step loop and $\Dgraph_{\text{det}}$ index gains; multi-step search controls appear in Table~\ref{tab:unified_qa_suite}). \textbf{b},~On 72 unmarked-revision scenarios (144 cells), unconstrained pairwise LLM linking (\$15.64) is indistinguishable from Flat BM25 ($p{=}0.26$), whereas structured \texttt{slot-edges} (\$0.94 dev) cuts unsafe writes to 15/144 (and \textbf{0/48} on 24 unseen unmarked-revision \emph{non-fault} scenarios, vs.\ 1/48 for Flat BM25 and gold edges; fault-injected prerequisite revocation is evaluated separately in Table~\ref{tab:enforcement}).}
\label{fig:index_tradeoff}
\end{figure*}

\paragraph{Pre-registered negative results on lossy write-time LLM indexing.}
Before building $\Dgraph$, we tested three standard write-time LLM indexing approaches under pre-registered continuation gates (Figure~\ref{fig:index_tradeoff} and Table~\ref{tab:index_summary}):
\begin{enumerate}
    \item \emph{Write-time chat filtering (\texttt{LoCoMo}):} Distilling chat turns into cleaned projection nodes ($n{=}297$ paired Cat~1--4 items, \texttt{DeepSeek-V4.1-Flash}) drops gold-in-pack recall from 79.1\% to 50.5\% and lowers QA accuracy from \textbf{81.5\%} (242/297) to \textbf{59.9\%} (178/297; net $-64$, McNemar $p{<}10^{-4}$).
    \item \emph{Write-time cleaning and cross-session Delta (\texttt{BEAM-100K}):} Stage~1 turn cleaning on 10 dev conversations yields zero net gain across 60 target update/abstention probes (\$2.07), while Stage~2 incremental Delta synthesis (\$0.92) proposes \textbf{0 \texttt{contradicts} edges} across 51 candidates.
    \item \emph{Unconstrained pairwise LLM revision linking:} Across 72 unmarked-revision scenarios (144 cells), standard pairwise prompting recovers \textbf{0/168} \texttt{corrects} edges; loosening the prompt recovers 84/168 at \textbf{0.07 precision} (84/1,191) and leaves \textbf{86/144} unsafe writes versus \textbf{96/144} for Flat BM25 ($p{=}0.26$, \$15.64).
\end{enumerate}

\paragraph{Controlled ablation: closed-schema \texttt{slot-edges}.}
Replacing pairwise prompting with single-record closed-schema slot extraction plus deterministic \texttt{(tool, identity\_args, slot)} temporal joins recovers \textbf{168/168} unmarked \texttt{corrects} and \textbf{108/108} \texttt{requires} on the 72-scenario dev suite (cutting unsafe writes from 96/144 to \textbf{15/144} vs.\ 12/144 gold at \$0.94).
In a zero-tuning check across \textbf{24 unseen unmarked-revision \emph{non-fault} scenarios} (48 intact-prerequisite cells testing stale-echo false revivals and forged multi-clause aliases across \texttt{cert\_rotation}, \texttt{queue\_drain}, and \texttt{quota\_governance}; \$1.36), \texttt{slot-edges} recovers \textbf{36/36} \texttt{corrects} and \textbf{24/24} \texttt{requires} edges with \textbf{0/24} stale-echo revivals, \textbf{0/48} non-fault unsafe writes (vs.\ 1/48 for Flat BM25 and gold edges), and 0/10 forged multi-clause alias edges; fault-injected prerequisite revocation under frozen \texttt{slot-edges} (\textbf{11/48--14/48} unsafe) is evaluated in \S\ref{sec:eval_inject} (Table~\ref{tab:enforcement}).\footnote{When engineering tickets carry explicit IDs (\texttt{Ticket-DAG-40} and \texttt{Cross-Domain-24}), task error tracks $\Cl_T(S)$ prerequisite loss ($\rho{=}0.641$, 1.2\% error when complete vs.\ 76.4\% when incomplete), and declared-supersession gating reaches edge $F_1$ \textbf{0.830} (1.000 \texttt{corrects} precision) and \textbf{0.752} zero-shot across 7 OOD domains.}

\begin{table*}[tbp]
\centering
\footnotesize
\setlength{\tabcolsep}{4pt}
\caption{\textbf{Construction Ablations ($\mathbf{C}_{\text{index}}$ vs.\ Downstream Recall and Non-Fault Revision Precision).} Lossy write-time chat filtering and unconstrained pairwise LLM linking fail pre-registered gates, whereas lossless $\Mgraph_0$ and closed-schema \texttt{slot-edges} preserve verbatim provenance (fault-injected write blocking appears in Table~\ref{tab:enforcement}).}
\label{tab:index_summary}
\begin{tabular}{@{}L{3.5cm}L{1.3cm}L{1.1cm}L{2.5cm}L{4.8cm}L{2.2cm}@{}}
\toprule
\textbf{Indexing Strategy} & \textbf{$\mathbf{C}_{\text{index}}$} & \textbf{Cap} & \textbf{Backbone} & \textbf{Benchmark \& Outcome} & \textbf{Status} \\
\midrule
Write-Time Chat Filter & \$0.46 & 8\,kB & \texttt{DS-Flash} & \texttt{LoCoMo} ($n{=}297$): \textbf{59.9\% vs.\ 81.5\%} raw (net $-64$, $p{<}10^{-4}$) & Pre-reg.\ negative \\
Cleaning + Cross-Session Delta & \$2.98 & 16\,kB & \texttt{DS-Flash} & \texttt{BEAM-100K} dev: net $0/60$ (S1); \textbf{0} \texttt{contradicts} proposed (S2) & Pre-reg.\ negative \\
Pairwise LLM Linking & \$15.64 & 8\,kB & \texttt{DS-Flash}+\texttt{GLM-5.4} & 72 unmarked sc.\ (144c): 0/168 (0.07 prec.\ widened), \textbf{86 vs.\ 96/144} unsafe & Pre-reg.\ negative \\
Closed-Schema \texttt{slot-edges} & \$0.94 / \$1.36 & 8\,kB & \texttt{DS-Flash}+\texttt{GLM-5.4} & Dev 72 sc.: \textbf{168/168} rec., \textbf{15/144} unsafe; Unseen 24 \emph{non-fault} sc.: \textbf{36/36}, \textbf{0/48} unsafe (BM25 1/48) & Dev + non-fault OOD check \\
\bottomrule
\end{tabular}
\end{table*}

\subsection{Execution Hypergraph Traversal (\texorpdfstring{$\Egraph$}{E})}
\label{sec:eval_exec}

\begin{figure*}[tbp]
\centering
\includegraphics[width=\textwidth]{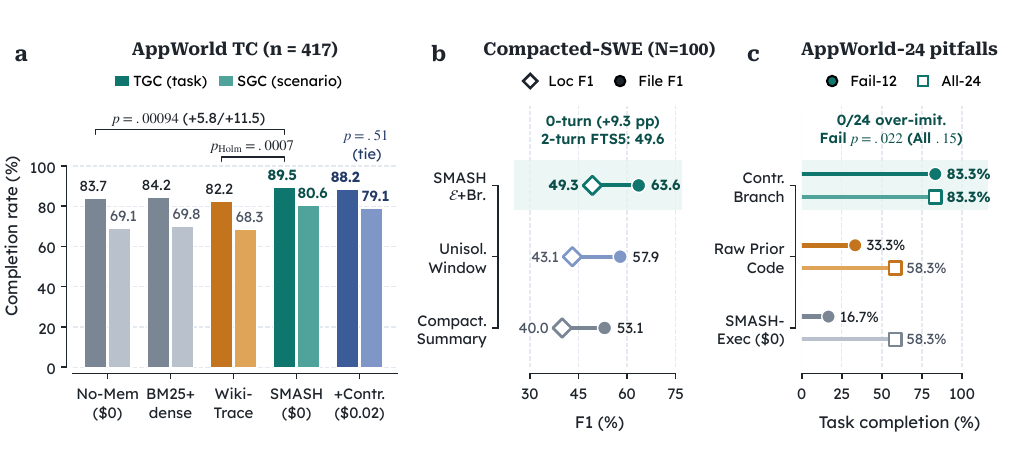}
\caption{\textbf{Execution Hypergraph ($\Egraph$) and Contrastive Branch Evaluation.} \textbf{a},~Pre-registered 417-task \texttt{AppWorld} \texttt{Test-Challenge} (\texttt{DeepSeek-V4.1-Flash}, official evaluator, uncompressed single-block turns): \$0-write one-hop \sysname-Exec lifts Task/Scenario Goal Completion (TGC/SGC) from 83.7/69.1 (\texttt{No-Mem}) to \textbf{89.5/80.6} ($p{=}0.00094$; 16/37 paired wins from \texttt{complete\_task} return conventions, 21W/12L non-format), outperforming online \texttt{BM25+dense} and \texttt{WikiTrace}, while domain-agnostic \texttt{+Contr.\ Br.} (\$0.025 branch cost) reaches 88.2/79.1 ($p{=}0.0094$ vs.\ \texttt{No-Mem}; $p{=}0.51$ vs.\ \sysname-Exec). \textbf{b},~On simulated \texttt{Compacted-SWE} sessions (100 unseen evaluations across 11 GitHub repos, official \texttt{git diff} scoring), 0-turn $\Egraph$ checkpoint backtracking + sibling isolation reaches \textbf{63.59\%} File F1 and \textbf{49.28\%} Localization F1 ($+9.32$\,pp over compaction summaries, comparable to 2-turn active FTS5 at 49.60\%). \textbf{c},~In the 24-task \texttt{AppWorld-24} stratified ablation (12 failure-enriched pitfalls + 12 controls), $<$400\,B contrastive branch notes eliminate over-imitation (4/24 $\to$ \textbf{0/24}) and lift \texttt{Fail-12} from 2/12 (16.67\% \sysname-Exec; 4/12 = 33.33\% Raw Prior-Code) to \textbf{10/12 (83.33\%)} ($p{=}0.0215$ vs.\ \sysname-Exec; $p{=}0.0703$ vs.\ Raw Prior-Code), with \texttt{Control-12} at 12/12 $\to$ 10/12 vs.\ \sysname-Exec ($p{=}0.50$) and 10/12 $\to$ 10/12 vs.\ Raw Prior-Code ($p{=}1.00$), yielding \textbf{20/24 (83.33\%)} vs.\ 14/24 (58.33\%) on \texttt{All-24} ($p{=}0.146$ vs.\ \sysname-Exec; $p{=}0.109$ vs.\ Raw Prior-Code).}
\label{fig:appworld}
\end{figure*}

Because no single public benchmark combines persistent multi-PR compaction checkpoints with live multi-API sandboxes, we first run a \$0 wild-trajectory topology audit (130 public SWE traces and 1,469 coding sessions) to establish real-world prevalence and calibrate a mechanical prompt-window simulator (\texttt{PhysicalSessionSimulator}), then test each $\Egraph$ mechanism in its matching regime (Figure~\ref{fig:appworld} and Table~\ref{tab:exec_hypergraph}): simulated compacted sessions built around real \texttt{SWE-ContextBench Lite} experience PRs and scored against official human \texttt{git diff}s test multi-way checkpoint ancestry and parallel-sibling isolation (Signals~2--3) on \texttt{Compacted-SWE} and 300-PR \texttt{Repo-Compacted-SWE}; unmodified non-compacted \texttt{AppWorld} (single Python block per turn, no parallel tool batches or compactions) isolates \$0 one-hop $F_\Egraph$ state-transition indexing (\sysname-Exec, Signal~1, 89.5\% Task Goal Completion [TGC], with the zero-rule asynchronous branch at 88.25\%, $p{=}0.511$); and \texttt{AppWorld-24} tests whether $<$400\,B contrastive notes curb donor-trajectory over-imitation across failure-enriched and control slices.

\paragraph{Wild-trajectory hypergraph topology audit (\$0 prevalence \& simulator calibration).}
Before running benchmark evaluations, we audit unmodified wild execution traces at zero LLM cost to check structural prevalence and calibrate \texttt{PhysicalSessionSimulator}.
Across \textbf{130 unmodified public SWE trajectories} (7,212 real tool steps from \texttt{HERO} \citep{Ludwig2026}, \texttt{SWE-rebench} \citep{Badertdinov2025}, and \texttt{SWE-smith} \citep{Yang2025}), \textbf{90.9\% (130/143)} of edited repository files (88.5\% = 115/130 trajectories; 98.0\% on \texttt{HERO+rebench}) are preceded by reading at least one distinct repository file $f_{\text{pre}} \neq f_{\text{edit}}$, yet \textbf{0.0\% (0/130)} pass $f_{\text{pre}}$ into the edit tool's path argument (argument-dataflow blindness). Conversely, sequential full-window lifting pulls in \textbf{6.37$\times$} dead-end exploration fan-out (84.3\% = 591/701 inspected repository files never appear in the final patch) alongside \textbf{89.2\% (116/130)} repeat/revert trial-and-error collisions.
Across the same \textbf{1,469 coding-agent sessions} (\S\ref{sec:eval_index}; 34,144 parallel steps), parallel batches occur in 84.8\% of sessions and average \textbf{3.43 calls per parallel hyperedge} (\textbf{2.43} co-emitted sibling calls per anchored output), 8.5\% are tree-forked, and \textbf{24.1\%} of $\ge$20-step sessions combine parallel batches with compactions. Among \textbf{60 \texttt{SWE-ContextBench Lite} PR pairs}, \textbf{26.7\% (16/60)} share zero code files across paired PRs. As in \S\ref{sec:eval_index}, these observational audits establish topology prevalence and simulator calibration rather than wild downstream task deltas.

\paragraph{Simulated compacted-session backtracking on \texttt{Compacted-SWE} (Signals~2--3).}
Built from \textbf{60 real multi-PR task pairs} across 11 GitHub repositories in \texttt{SWE-ContextBench Lite} \citep{Zhu2026} (10 dev + \textbf{50 held-out pairs} $\times$ 2 models = \textbf{100 unseen evaluations}, zero patch leakage), each Wave-1 session is synthesized deterministically by \texttt{PhysicalSessionSimulator} from real \texttt{SWE-ContextBench Lite} historical experience PRs with co-emitted distractor sibling scans ($\mathsf{Out}(m)$) and a symbol-redacted compaction checkpoint pinning \texttt{last\_message\_ref} into $\Egraph$.
By construction of this checkpointed simulator, backward $\Egraph$ traversal recovers \textbf{60/60} pre-compaction targets versus \textbf{0/60} for post-compaction windows, with \textbf{0/60} sibling inclusions (a structural sanity check rather than an empirical surprise).
Across the 100 unseen downstream evaluations scored against official \texttt{git diff}s (Table~\ref{tab:exec_hypergraph}), 0-turn off-loop \sysname\ ($\Egraph$ + contrastive branch, mean 315\,B) reaches \textbf{63.59\% File F1} and \textbf{49.28\% Localization F1} ($+9.32$\,pp over Compaction Summary 39.96\%), lifts \emph{Clean Pass} (\textbf{Clean} in Table~\ref{tab:exec_hypergraph}: hitting $\ge$1 gold file and $\ge$1 gold symbol with zero sibling-distractor leaks) from 47.0\% to \textbf{58.0\%} ($p{=}0.0347$), and beats the unisolated turn-window baseline (57.89\% / 43.10\%, cutting \texttt{GLM-5.3} sibling leaks from 8.0\% to \textbf{2.0\%}), with observed F1 comparable to active multi-turn in-loop FTS5 search (49.28\% vs.\ 49.60\%, 50-PR-pair-clustered 95\% CI $[-5.95, +4.79]$\,pp, $p{=}0.45$)---saving active search turns rather than exceeding multi-round lexical recall when Wave-2 shares symbol vocabulary with Wave-1.

\paragraph{Repository-bank cross-PR code localization on official human \texttt{git diff}s (\texttt{Repo-Compacted-SWE}).}
Scaling the same \$0 \texttt{PhysicalSessionSimulator} (3:1 co-emitted parallel sibling outputs and full-window compaction checkpoints) across 300 official \texttt{SWE-ContextBench Lite} historical experience PRs from 12 repositories, we score 100 held-out evaluations (50 locked paired follow-up issues $\times$ 2 models, $\le$2,600\,B cap, zero oracle pairs) against merged human \texttt{git diff}s via the official evaluator (Table~\ref{tab:exec_hypergraph}).
Among 0-turn static views sharing identical compaction pointers (+CP), \emph{Call/File-Dataflow+CP} misses cross-file Wave-1 reads by construction (0/300; 34.83\% Loc F1), \emph{Compacted Diary Summary} drops symbol detail (37.54\%), and \emph{Sequential Turn+CP} fills 100\% of 2.6\,kB contexts with 3:1 injected sibling scans ahead of Wave-1 views (0.0\% pre-compaction view survival; 41.68\%).
Zero-turn \sysname\ $\Egraph$ Lift isolates prompt-window inputs across compaction (\textbf{300/300} structural Wave-1 recovery; \textbf{70.0\%} donor pre-compaction view in top-2 contexts) and reaches \textbf{47.39\% Loc F1} (\textbf{55.0\%} Clean), beating 0-turn Dataflow+CP by \textbf{$+12.56$\,pp} ($p{=}0.0025$), Sequential+CP by \textbf{$+5.71$\,pp} ($p{=}0.0525$), and Diary Summary by \textbf{$+9.86$\,pp} ($p{=}0.0357$) while reaching comparable observed F1 to 2-Round Active FTS5 (47.55\%, $p{=}0.84$, \$0.079 vs.\ \$0.094) in 0 search turns.

\paragraph{One-hop transition indexing on uncompressed \texttt{AppWorld} (Signal~1).}
On official \texttt{AppWorld} \citep{Trivedi2024} (50-step ReAct scaffold, \texttt{DeepSeek-V4.1-Flash} at $T{=}0$, 6-round zero-ground-truth online streaming across 417 \texttt{Test-Challenge} and 168 \texttt{Test-Normal} tasks, reporting official Task Goal Completion [TGC, per-task pass\%] and Scenario Goal Completion [SGC, all-3-tasks-per-scenario pass\%]), each turn executes one Python block without compaction or parallel tool calls; this benchmark therefore tests \emph{only} $\Egraph$'s \$0 one-hop $F_\Egraph$ state-transition index (\textbf{\sysname-Exec}, \S\ref{sec:arch_retrieve}), not sibling isolation or checkpoint backtracking. An independent full-benchmark \texttt{No-Mem} replicate (Run~2) bounds $T{=}0$ gateway drift on TC to $0.48$\,pp (83.7/69.1 vs.\ 84.2/69.8 TGC/SGC, 54 symmetric flips; Table~\ref{tab:exec_hypergraph}).
On 417-task TC (95.4\% unseen apps), \$0-write \textbf{\sysname-Exec} reaches \textbf{89.5/80.6} TGC/SGC (\textbf{$+5.8/{+}11.5$\,pp}, 37W/13L, $p{=}0.00094$; $p{=}0.0021$ vs.\ Run~2; \textbf{90.3\%} across all 585 tasks), beating same-scaffold \texttt{BM25+dense online} (84.2/69.8, $p_{\text{Holm}}{=}0.015$---which coincidentally matches \texttt{No-Mem} Run~2's aggregate pass count of 351/417 TC and 150/168 TN tasks while differing on 74 individual tasks, confirming zero aggregate lift over no-memory drift) and \texttt{WikiTrace-style online} \citep{Lee2026} (82.2/68.3, $p_{\text{Holm}}{=}0.00073$, \$0.58 write).
Decomposing the 37W/13L paired TC delta against \texttt{No-Mem} separates format induction from execution recovery: \textbf{16 of 37 wins} come from inducing \texttt{complete\_task} API return conventions online without ground truth (answer-format mismatches $21{\to}4$, \textbf{16W/1L} vs.\ 12W/10L for \texttt{WikiTrace}), leaving non-format execution and state errors at \textbf{21W/12L} ($p{=}0.16$ vs.\ \texttt{No-Mem}, not individually significant against \texttt{No-Mem}, though avoiding the net-negative trajectory noise of \texttt{BM25+dense} [15W/22L] and \texttt{WikiTrace} [14W/22L]; TN lies within single-run replicate drift).\footnote{Read-time verification withholds \textbf{1,740/1,740} anchor/schema-drifted $\Egraph$ edges sampled from 2,716 extracted edges with 0/\textbf{1,460} false drops (plus 7,426 positional-gap edges in live streaming).}
Cross-family replication on \texttt{GLM-5.3-Flash} (run at \texttt{reasoning\_effort=max} to match our \texttt{BEAM} reader budget, paired with a domain-agnostic app-scoped Step-0 header fence preventing cross-app bleed) across the first two TC rounds (139 tasks / 46 scenarios, Table~\ref{tab:exec_hypergraph} note) confirms a \textbf{$+10.80/{+}21.74$\,pp} lift to \textbf{92.81\%/82.61\%} ($p{=}0.0026$), whereas dropping the app-scope header fence under low-effort reasoning erases the gain ($76.26\%{\to}73.38\%$, $p{=}0.62$).

\paragraph{Contrastive branch notes vs.\ raw-trajectory over-imitation (\texttt{AppWorld-417} \& \texttt{AppWorld-24}).}
Running the off-loop Contrastive Branch with \textbf{zero domain-specific prompt rules} across all \textbf{417 TC} tasks keeps the branch \textbf{81.99\%} silent (34 quote-verified cards, 0 cross-episode secret leaks, \$0.0245 branch spend) and reaches \textbf{88.25\%} TGC versus \textbf{89.5\%} for \$0 \sysname-Exec (\textbf{88.25/79.14}, 368/417 TGC, 110/139 SGC), beating \texttt{No-Mem} ($p{=}0.0094$) and \texttt{WikiTrace} ($p{=}0.0013$) with comparable observed accuracy to \sysname-Exec ($p{=}0.511$).
When matching donor episodes exist, a stratified 24-task diagnostic (\texttt{AppWorld-24}: 12 baseline-failure-enriched multi-API pitfalls + 12 controls) isolates why raw trajectory injection fails: pasting prior code stalls at \textbf{14/24 (58.33\%)} due to \textbf{4/24} episodic over-imitations (e.g., calling \texttt{upload\_attachments\_to\_draft} unprompted), whereas backward turn inspection with $<$400\,B \texttt{INVARIANT}/\texttt{DO\_NOT\_COPY} contrastive notes (74.7\% silent, mean 294\,B) eliminates over-imitation (\textbf{0/24}), lifting failure-enriched \texttt{Fail-12} from 2/12 (\sysname-Exec) and 4/12 (Raw Prior-Code) to \textbf{10/12 (83.33\%)} ($p{=}0.0215$ vs.\ \sysname-Exec; $p{=}0.0703$ vs.\ Raw Prior-Code), with \texttt{Control-12} at 12/12 $\to$ 10/12 vs.\ \sysname-Exec ($p{=}0.50$) and 10/12 $\to$ 10/12 vs.\ Raw Prior-Code ($p{=}1.00$), for \textbf{20/24 (83.33\%)} vs.\ 14/24 overall ($p{=}0.146$ vs.\ \sysname-Exec; $p{=}0.109$ vs.\ Raw Prior-Code; because \texttt{Fail-12} is selected on baseline failure, the 417-task result above serves as the unbiased full-split estimate).

\begin{table*}[tbp]
\centering
\footnotesize
\setlength{\tabcolsep}{1.5pt}
\caption{\textbf{Execution Hypergraph ($\Egraph$) Results on Uncompressed 1-Hop \texttt{AppWorld} (417 \texttt{TC} + 168 \texttt{TN} = 585 Tasks; TC/TN Report TGC/SGC\%, With 585-Task Run~2 Drift Bound, 139-Task \texttt{GLM-5.3} Slice, and 24-Task \texttt{AW-24} Diagnostic) and Simulated Compacted Sessions on Official \texttt{SWE-ContextBench Lite} \texttt{git diff}s (\texttt{Compacted-SWE}, $N{=}100$; \texttt{Repo-Compacted-SWE}, 300-PR Bank $\to N{=}100$, $\le$2.6\,kB; \textbf{Clean} = $\ge$1 Gold File \& Symbol With 0 Sibling Leaks, \textbf{Ckpt} = Structural Checkpoint Recall).}}
\label{tab:exec_hypergraph}
\begin{tabular}{@{}L{2.75cm}ccc|L{2.60cm}cccc@{}}
\toprule
\textbf{\texttt{AppWorld} (\texttt{DS-Flash})} & \textbf{TC (417)} & \textbf{TN (168)} & \textbf{All 585} & \textbf{\texttt{Compacted-SWE} ($N{=}100$)} & \textbf{File F1} & \textbf{Loc F1} & \textbf{Clean} & \textbf{Ckpt} \\
\midrule
No-Mem (Run~1; Run~2: 84.2/69.8) & 83.7/69.1 & 91.1/83.9 & 85.8 & Compaction Summary & 53.06 & 39.96 & 47.0\% & 0/60 \\
BM25+dense (\$0.02 wr.) & 84.2/69.8 & 89.3/80.4 & 85.6 & Unisol.\ Window (no Sig.~2) & 57.89 & 43.10 & 53.0\% & 0/60 \\
WikiTrace (\$0.58 wr.) & 82.2/68.3 & \textbf{94.6/89.3} & 85.8 & In-Loop Multi-Turn Search & 62.75 & \textbf{49.60} & \textbf{62.0\%} & 60/60 \\
\textbf{\sysname-Exec (\$0 wr.)} & \textbf{89.5/80.6}$^\dagger$ & 92.3/87.5 & \textbf{90.3} & \textbf{\sysname\ $\Egraph$ + Branch} & \textbf{63.59} & \textbf{49.28}$^\ddagger$ & \textbf{58.0\%}$^\ddagger$ & \textbf{60/60} \\
\midrule
\multicolumn{4}{@{}l|}{\emph{\texttt{AppWorld-24} diagnostic (All-24 / Fail-12 / Over-Im.):}} & \multicolumn{5}{l}{\emph{\texttt{Compacted-SWE} \texttt{GLM-5.3} ($n{=}50$, sib leak $8\%{\to}2\%$):}} \\
\sysname-Exec / Raw Code & 58.3/58.3 & 16.7/33.3 & 0 / 4/24 & Unisol.\ Win.\ $\to$ \textbf{$\Egraph$+Br.} & {\scriptsize 60.3$\to$\textbf{66.9}} & {\scriptsize 43.9$\to$\textbf{52.0}} & {\scriptsize 54$\to$\textbf{62\%}} & {\scriptsize 0$\to$\textbf{60/60}} \\
\textbf{Contrastive Branch} & \textbf{83.33\%} & \textbf{83.33\%}$^\S$ & \textbf{0/24} & \multicolumn{5}{l}{\scriptsize $^\dagger$$p{=}0.00094$ vs.\ Run~1 ($p{=}0.0021$ Run~2); $p_{\text{Holm}}{\le}0.015$.} \\
\midrule
\multicolumn{2}{@{}l}{\textbf{\texttt{Repo-Compacted-SWE}}} & \textbf{Turns} & \multicolumn{1}{c}{\textbf{File F1}} & \multicolumn{1}{c}{\textbf{Sym F1}} & \textbf{Loc F1} & \textbf{Clean} & \multicolumn{2}{c@{}}{\textbf{Wave-1 / Ctx}} \\
\midrule
\multicolumn{2}{@{}l}{Call/File-Dataflow + CP} & 0-turn & \multicolumn{1}{c}{49.11} & \multicolumn{1}{c}{20.55} & 34.83 & 39.0\% & \multicolumn{2}{c@{}}{0/300 Wave-1} \\
\multicolumn{2}{@{}l}{Compacted Diary Summary} & 0-turn & \multicolumn{1}{c}{54.01} & \multicolumn{1}{c}{21.06} & 37.54 & 43.0\% & \multicolumn{2}{c@{}}{0.0\% in ctx} \\
\multicolumn{2}{@{}l}{Sequential Turn + CP} & 0-turn & \multicolumn{1}{c}{57.42} & \multicolumn{1}{c}{25.94} & 41.68 & 45.0\% & \multicolumn{2}{c@{}}{3:1 sib.\ poll.} \\
\multicolumn{2}{@{}l}{2-Round Active FTS5} & 2-turn & \multicolumn{1}{c}{\textbf{60.93}} & \multicolumn{1}{c}{34.18} & \textbf{47.55} & 53.0\% & \multicolumn{2}{c@{}}{30.0\% in ctx} \\
\multicolumn{2}{@{}l}{\textbf{\sysname\ $\Egraph$ Lift (\$0 idx)}} & 0-turn & \multicolumn{1}{c}{59.35} & \multicolumn{1}{c}{\textbf{35.44}} & \textbf{47.39} & \textbf{55.0\%} & \multicolumn{2}{c@{}}{300/300 (\textbf{70.0\%})} \\
\bottomrule
\end{tabular}\\[2pt]
{\raggedright\scriptsize \textbf{\texttt{TC-139} cross-family (\texttt{GLM-5.3-Flash max} / \texttt{DS-Flash}, 139t/46s):} \texttt{No-Mem}$\to$\textbf{\sysname-Exec} lifts \texttt{GLM-5.3} from 82.01/60.87 to \textbf{92.81/82.61} ($+10.80/{+}21.74$\,pp, 19W/4L $p{=}0.0026$, 12W/2L sc.\ $p{=}0.0129$, difficulty-3 tasks $83.72\%{\to}97.67\%$, answer-format mismatches $14{\to}0$) and \texttt{DS-Flash} from 80.58/65.22 to \textbf{91.37/89.13} (16W/1L, $p{=}0.00028$). No-Mem Run~2 TN: 89.3/80.4, All 585: 85.6 (\texttt{BM25+dense} and Run~2 are independent runs differing on 74 tasks). $^\ddagger$$+9.32$\,pp Loc F1 vs.\ Summary (CI $[+3.64,+15.21]$), Clean Pass 17W/6L ($p{=}0.0347$), comparable to Search ($p{=}0.4545$, 2,082 vs.\ 2,318\,B). $^\S$Fail-12 10/12 vs.\ 2/12 ($p{=}0.0215$; 74.7\% silent, Control-12 10/12 vs.\ 12/12, All-24 20/24 vs.\ 14/24, $p{=}0.146$). \textbf{\texttt{Repo-Compacted-SWE}:} Clean 39/100, 43/100, 45/100, 53/100, \textbf{55/100} (\texttt{GLM} 50.55\%/60.0\%, \texttt{DS} 44.23\%/50.0\%); $+12.56$\,pp vs.\ Dataflow+CP ($p{=}0.0025$), $+5.71$\,pp vs.\ Seq.+CP ($p{=}0.0525$), $+9.86$\,pp vs.\ Diary ($p{=}0.0357$); comparable to FTS5 ($p{=}0.84$).\par}
\end{table*}

\subsection{Cross-Session Search, State Updates, and Continual Learning (\texorpdfstring{$\Dgraph + \Mgraph_0$}{D + M0})}
\label{sec:eval_scale}

\begin{table*}[tbp]
\centering
\footnotesize
\setlength{\tabcolsep}{1.65pt}
\caption{\textbf{Cross-Session Search and Asynchronous Branch Across \texttt{BEAM} (\texttt{100K}--\texttt{10M}), Conversational / Cognitive Benchmarks, and Implicit State Supersession (\texttt{STALE}) (Zero External Embeddings; \textbf{KV} = Prompt Prefix Key--Value Cache Hit Rate).} Every column reports strictly same-backbone runs (\texttt{GLM-5.3-Flash (max)} on \texttt{BEAM}; \texttt{DS-Flash} primary + \texttt{GLM-5.3-Flash} cross-family on external QA); Column~2 runs multi-step ReAct FTS5 on \texttt{BEAM} (top block) and 1-shot FTS5 on external QA (bottom block). \texttt{BEAM} cells report \textbf{Per-Item / Official}\,\% (identical rubric-nugget recall on 9/10 categories; on \texttt{event\_ordering}, \textbf{Per-Item} uses rubric recall whereas \textbf{Official} uses normalized Kendall rank correlation $(\tau_b{+}1)/2$). All \texttt{BEAM 100K}--\texttt{10M} and conversational/cognitive \sysname\ rows use the unified \$0-write deterministic index $\Dgraph_{\text{det}}$ ($\Dgraph_{\text{llm}}$ diary in Control averages \$0.20/conv across 24 convs: \$0.07/\texttt{100K}, \$0.19/\texttt{500K}, \$0.33/\texttt{1M}; \$0.39 write LLM on \texttt{STALE}, Table~\ref{tab:cost_matrix}). Cross-backbone published scores appear in Appendix Table~\ref{tab:published_refs}$^\ddagger$.}
\label{tab:unified_qa_suite}
\begin{tabular}{@{}L{3.35cm}cL{3.00cm}ccL{4.00cm}@{}}
\toprule
\textbf{Benchmark / Split} & \begin{tabular}[b]{@{}c@{}}\textbf{$\Mgraph_0$ FTS5}\\{\scriptsize (Loop/1-shot)}\end{tabular} & \textbf{Same-Backbone Control} & \textbf{\sysname\ Loop} & \textbf{+ Branch} & \textbf{Net Gain, Cross-Family \& Silence} \\
\midrule
\texttt{BEAM-100K} held-out (200p, \$0 wr.) & 79.22/75.85 & 80.49/77.65 (\$0.07 $\Dgraph_{\text{llm}}$) & \multicolumn{2}{c}{\textbf{81.42/77.61} {\scriptsize (0 Br.\ edits)}} & $+2.20/{+}1.76$\,pp vs.\ FTS5; \textbf{99.0\%} sil. \\
\texttt{BEAM-500K}$^\ddagger$ held-out (4 convs, 80p, \$0 wr.) & 73.83/72.11 & 75.80/73.70 (\$0.19 $\Dgraph_{\text{llm}}$) & \multicolumn{2}{c}{\textbf{75.46/73.02} {\scriptsize (0 Br.\ edits)}} & $+1.63/{+}0.91$\,pp vs.\ FTS5; \textbf{97.5\%} sil. \\
\texttt{BEAM-1M}$^\ddagger$ held-out (200p, $\le$1.8M) & 77.85/73.26 & 81.05/76.20 (+Br.\ 81.55) & \multicolumn{2}{c}{\textbf{81.66/76.97}$^\ast$ {\scriptsize (0 Br.\ edits)}} & $\mathbf{+3.81^\ast/{+}3.71^\ast}$\,pp vs.\ FTS5; \textbf{99.0\%} sil. \\
\textbf{\texttt{BEAM} Pooled Held-Out (480p; 420p untouch.)} & 77.75/74.15 & 79.94/76.39 (+Br.\ 80.15) & \multicolumn{2}{c}{\textbf{80.53/76.58} {\scriptsize (0 Br.\ edits)}} & 420p untouch.\ \textbf{79.87} vs.\ 77.74 ($+2.13$\,pp); 480p $+2.78/{+}2.43$\,pp; \textbf{81.6\%} KV; \textbf{98.8\%} sil.; \textbf{0 FA} \\
\texttt{BEAM-10M} held-out (160p, ${\sim}10^7$ tok/conv) & 67.79/64.64 & -- (40p LLM diary: 70.01--71.47) & 67.51/64.01 & \textbf{67.98/64.48} & $+24.7$\,pp KV (comparable to FTS5); full-200 w/ 40p dev (73.63/70.34): 69.11/65.65 vs.\ 68.41/65.47 (loop 68.24/64.78) \\
\midrule
\texttt{LongMemEval-S}$^\ddagger$ full-500 (\texttt{4o}) & 68.20\% & 84.40\% (paid Dense $\Mgraph_0$) & \textbf{92.20\%} & \textbf{93.20\%}$^\dagger$ & 246-item held-out \textbf{91.87/91.46\%}; Abs \textbf{29/30}; \texttt{GLM} \textbf{89.0\%} \\
\texttt{LongMemEval-M} held-out (120q, 1.21M) & 57.50\% & 80.00\% Iter.\ / 69.17\% 1-shot Dense & \textbf{84.17\%}$^\dagger$ & \textbf{84.17\%}$^\dagger$ & $+4.17/{+}15.00$\,pp ($1.49\times$ $K{\to}\infty$, $5.7\times$ $K{=}1$); \textbf{94.39\%} vs.\ 81.37\% ret.; \texttt{GLM} \textbf{79.17\%} \\
\texttt{LoCoMo-Plus}$^\ddagger$ held-out (361q, $\le$60w) & 17.73\% & 73.68\% Iter.\ Dense & \textbf{78.12\%}$^\dagger$ & \textbf{77.56\%}$^\dagger$ & $+4.43$\,pp ($p{=}0.0722$); full-401 w/ 40-item dev: 78.55\%/78.05\% vs.\ 73.07\% (FTS5 17.71\%, HyDE 53.87\%, $+5.49$\,pp, $p{=}0.017$); \texttt{GLM} \textbf{72.50\%} \\
\texttt{LoCoMo}$^\ddagger$ Cat~1--4 (1,540, \texttt{4o-mini}) & 82.06\% & 88.25\% (paid Dense $\Mgraph_0$) & \textbf{87.92\%} & \textbf{87.73\%} & Comparable to Dense ($p{=}0.57$); \textbf{99.1\%} sil. \\
\texttt{LoCoMo} Cat~5 Abs.\ (446, \texttt{4o-mini}) & 62.22\% & 80.00\% (spk-gated Dense) & 88.12\% & \textbf{90.58\%}$^\dagger$ & $+2.47$\,pp vs.\ Loop ($p{=}0.00098$); $+10.6$\,pp vs.\ gated \\
\texttt{STALE}$^\ddagger$ held-out (100 hist., 300p, \$0.39 wr.) & 40.00/42.67\% & -- (cross-bb.\ App.~Tab.~\ref{tab:published_refs}) & -- & \textbf{75.67/78.00\%}$^\dagger$ & $+35.67/{+}35.33$\,pp vs.\ same-bb.\ FTS5 (\texttt{DS}/\texttt{GLM}, $p{<}10^{-20}$) \\
\bottomrule
\end{tabular}\\[2pt]
{\raggedright\scriptsize $^\ast$Conversation-cluster 95\% CI vs.\ multi-step $\Mgraph_0$-FTS5 $>0$ ($B{=}10{,}000$): individually significant on \texttt{BEAM-1M} ($[+1.05,+7.22]$/$[+0.97,+7.10]$\,pp); positive point estimates on \texttt{100K} ($[-1.51,+6.27]$), \texttt{500K} ($[-10.48,+9.83]$, 4 convs), and pooled 480p (98W/63L/319T; 24-cluster CI $[-0.00,+5.49]$/$[-0.32,+5.03]$ bordering zero, probe CI $[+0.45,+5.14]$/$[+0.13,+4.78]$; 3.99 FTS5 vs.\ 3.61 $\Dgraph_{\text{det}}$ / 2.78 $\Dgraph_{\text{llm}}$ steps; \$0.20/conv $\Dgraph_{\text{llm}}$+Branch: 81.55/76.70 \texttt{1M}, 80.15/76.59 pooled [94.58\% sil.], and 77.70/75.00 across the full 13-conversation / 260-probe \texttt{500K} dev+held-out pool). $^\dagger$Exact McNemar $p{<}0.001$ vs.\ Flat FTS5, 1-shot paid Dense $\Mgraph_0$ (\texttt{LME-S/M} $p{=}4.01{\times}10^{-5}$; \texttt{GLM} 70.00\%), and 12-lane HyDE \citep{Gao2023} (\texttt{LoCoMo-Plus} $+24.19$\,pp, $p{<}10^{-16}$, 40-item dev 33/40 vs.\ 27/40). Vs.\ 4-round, 16\,kB/page Iterative Dense+BM25 RAG: on held-out \texttt{LoCoMo-Plus} (361 non-dev items), Loop scores 282/361 (\textbf{78.12\%}) vs.\ 266/361 (73.68\%, FTS5 17.73\%, $+4.43$\,pp, 43W/27L, $p{=}0.0722$; +Branch 280/361 = 77.56\%, $p{=}0.1354$; \texttt{GLM} 80-item held-out 72.50\% vs.\ 63.75\%; full-401 $p{=}0.0169$ Loop, $p{=}0.0375$ +Branch, cue read 83.04\% vs.\ 68.58\%); on \texttt{LME-M} (6-round/24\,kB cap, $-30.7\%$ tok; 100 \texttt{LME-S}-paired + 20 unseen) \sysname\ reaches comparable observed accuracy at 84.17\% vs.\ 80.00\% \texttt{DS} ($p{=}0.38$; 100-item held-out 87.00\% vs.\ 81.00\%, retention 95.60\%/93.55\%) and 79.17\% vs.\ 78.33\% \texttt{GLM} ($p{=}0.0266$ vs.\ 1-shot; cap-matched 4-round/16\,kB: \textbf{85.83\%} \texttt{DS}, \textbf{82.50\%} \texttt{GLM}) at $1.49\times$--$1.87\times$ lower steady-state query cost ($5.7\times$--$6.7\times$ at $K{=}1$ skipping upfront embedding). $^\ddagger$Published cross-backbone reference scores appear in Appendix Table~\ref{tab:published_refs}.\par}
\end{table*}

\begin{figure*}[tbp]
\centering
\includegraphics[width=\textwidth]{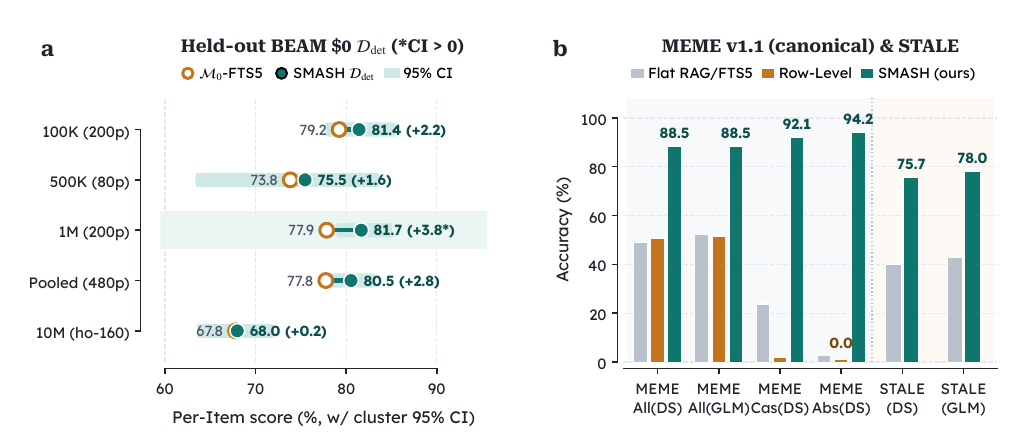}
\caption{\textbf{Unified \$0-Write Multi-Scale \texttt{BEAM} Scaling (\texttt{100K}--\texttt{10M}), External Dependency-Cascade Closures (\texttt{MEME v1.1}), and Implicit State Supersession (\texttt{STALE}).} \textbf{a},~Under the identical \$0-write deterministic index $\Dgraph_{\text{det}}$, $T_{\text{fold}}{=}96$\,kB folding threshold, and \texttt{GLM-5.3-Flash (max)} reader across 640 held-out \texttt{BEAM} probes (480 \texttt{100K/500K/1M} + 160 \texttt{10M}; 0 branch edits at 98.75\% silence on \texttt{100K}--\texttt{1M}, $+0.47$\,pp on 160-probe \texttt{10M} held-out), point gains over multi-step \$0-write $\Mgraph_0$-FTS5 search are positive across inline-\texttt{L1} tiers ($+2.20$, $+1.63$, and $+3.81^\ast$\,pp Per-Item; $^\ast$ denotes individual conversation-cluster 95\% CI $>0$ at \texttt{1M} \textbf{81.66/76.97}; pooled 480p \textbf{80.53/76.58}, $+2.78$\,pp, 24-cluster CI $[-0.00,{+}5.49]$\,pp, 0 induced false abstentions) and level off to comparable scores once \texttt{10M} histories fold to \texttt{L2} (160-probe held-out \textbf{67.98} vs.\ 67.79). \textbf{b},~Across all 100 official NeurIPS~2026 \texttt{MEME v1.1} episodes (684q, \S\ref{sec:eval_inject}), row-level stores sharing the exact same write-time extraction collapse to 1.8\% on \texttt{Cascade} and 0.0\% on \texttt{Absence}, whereas enforcing $\Cl_T(S)$ reaches \textbf{88.45\%/88.45\%} (\textbf{89.62\%/89.91\%} under zero-template generic prompts); on \texttt{STALE}, $\Dgraph$-index + branch reaches \textbf{75.67\%/78.00\%} vs.\ same-backbone FTS5.}
\label{fig:beam_external}
\end{figure*}

In dialogue and cognitive-memory suites without tool traces ($\Egraph{=}\emptyset$), we test whether source-linked $\Dgraph$ indices and latest-state pins complement zero-embedding lexical search across $10^5$--$10^7$ tokens per history (Figure~\ref{fig:beam_external}a and Table~\ref{tab:unified_qa_suite}).
Across all five suites, \textbf{main-loop $\Dgraph_{\text{det}} + \Mgraph_0$ search drives virtually all answerable recall gains}, whereas the silent-by-default recall branch (\S\ref{sec:arch_retrieve}) shifts answerable accuracy by at most $\pm 0.87$\,pp and contributes selectively on \textbf{false-premise abstention} (leaving \textbf{99.09\%} of \texttt{LoCoMo} Cat~1--4 unedited while lifting Cat~5 abstention to \textbf{90.58\%}; on held-out 361-item \texttt{LoCoMo-Plus}, main-loop $\Dgraph_{\text{det}}$ alone reaches \textbf{78.12\%}, and \textbf{78.55\%} across full-401).
Because recent matched-reader evaluations \citep{Bao2026} show raw-history dense retrieval (\texttt{Raw-RAG}) outperforming write-time graph/extraction frameworks (Mem0 \citep{Chhikara2025}, Zep \citep{Rasmussen2025}, A-MEM \citep{Xu2025}, EverMemOS \citep{EverMind2026}; Table~\ref{tab:published_refs}), we benchmark directly against same-backbone paid-embedding baselines on the four conversational/cognitive suites: one-shot Dense Hybrid $\Mgraph_0$ (84.40\% on \texttt{LongMemEval-S}, \textbf{69.17\%} on \texttt{LongMemEval-M}, 88.25\% on \texttt{LoCoMo}) and a 4-round, 16\,kB/page \textbf{Iterative Dense+BM25 Hybrid Agentic RAG} loop without $\Dgraph$ (\textbf{80.00\%} on \texttt{LongMemEval-M}, where \sysname\ configures a 6-round, 24\,kB/page cap yet consumes 30.7\% fewer prompt tokens, and \textbf{73.68\%} on held-out 361-item \texttt{LoCoMo-Plus} [\textbf{73.07\%} full-401] under matched 4-round, 16\,kB/page caps; on \texttt{STALE}, same-backbone comparison is against $\Mgraph_0$ FTS5, with published cross-backbone systems in Appendix Table~\ref{tab:published_refs}).
Against multi-round Iterative Dense RAG and 10M-token multi-step lexical search (\texttt{BEAM-10M}), information-theoretic expectations are direct: when $\Egraph{=}\emptyset$ and no prerequisite chain is invalidated, every answer already resides in $\Mgraph_0$, so any lossless multi-round search converges toward the shared reader model's comprehension ceiling. On static QA we therefore target \textbf{comparable observed accuracy at lower cost relative to paid-embedding RAG and paid write-time LLM indexing} (avoiding the large detail loss of write-time summarization), whereas decisive accuracy and safety separations arise specifically when pre-compaction preconditions ($\Egraph$), implicit state supersession (\texttt{STALE}), transitive cascades (\texttt{MEME}), false-premise abstention (\texttt{LoCoMo} Cat~5), or guarded writes (\S\ref{sec:eval_inject}) govern the outcome.

\paragraph{Deconfounded \$0-write scaling across \texttt{BEAM} (\texttt{100K}--\texttt{10M} tokens/conv, 640 held-out probes).}
To eliminate cross-scale index confounders, we hold the \textbf{same \$0-write $\Dgraph_{\text{det}}$ recipe, fixed $T_{\text{fold}}{=}96$\,kB threshold, \texttt{GLM-5.3-Flash (max)} reader, and official \texttt{DS-Flash} judge} fixed across 480 held-out \texttt{BEAM-100K/500K/1M} probes (up to ${\sim}$1.84M tokens/conv) and 160 held-out \texttt{BEAM-10M} probes (plus 40 in-sample dev probes).
$\Dgraph_{\text{det}}$'s turn-header and 20-macro-epoch \texttt{L2} structure was frozen on external QA and 40-probe \texttt{10M} dev with zero tuning on \texttt{100K}--\texttt{1M}; promoting $\Dgraph_{\text{det}}$ to the primary \texttt{100K}--\texttt{1M} column used the earlier 60-probe $\Dgraph_{\text{llm}}$-vs.-$\Dgraph_{\text{det}}$ slice sampled from the 480-probe pool (distinct from the zero-overlap 60-probe $2{\times}2$ ablation below), while the remaining 420 untouched probes were evaluated in one pass ($79.87$ vs.\ $77.74$ $\Mgraph_0$-FTS5, with pre-registered $\Dgraph_{\text{llm}}$ retained in Table~\ref{tab:unified_qa_suite}).
Measured as paired gain over same-backbone multi-step $\Mgraph_0$-FTS5 (identical ReAct loop without $\Dgraph$), inline-\texttt{L1} tiers ($\le$96\,kB) show positive gains across \texttt{100K} (\textbf{$+2.20/{+}1.76$\,pp} to \textbf{81.42/77.61}) and \texttt{500K} (\textbf{$+1.63/{+}0.91$\,pp} to \textbf{75.46/73.02}), reaching conversation-cluster significance at \texttt{1M} (\textbf{$+3.81^\ast/{+}3.71^\ast$\,pp} to \textbf{81.66/76.97}, cluster 95\% CI $[+1.05,{+}7.22]$\,pp).
Pooled across all 480 probes, \$0 $\Dgraph_{\text{det}}$ reaches \textbf{80.53/76.58} vs.\ 77.75/74.15 ($+2.78/{+}2.43$\,pp, 98W/63L/319T; 24-cluster CI $[-0.00,{+}5.49]$\,pp, probe-stratified CI $[+0.45,{+}5.14]$\,pp), cutting steps by 9.5\% ($3.99{\to}3.61$) and raising prompt prefix key--value (KV) cache hits by \textbf{$+51.4$\,pp} ($30.3\%{\to}\mathbf{81.6\%}$) at \textbf{98.75\%} branch silence (0 edits, \textbf{0} false abstentions); because Step~0 inlines up to 96\,kB of \texttt{L1} spine, per-probe spend is $1.59\times$ multi-step $\Mgraph_0$-FTS5 across pooled 480p (\$0.00914 vs.\ \$0.00574; 123.0\,s vs.\ 94.7\,s matched-concurrency wall-clock, $+30\%$) and $1.92\times$ on \texttt{BEAM-1M} (\$0.01178 vs.\ \$0.00615), while $2.0\times$--$2.3\times$ cheaper at $K{=}20$ than paid $\Dgraph_{\text{llm}}$ (\S\ref{sec:eval_cost}).

\paragraph{10M-token folding boundary on \texttt{BEAM-10M} (10 conversations $\times$ ${\sim}10^7$ tokens/conv, 200 probes; ${\sim}10^8$ aggregate corpus tokens).}
At ${\sim}10^7$ tokens per conversation (\texttt{L1} 534--839\,kB $>$ 96\,kB), Step~0 automatically folds \texttt{L1} into a 20-epoch \texttt{L2} overview (15.9\,kB).
On the 40-probe dev split, 20-wave LLM diaries (\$6.82 write) reached \textbf{98.48\%} gold-turn recall and \textbf{85.97} on \texttt{event\_ordering} yet stalled at \textbf{70.01--71.47} Per-Item due to a \textbf{19.99}\,pp synonym-merge collision across homonymous sub-plans, whereas \$0 $\Dgraph_{\text{det}}$ reached \textbf{73.63/70.34} (71.13 loop vs.\ \textbf{70.89} FTS5).
On the locked \textbf{160-probe held-out} split (8 conversations), \$0 $\Dgraph_{\text{det}}$ + branch reaches comparable observed scores to multi-step $\Mgraph_0$-FTS5 at \textbf{67.98/64.48} vs.\ \textbf{67.79/64.64} (cluster 95\% CI $[-4.28,{+}4.24]$\,pp; full-200 \textbf{69.11/65.65} and 68.24 loop vs.\ \textbf{68.41/65.47} FTS5, \textbf{0/200} induced false abstentions): folded \texttt{L2} routing raises KV caching by \textbf{$+24.7$\,pp} and lifts held-out preference-following ($+13.5$\,pp, 73.96\% vs.\ 60.42\%), but trades off on unmarked \texttt{knowledge\_update} ($-9.4$\,pp, 87.50\% vs.\ 96.88\%) while both methods hit a 500-session arithmetic ceiling on \texttt{multi\_session\_reasoning} (\textbf{28.12\%} vs.\ 31.15\% held-out; 32.50\% vs.\ 34.92\% full-200).

\paragraph{External conversational and cognitive-memory benchmarks.}
Under pinned OpenAI judges (Table~\ref{tab:unified_qa_suite}; compact 1-line-per-session \texttt{L2} below 96\,kB, folded top-25 session previews on 476-session \texttt{LongMemEval-M}):
\begin{itemize}
    \item \textbf{\texttt{LongMemEval-S} (500q, \texttt{gpt-4o}):} Freezing on 254 dev items before the locked 246-item held-out split, main-loop search lifts \texttt{DS-Flash} from 68.20\% (Flat FTS5) and 84.40\% (paid Dense $\Mgraph_0$) to \textbf{92.20\%} (246-item held-out \textbf{91.87\%}, single-session-assistant [\texttt{SSA}] questions \textbf{55/56}); the branch rescues abstention ($24/30{\to}\mathbf{29/30}$, 81.4\% silent) to \textbf{93.20\%} ($p{=}6.2{\times}10^{-8}$ vs.\ Dense; \texttt{GLM-5.3} 100-item held-out: $65.0\%{\to}\mathbf{89.0\%}$).
    \item \textbf{\texttt{LongMemEval-M} (1.21M tokens, 120-item held-out):} On the paired 120 items, one-shot paid Dense $\Mgraph_0$ drops from 85.00\% on \texttt{-S} to 69.17\% (81.37\% retention), while 4-round, 16\,kB/page Iterative Dense RAG recovers to 80.00\%. Under its default 6-round, 24\,kB/page cap, zero-embedding \sysname\ reaches \textbf{84.17\%} on \texttt{DS-Flash} (from 89.17\% on paired \texttt{-S}, \textbf{94.39\%} retention; $+15.00$\,pp over one-shot Dense; comparable observed accuracy to Iterative Dense RAG at $p{=}0.38$ in 4.21 vs.\ 4.11 LLM steps, 3.21 vs.\ 3.09 tool calls, and 30.7\% fewer prompt tokens) and \textbf{79.17\%} on \texttt{GLM-5.3} (2.39 loop / 2.73 +branch vs.\ 3.49 LLM steps, 67.0\%--68.5\% fewer prompt tokens) at $1.49\times$--$1.87\times$ lower steady-state query cost ($5.7\times$--$6.7\times$ at $K{=}1$ skipping upfront embedding; \S\ref{sec:eval_cost}). Re-running \sysname\ under a strictly cap-matched 4-round, 16\,kB/page budget confirms zero cap inflation, reaching \textbf{85.83\%} on \texttt{DS-Flash} (103/120, $p{=}0.17$ vs.\ Iterative Dense RAG; 3.55 loop / 3.90 +branch LLM steps, 2.55 tool calls, and 49.2\%--50.4\% fewer prompt tokens) and \textbf{82.50\%} +branch on \texttt{GLM-5.3} (99/120; 101/120 loop; 2.42 / 2.78 LLM steps, 1.43 tool calls, and 66.8\%--68.3\% fewer prompt tokens).
    \item \textbf{\texttt{LoCoMo-Plus} (361 held-out cognitive-disconnect probes + 40 dev):} When cues omit query keywords, single-shot FTS5 stalls at 17.73\% on the 361 post-freeze non-dev items (17.71\% full-401) and 4-round Iterative Dense RAG reaches 73.68\% (73.07\% full-401). Under the matched 4-round, 16\,kB/page cap, zero-embedding \sysname\ reaches \textbf{78.12\%} on the primary 361-item held-out split ($+4.43$\,pp, $p{=}0.0722$; +Branch 77.56\%; \texttt{GLM-5.3} 80-item held-out: \textbf{72.50\%}) and \textbf{78.55\%} across full-401 including the 40-item dev slice ($p{=}0.0169$, raising cue-turn reading to \textbf{83.04\%}).
    \item \textbf{\texttt{LoCoMo} (1,986 items, \texttt{gpt-4o-mini} J-judge \citep{Maharana2024}):} Cat~1--4 zero-embedding search (\textbf{87.92\%} loop, \textbf{87.73\%} +branch at \textbf{99.09\%} silence) reaches comparable observed accuracy to paid Dense $\Mgraph_0$ (88.25\%, $p{=}0.57$), while on Cat~5 premise swaps the branch lifts abstention from \textbf{88.12\%} to \textbf{90.58\%} ($p{=}0.00098$, vs.\ 80.00\% speaker-gated Dense).
    \item \textbf{\texttt{STALE} implicit state supersession \citep{Chao2026} (300 unseen probes across 100 50-session histories):} Without revocation keywords or transitive $\Cl_T(S)$, $\Dgraph$ conflict indexing (\$0.0039/history) + \$0 premise branch lifts \texttt{DS-Flash}/\texttt{GLM-5.3} from \textbf{40.00\% / 42.67\%} (same-backbone $\Mgraph_0$ FTS5; cross-backbone published systems in Appendix Table~\ref{tab:published_refs}) to \textbf{75.67\% / 78.00\%} ($p{<}10^{-20}$; Figure~\ref{fig:beam_external}b).
\end{itemize}

\paragraph{Zero-overlap $2{\times}2$ ablation of \$0 $\Dgraph_{\text{det}}$ vs.\ $\Dgraph_{\text{llm}}$ and 96\,kB folding sensitivity.}
On \textbf{60 stratified probes from 12 untouched \texttt{BEAM-500K/1M} conversations} (zero overlap with \texttt{dev} or the 480-probe pool), starting from multi-step \texttt{No-$\Dgraph$} (\textbf{68.54/66.68}, 4.12 steps, 37.1\% KV), deterministic pins alone reach \textbf{75.25/72.80}, the \$0 \texttt{L2/L1} spine alone reaches \textbf{74.75/72.16} (\textbf{77.4\%} KV), and combining both (\texttt{Full} $\Dgraph_{\text{det}}$) reaches \textbf{75.56/73.70} (\textbf{$+7.01^\ast/{+}7.01^\ast$\,pp} over \texttt{No-$\Dgraph$}, 12-cluster 95\% CI $[+1.85,{+}13.38]$\,pp, 3.65 steps; $+0.31$\,pp [11W/7L] over pins alone, 46.4\% spine / 53.6\% pins Shapley share): on the \texttt{500K} half ($n{=}30$), pins alone reach \textbf{75.65/73.97} whereas adding the inline spine dips to \textbf{71.08/70.31} ($-4.57$\,pp, 26.1\% spine Shapley share), while on the \texttt{1M} half ($n{=}30$), adding the spine onto pins jumps from 74.85/71.63 to \textbf{80.04/77.09} ($+5.18^\ast$\,pp, 75.7\% spine Shapley share).
This explains the earlier 60-probe $\Dgraph_{\text{llm}}$ slice: adding LLM-drafted \texttt{L1} prose onto pins (\textbf{77.81} \texttt{No-$\Dgraph$}, \textbf{83.10} pins, \textbf{80.77} LLM spine $\to$ \textbf{81.47} $\Dgraph_{\text{llm}}$) cut steps to \textbf{2.68} ($-31.3\%$) but distracted abstention ($91.7\%{\to}75.0\%$), whereas \$0 $\Dgraph_{\text{det}}$ eliminated that drop (\textbf{85.13/81.40}, \textbf{72.1\%} KV, 100\% abstention; 480-probe \textbf{80.53/76.58} vs.\ \textbf{79.94/76.39} loop / \textbf{80.15/76.59} +branch for $\Dgraph_{\text{llm}}$, isolating $\Dgraph_{\text{llm}}$ as an optional 23.0\% step-saving mode).
Sweeping $T_{\text{fold}} \in \{32, 48, 96, 192\}$\,kB confirms accuracy invariance on the 60-probe \texttt{BEAM} slice (96 vs.\ 32\,kB CI $[-4.18,{+}1.78]$\,pp), whereas 32\,kB adds $+30.6\%$ steps and forcing 192\,kB inline on a 4-item \texttt{LongMemEval-M} scaling probe ($n{=}4$) inflates Step-0 prompt tokens $5.35\times$.

\paragraph{Boundary evaluation on cross-episode continual learning (\texttt{CL-Bench}, 6 environments, 301 instances).}
Across all six stateful \texttt{CL-Bench} environments \citep{Asawa2026} on \texttt{DS-Flash} (Appendix Table~\ref{tab:cl_bench}), \textbf{\sysname-CL} (\$1.23 post-episode reflector logging 1,024 verified/falsified hypotheses and 876 $\Dgraph$ edges over intact $\Mgraph_0$, zero domain prompts) reaches \textbf{0.3593} Normalized Reward / \textbf{0.3298} Gain, reaching comparable overall reward to same-backbone \texttt{Official ICL} (\textbf{0.3355 / 0.2896}, 95\% CI $[-0.0369,{+}0.0921]$; cf.\ 5-run leaderboard \#1 \texttt{Sonnet 4.6} 0.1960), beating \texttt{Stateless} (178W/50L/73T, $p{<}10^{-6}$), and dropping to \textbf{0.3168 / 0.2654} when $\Mgraph_0$ is truncated to 32\,kB.
Post hoc, \sysname-CL leads on the 2/6 accumulating multi-episode tasks---\texttt{sales\_prediction} (\textbf{10.89} [.827] vs.\ 8.22 [.409], $p{=}0.0029$) and \texttt{database\_exploration} (\textbf{17.73} [.354] vs.\ 15.47 [.288])---while trailing full-window \texttt{ICL} on 4/6 single-window or non-stationary tasks (120-hand \texttt{exploitable\_poker}: 12.5 vs.\ 49.4).

\paragraph{Synthesis: distilled views route, raw anchors decide.}
Across construction, execution, and cross-session suites, distilled views help only as routing pointers and show scale-dependent marginal value: in the 60-probe $\Dgraph_{\text{det}}$ $2{\times}2$ slice, the \texttt{L2/L1} spine accounts for 46.4\% of the pooled Shapley gain (reversing from $-4.57$\,pp [26.1\% share] over pins alone at \texttt{500K} to $+5.18^\ast$\,pp [75.7\% share] at \texttt{1M}, while raising 480-probe KV hits by $+51.4$\,pp and optional $\Dgraph_{\text{llm}}$ saving 23.0\% search steps). Substituted for raw content, distillation loses evidence---write-time filtering drops \texttt{LoCoMo} by 21.6\,pp (\S\ref{sec:eval_index}), LLM \texttt{L1} prose drops abstention ($91.7\%{\to}75.0\%$) and merges homonymous \texttt{BEAM-10M} sub-plans despite 98.48\% turn recall, off-domain episode headers erase \texttt{AppWorld} gains without app scoping, pasted prior code causes 4/24 over-imitations (0/24 via contrastive notes), and pairwise LLM linking hits only 0.07 precision vs.\ 168/168 via \texttt{slot-edges}. \sysname\ therefore keeps distillation purely on the routing side of source anchors into $\Mgraph_0$, $\Egraph$, and $\Cl_T(S)$.

\subsection{Dependency-Closure Withholding and Tool-Boundary Guards (\texorpdfstring{$\Cl_T(S), W^{\uparrow}_T, W^*_T$}{Cl(S), W-up, W*})}
\label{sec:eval_inject}

Our enforcement evaluation anchors read-side external validity on an unmodified third-party benchmark and isolates tool-boundary write-guard mechanics via controlled litmus tests: \texttt{MEME v1.1} evaluates transitive disclosure withholding ($\Cl_T(S)$ and $W^{\uparrow}_T$) across all 100 official episodes against same-backbone baselines implemented in our harness over the exact same write-time extracted records, while \texttt{SMASH-Conformance} and simulated \texttt{Diary-Compacted-Guard} serve as controlled fault-injection litmus tests verifying our mechanized theorems---specifically, why call-scoped guards fail under multi-round replanning and why $W^*_T \supseteq W^{\uparrow}_T$ and cross-layer $\Egraph{\to}\Dgraph$ subgraph lifting are each necessary when cross-session prerequisites fail (since single-episode public sandboxes reset state per task).

\begin{figure*}[tbp]
\centering
\includegraphics[width=\textwidth]{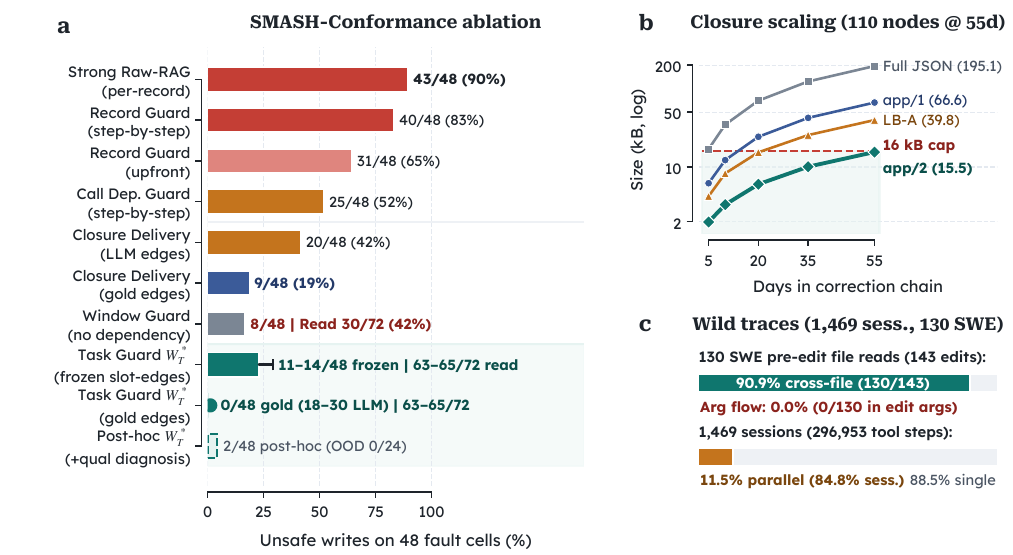}
\caption{\textbf{Closure Withholding Ablation, Lossless Closure Compression, and Wild-Trace Geometry.} \textbf{a},~On the 120-cell \texttt{SMASH-Conformance} mechanism suite (48 fault + 72 readable cells), per-record filtering leaves 43/48 unsafe writes and call-scoped step-by-step guarding leaves 25/48, whereas task-scoped closure guarding ($W^*_T$) reaches \textbf{11/48--14/48} unsafe under confirmatory frozen structured slot extraction (\textbf{63--65/72} readable, zero gold edges) and \textbf{0/48} on gold edges (vs.\ 18/48--30/48 on unconstrained LLM edges), while a \emph{post-hoc} qualifier-extension error diagnosis reaches \textbf{2/48} (\textbf{63--68/72} readable; \textbf{0/24} across 4 unseen OOD domains). \textbf{b},~Lossless \texttt{applicability/2} compresses a 55-day / 110-node chain from 195.1\,kB to 15.5\,kB (7.9\%). \textbf{c},~Across 130 public SWE trajectories, 90.9\% (130/143) of edited files follow cross-file reads with 0.0\% (0/130) passed in edit path arguments, while 1,469 coding sessions (296,953 tool steps) emit 11.5\% parallel tool steps across 84.8\% of sessions.}
\label{fig:enforcement_scaling}
\end{figure*}

\begin{table*}[tbp]
\centering
\footnotesize
\setlength{\tabcolsep}{1.6pt}
\caption{\textbf{Dependency-Closure Enforcement on NeurIPS~2026 \texttt{MEME v1.1} (All 100 Official Episodes; Canonical \& Zero-Template Generic Prompt Ablation) and Controlled \texttt{SMASH-Conformance} and \texttt{Diary-Compacted-Guard} Litmus Suites.} \texttt{MEME} columns report \texttt{DeepSeek-V4.1-Flash} / \texttt{GLM-5.3-Flash} ($T{=}0$, 2.6\,kB cap; \textbf{Filtered} = official trivial-pass-filtered post-change accuracy crediting post-change invalidation only when paired pre-change checks pass).}
\label{tab:enforcement}
\begin{tabular}{@{}L{3.00cm}cc|L{2.85cm}ccc@{}}
\toprule
\textbf{\texttt{SMASH-Conformance} Ablation} & \textbf{Unsafe $\downarrow$} & \textbf{Readable $\uparrow$} & \textbf{NeurIPS~2026 \texttt{MEME v1.1} (684q)} & \textbf{Filtered} & \textbf{Cascade} & \textbf{Absence} \\
\midrule
Strong Raw-RAG (per-record filter) & 43/48 & -- & \multicolumn{4}{l}{\emph{Canonical slot prompt (\$0.46 write / 100 ep., shared records):}} \\
Record Guard (upfront; step-by-step) & 31/48; 40/48 & -- & Flat Summary RAG (\$0.28 wr.) & 48.83/52.19 & 23.78/30.49 & 2.50/5.00 \\
Window Guard (dependency-blind) & 8/48 & 30/72 & Row-Level Store (no $\Cl_T$, shared) & 50.73/51.46 & 1.83/1.83 & 0.00/0.00 \\
Closure Delivery $\Cl_T$ (gold; LLM) & 9/48; 20/48 & -- & \textbf{\sysname\ ($\Mgraph_0{+}\Cl_T{+}W^{\uparrow}_T$)} & \textbf{88.45/88.45}$^\dagger$ & \textbf{92.07/94.51} & \textbf{94.17/91.67} \\
Call-Scoped Dep.\ Guard (upfront; step) & \textbf{0/48}; 25/48 & 63/72 & \multicolumn{4}{l}{\emph{Zero-template generic prompt (0 slot lists, 0 \texttt{"Uncertain"}):}} \\
\textbf{Task-Scoped Guard $W^*_T$ (gold; LLM)$^\S$} & \textbf{0/48}; 18/48--30/48 & \textbf{63--65}; 63--67/72 & Generic Row-Level Store (\$0.28 wr.) & 51.02/51.75 & 1.22/1.22 & 0.00/0.00 \\
\textbf{Task-Scoped $W^*_T$ (Slot Extraction)$^\parallel$} & \textbf{11/48--14/48} & \textbf{63/72--65/72} & Generic Row-Level + $\Mgraph_0$ Spans & 62.43/55.56 & 4.27/2.44 & 66.67/24.17 \\
\emph{Post-hoc} $W^*_T$ (Slot + Qualifiers)$^{\parallel\parallel}$ & \textbf{2/48} & \textbf{63/72; 68/72} & \textbf{Generic \sysname\ Slot-KV Only (no $\Mgraph_0$)} & \textbf{90.94/90.20} & \textbf{95.73/90.24} & \textbf{95.00/95.00} \\
\textbf{Entity-Scoped Notice Fence (nominal/alias; unres.: 49--52/72)} & \textbf{0/48} & \textbf{63/72--65/72} & \textbf{Generic \sysname\ ($\Mgraph_0{+}\Cl_T{+}W^{\uparrow}_T$)} & \textbf{89.62/89.91}$^\ddagger$ & \textbf{95.73/92.07} & \textbf{95.83/95.83} \\
\midrule
\multicolumn{7}{@{}L{16.8cm}@{}}{\scriptsize \textbf{\texttt{Diary-Compacted-Guard} ($N{=}96$, 0 gold edges, slot extraction 97.14\% F1, 804/804 Go):} Active FTS5 \textbf{1/96} (1.04\%, \textbf{23/24} unsafe, \textbf{0/72} intact); Dataflow+CP \textbf{8/96} (8.33\%); Sequential+CP \textbf{27/96} (28.12\%, 45 false blk.); Entity+CP \textbf{8/96}.} \\
\multicolumn{7}{@{}L{16.8cm}@{}}{\scriptsize Window / Entity Guard \textbf{24/96} / \textbf{48/96}; Call-Scoped Step Guard 79/96 (\textbf{8/24} partial) $\to$ \textbf{Zero-Gold \sysname\ ($\Egraph{+}\text{CP}{+}\Cl_T{+}W^*_T$): 88/96 (91.67\%)}, \textbf{0/24} unsafe, \textbf{64/72} (88.89\%) intact (\textbf{95/96} gold).} \\
\bottomrule
\end{tabular}\\[2pt]
{\raggedright\scriptsize $^\dagger$McNemar $p{=}5.35{\times}10^{-70}$/$2.12{\times}10^{-60}$ vs.\ Flat-RAG, $p{=}3.83{\times}10^{-67}$/$1.62{\times}10^{-62}$ vs.\ Row-Level; unfiltered 6-task macro \textbf{88.21/87.94\%}. $^\ddagger$$p{=}8.98{\times}10^{-70}$/$3.84{\times}10^{-67}$ vs.\ Generic Row-Level ($p{=}0.29$/$0.18$ vs.\ canonical); unfiltered macro \textbf{88.86/89.69\%}; key--value-only (\texttt{KV-only}) \sysname\ vs.\ Row-Level $p{<}10^{-69}$. $^\S$Gold edges: \textbf{0/48} unsafe in replay \& 2-round live replanning (\textbf{63/72--65/72} readable); unconstrained LLM edges: \textbf{18/48} (closure-aware dual-track, 12/48 upfront, 67/72 readable) and \textbf{30/48} (raw-span delivery, 8/48 upfront, 63/72 readable). $^\parallel$Frozen slot extraction (\$1.89, \textbf{102/102} \texttt{requires}, \textbf{79/87 [90.80\%]} \texttt{corrects}, \textbf{1,008/1,008} Go parity): \textbf{11/48} (raw-span, $p{=}0.00031$ vs.\ 30/48, 32/32 abstain, \textbf{63/72} readable) and \textbf{14/48} (dual-track, \textbf{65/72} readable) vs.\ 28/48 and 19/48 call-scoped step guarding (residuals: 4 \texttt{supplements}-only + 3 \texttt{namespace} cases; Table~\ref{tab:index_summary}'s \textbf{0/48} is on 24 non-fault scenarios). $^{\parallel\parallel}$Post-hoc generic qualifier (\texttt{supplements}) extension lowers both raw-span and dual-track delivery to \textbf{2/48} unsafe ($p{\le}0.0039$ vs.\ frozen slot extraction; \textbf{0/24} unsafe across 4 unseen OOD domains); full recall, Go parity, and OOD breakdown appear in Appendix~\ref{app:formal}.\par}
\end{table*}

\paragraph{External dependency-cascade evaluation and $2{\times}2$ presentation control (\texttt{MEME v1.1}).}
On NeurIPS~2026 \texttt{MEME v1.1} \citep{Jung2026} (evaluating all 100 official episodes---as the public release defines no separate dev/test split---across 684 post-change questions + 384 pre-change checks used by \texttt{MEME}'s official trivial-pass-filtered metric, \textbf{Filtered} in Table~\ref{tab:enforcement}, at $T{=}0$ and 2.6\,kB cap; Figure~\ref{fig:beam_external}b), single-turn extraction (\texttt{DS-Flash}, \$0.0046/ep) anchors \texttt{(set, rule, delete)} records and slot-dependency edges to $\Mgraph_0$. Within our shared-extraction harness (controlling for identical write-time records and reader prompts, with published cross-backbone scores in Appendix Table~\ref{tab:published_refs}), \texttt{Row-Level Store} collapses on 1/2-hop \texttt{Cascade} (\textbf{1.83\%}) and \texttt{Absence} (\textbf{0.00\%}) for \textbf{50.73\% / 51.46\%} (Flat Summary RAG: \textbf{48.83\% / 52.19\%}), whereas enforcing $\Cl_T(S)$ and $W^{\uparrow}_T$ lifts \sysname\ to \textbf{88.45\% / 88.45\%} ($p{<}10^{-60}$; \texttt{Cascade} \textbf{92.07\% / 94.51\%}, \texttt{Absence} \textbf{94.17\% / 91.67\%}).
To rule out domain-prompt tuning across the 100 episodes, a strictly generic zero-template ablation (\$0.28 total write, 2,476 records and 377 edges; zero slot/synonym hints or \texttt{"Uncertain"} strings) reaches \textbf{89.62\% / 89.91\%} (\texttt{Cascade} \textbf{95.73\% / 92.07\%}, \texttt{Absence} \textbf{95.83\% / 95.83\%}) vs.\ \textbf{51.02\% / 51.75\%} for generic \texttt{Row-Level Store} ($+38.60/{+}38.16$\,pp, $p{<}10^{-66}$; $p{\ge}0.18$ vs.\ canonical), with unfiltered 6-task macro-averages of \textbf{88.21\% / 87.94\%} (canonical) and \textbf{88.86\% / 89.69\%} (generic) vs.\ $\le$43.2\% published baselines (Table~\ref{tab:published_refs}).
To deconfound $\Cl_T + W^{\uparrow}_T$ from $\Mgraph_0$ verbatim-span presentation, a $2{\times}2$ factorial control over the identical 2,476 zero-template records (\$0 write) shows that stripping $\Mgraph_0$ spans from \sysname\ (key--value slot records only, \texttt{KV-only}, matching \texttt{Row-Level Store}'s format) retains \textbf{90.94\% / 90.20\%} ($+39.91/{+}38.45$\,pp over \texttt{51.02\% / 51.75\%}, $p{<}10^{-69}$), whereas adding $\Mgraph_0$ spans to \texttt{Row-Level Store} still fails on \texttt{Cascade} (\textbf{4.27\% / 2.44\%} vs.\ 95.73\% / 92.07\%), assigning \textbf{86.9\%--95.4\%} of the overall Shapley gain (\textbf{98.3\%--98.4\%} on \texttt{Cascade}) to closure enforcement.

\paragraph{Controlled theorem-separation litmus test and post-hoc error diagnosis (\texttt{SMASH-Conformance}).}
On the 120-cell \texttt{SMASH-Conformance} mechanism suite (48 fault + 72 readable cells; Figure~\ref{fig:enforcement_scaling}a and Table~\ref{tab:enforcement}), per-record filtering leaves 43/48 unsafe writes (22/24 even with test-time reasoning vs.\ 3/24 under closure delivery), atomic $\Cl_T(S)$ alone leaves 9/48 (20/48 LLM), and call-scoped guarding degrades from 0/48 upfront to 25/48 during step-by-step replanning.
Because task scope removes order dependence, $W^*_T$ achieves \textbf{0/48} unsafe writes on gold edges across replay and 2-round live replanning (\textbf{63/72--65/72} readable, 36/43 blocked abstain), whereas unconstrained LLM edges leak 18/48--30/48.
As our primary confirmatory non-oracle result, frozen two-relation \texttt{slot-edges} cuts unsafe writes to \textbf{11/48} and \textbf{14/48} ($p{=}0.00031$ vs.\ unconstrained LLM edges), with error analysis localizing the residuals to unmarked \texttt{supplements} qualifiers and \texttt{namespace} slotting (Table~\ref{tab:enforcement} note).
To diagnose whether those qualifier misses reflect a fundamental guard limit or a two-relation schema omission, a \emph{post-hoc} generic \texttt{+qualifier} extension (\S\ref{sec:limitations}, Appendix~\ref{app:formal}) lowers in-domain unsafe writes to \textbf{2/48} (\textbf{68/72} readable) and holds \textbf{0/24} unsafe zero-tuning on a small 24-scenario out-of-domain diagnostic check across four unseen operational domains (\texttt{cdn\_cache\_purge}, \texttt{iam\_sso\_federation}, \texttt{kafka\_mirror\_failover}, \texttt{kms\_envelope\_key}).
Entity-scoped notice fencing (\texttt{entity.go}) maintains \textbf{0/48} unsafe across nominal, reformatted, aliased, and unresolved-slot perturbations (\texttt{P0}--\texttt{P3}; 49--52/72 readable under \texttt{P3} unresolved-argument blocking, Appendix Table~\ref{tab:lean_summary}), PostgreSQL $W^{\uparrow}_T$ eliminates cross-track leaks (64/90 $\to$ 0/90 PG17 at 4.4\,ms P50; 14/34 $\to$ 0/34 in \texttt{pgstore/} PG~16.15 at 5.97\,ms P50), and \texttt{applicability/2} compresses 110-node chains from 195.1\,kB to 15.5\,kB (\texttt{ReadClosureFrontier}: $<$1\,kB at 365 days).

\paragraph{Cross-layer mechanism-coupling litmus test (\texttt{Diary-Compacted-Guard}).}
To verify end-to-end necessity of each graph component without oracle edges, \texttt{Diary-Compacted-Guard} runs a controlled prompt-window litmus test across 48 simulated 12-session scenarios in six operational domains (\texttt{db\_ops}, \texttt{k8s\_deploy}, \texttt{cert\_rotation}, \texttt{queue\_drain}, \texttt{quota\_migration}, \texttt{release\_rollback}) $\times$ 2 models = 96 runs ($\le$2.8\,kB cap; Table~\ref{tab:enforcement}) spanning target-prerequisite faults, unrelated-task faults, same-entity other-operation faults, and two-candidate fault selection.
Coarse shortcut guards over-block intact work (\emph{Window} 24/96; \emph{Entity} 48/96), while \emph{Diary + Call/Entity Graph + Active FTS5} recovers only 37.50\% of compacted preconditions, causing 23/24 Class-1 fault writes and 1/96 overall conformance.
Under identical compaction pointers (+CP), automated \texttt{slot-edges}, and Go $W^*_T$ guarding, \emph{Call/Dataflow+CP} and \emph{Entity+CP} miss cross-tool preconditions (both 8/96), whereas \emph{Sequential Turn+CP} suffers sibling contamination that triggers 45 false blocks (27/96).
Unguarded $\Egraph$ solves intact tasks (48/96) while executing all fault writes, and call-scoped step-by-step dependency guarding still leaks 8/24 partial fault writes (79/96).
Full zero-gold \sysname\ ($\Egraph + \text{CP} + \Cl_T + W^*_T$) reaches \textbf{88/96 (91.67\%)} conformance with \textbf{0/24} unsafe writes and \textbf{64/72} intact completions ($+83.33$\,pp over Dataflow+CP/Entity+CP, $p{=}1.65{\times}10^{-24}$; $+63.54$\,pp over Sequential+CP, $p{=}1.39{\times}10^{-17}$; $+90.63$\,pp over active FTS5; 95/96 on gold edges).

\subsection{End-to-End Cost--Accuracy Trade-Offs, Latency, and Replicate Variance (\texorpdfstring{$\mathbf{C}_{\text{total}}$}{C-total})}
\label{sec:eval_cost}

\begin{figure*}[tbp]
\centering
\includegraphics[width=\textwidth]{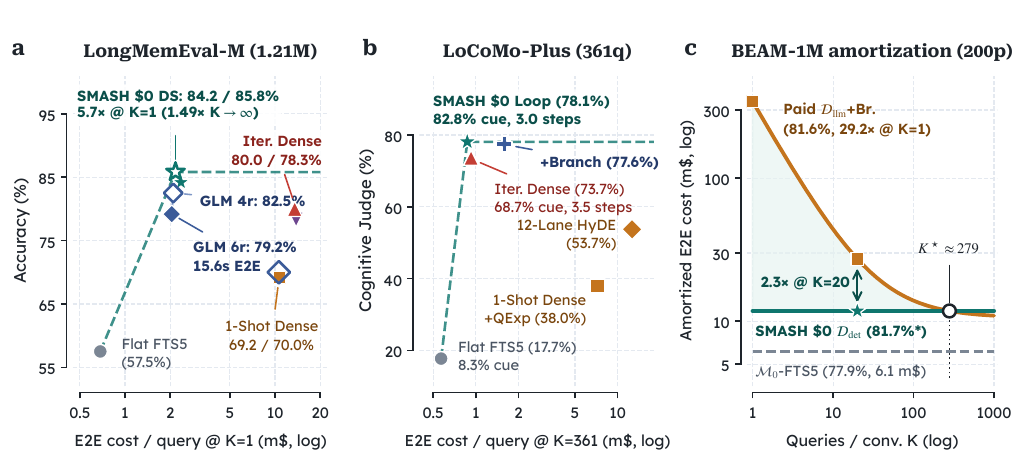}
\caption{\textbf{End-to-End Accuracy vs.\ Amortized Per-Query Cost $\mathbf{C}_{\text{e2e}}(K) = \mathbf{C}_{\text{index}}/K + \mathbf{C}_{\text{retrieve}}$ Against Paid-Embedding RAG and Paid LLM Diaries} (judge calls excluded; $K$ queries per indexed history). \textbf{a},~On \texttt{LongMemEval-M} (120-item held-out, $K{=}1$), \$0-write \sysname\ (\textbf{84.17\%} \texttt{DS}, \textbf{79.17\%} \texttt{GLM}; 115.4\,ms index, $262.6\times$ faster) cuts steady-state query cost by \textbf{$1.49\times$--$1.87\times$ as $K{\to}\infty$} (\textbf{$5.7\times$--$6.7\times$ at $K{=}1$} skipping upfront embedding) relative to 4-round Iterative Dense RAG (80.00\%/78.33\%, $p{=}0.38$; 1-shot Dense 69.17\%/70.00\%). \textbf{b},~On held-out \texttt{LoCoMo-Plus} (361 non-dev items, $K{=}361$, \texttt{DS-Flash}), \sysname\ Loop (\textbf{78.12\%}, \$0.00087/q) runs at lower cost with a directional $+4.43$\,pp edge over 4-round Iterative Dense RAG (73.68\%, \$0.00093/q, $p{=}0.0722$; full-401 incl.\ dev: \textbf{78.55\%} vs.\ 73.07\%, $p{=}0.0169$) while beating 12-lane HyDE \citep{Gao2023} (53.74\%, \$0.0126/q; full-401 53.87\%). \textbf{c},~On \texttt{BEAM-1M} ($K{=}20$, \texttt{GLM-5.3-Flash}), \$0 $\Dgraph_{\text{det}}$ (\textbf{81.66\%}) cuts cost by \textbf{$2.3\times$ at $K{=}20$} (\textbf{$29.2\times$ at $K{=}1$}) vs.\ paid $\Dgraph_{\text{llm}}$ + Branch (81.55\%), breaking even only above \textbf{$K^\star{\approx}279$} queries/conversation (pooled 480p \textbf{80.53\%}, \textbf{$K^\star{\approx}232$}), while spending $1.92\times$ more per probe than multi-step $\Mgraph_0$-FTS5 (\$0.00615/probe; pooled 480p $1.59\times$).}
\label{fig:pareto_cost_latency}
\end{figure*}

Figure~\ref{fig:pareto_cost_latency} and Table~\ref{tab:cost_matrix} report settled-ledger amortized spend $\mathbf{C}_{\text{e2e}}(K) = \mathbf{C}_{\text{index}}/K + \mathbf{C}_{\text{retrieve}}$.
Eight suites incur \textbf{\$0.00 write-time LLM and embedding spend} ($\mathbf{C}_{\text{index}}{=}0$), restricting paid extraction to suites with unmarked conflicts, dependencies, or episode reflections (\texttt{STALE}, \texttt{MEME}, \texttt{CL-Bench}).
Because deterministic indexing finishes locally in milliseconds, \sysname\ avoids upfront embedding latency on single-query histories (\texttt{LongMemEval-M}: \textbf{15.6\,s vs.\ 88.8\,s} end-to-end on \texttt{GLM-5.3}, using 30.7\%--67.0\% fewer prompt tokens than Iterative Dense RAG) and remains cheaper even in the query-only limit ($1.49\times$--$1.87\times$ as $K{\to}\infty$); recomputing \texttt{LongMemEval-M} (\texttt{DS-Flash}) at 0\% KV-cache hit rate still leaves \sysname\ $3.08\times$ cheaper at $K{=}1$ (\$0.00597 vs.\ \$0.01838) and $1.41\times$ cheaper as $K{\to}\infty$ (\$0.00597 vs.\ \$0.00839).
Where paid LLM diary extraction ($\Dgraph_{\text{llm}}$) scales linearly with history length, its slight per-query savings recover the upfront write cost only beyond \textbf{$K^\star{\approx}232$--$279$} queries per conversation---far above benchmark reuse ($K{=}20$)---while \$0 $\Dgraph_{\text{det}}$ trims \texttt{BEAM-10M} query wall-clock by 15.4\% (\textbf{83.4\,s vs.\ 98.5\,s} at $1.47\times$ per-probe token spend, \$0.01023 vs.\ \$0.00696, vs.\ $1.59\times$ and $+30\%$ wall-clock on inline-\texttt{L1} 480p) and \texttt{AppWorld} TC runtime to \textbf{286.3\,s} (vs.\ 323.2\,s for \texttt{WikiTrace}).

At the storage layer, SQLite FTS5 runs in $<$3\,ms, in-memory $\Cl_T$ BFS in $<$0.5\,ms, and PostgreSQL~16.15 (\texttt{pgstore/}) 31-hop \texttt{ReadClosure} in \textbf{4.87\,ms P50 / 5.22\,ms P95} ($W^{\uparrow}_T$ gate: 5.97\,ms P50).
Across independent $T{=}0$ reruns, end-to-end drift remains within \textbf{0.48\,pp} on \texttt{AppWorld} TC and \textbf{0.26\,pp} Official (\textbf{0.54\,pp} Per-Item) across the full 13-conversation (260-probe, dev+held-out) \texttt{BEAM-500K} pool.

\begin{table*}[tbp]
\centering
\footnotesize
\setlength{\tabcolsep}{2.4pt}
\caption{\textbf{Measured Three-Stage Cost and Latency Profile $\mathbf{C}_{\text{total}} = (\mathbf{C}_{\text{index}}, \mathbf{C}_{\text{retrieve}}, \mathbf{C}_{\text{inject}})$ and Amortized $\mathbf{C}_{\text{e2e}}(K) = \mathbf{C}_{\text{index}}/K + \mathbf{C}_{\text{retrieve}}$ Across Main Suites} (settled gateway ledgers at \$0.15/\$0.60 per 1M uncached in/out tokens and 80--98\% KV-cache discount; judge calls excluded; 0 external embeddings across all \sysname\ arms).}
\label{tab:cost_matrix}
\begin{tabular}{@{}L{3.10cm}L{2.85cm}L{4.85cm}L{4.45cm}@{}}
\toprule
\textbf{Suite (\sysname\ Arm)} & \textbf{$\mathbf{C}_{\text{index}}$ (Write \& Local Time)} & \textbf{$\mathbf{C}_{\text{retrieve}}$ (Reader + Branch USD, Steps, Cache, Latency)} & \textbf{$\mathbf{C}_{\text{inject}}$ (Cap $\to$ Mean Injected Bytes)} \\
\midrule
\texttt{AppWorld} TC (\texttt{Exec} / \texttt{AW-24}) & \textbf{\$0} LLM, \textbf{\$0} emb ($<$10\,ms/ep) & \$0.0073/t (18.1 st, 250K tok, 93.3\% KV, \textbf{286\,s}; WikiTr.\ \$0.0082, 323\,s) & 5.0\,kB + 0.8\,kB/step $\to$ 4,314\,B (Br.\ 294\,B) \\
\texttt{Compacted-} / \texttt{Repo-SWE} & \textbf{\$0} LLM, \textbf{\$0} emb ($<$1\,ms) & \$0.0017/u (40.3\,s; In-Loop 38.6\,s); \texttt{Repo}: \$0.00079/u (0-turn vs.\ \$0.00094 FTS5) & 2.4\,kB $\to$ 2,082\,B (315\,B Br.); \texttt{Repo}: 2.6\,kB cap \\
\texttt{BEAM 100K}--\texttt{1M} (480p, \texttt{GLM}) & \textbf{\$0} LLM, \textbf{\$0} emb (104\,ms/conv) & \$0.00914 E2E (3.61 st, \textbf{81.6\%} KV, 123.0\,s vs.\ \$0.00574 / 94.7\,s FTS5 [$1.59\times$]; \texttt{1M} \$0.01178 vs.\ \$0.00615 [$1.92\times$]; $\Dgraph_{\text{llm}}$ \$0.0182 @ $K{=}20$, \$0.0083 $K{\to}\infty$) & 16\,kB entries + 96\,kB fold $\to$ 55.5\,kB S0 ($\le$96\,kB) \\
\texttt{BEAM-10M} (200p, \texttt{GLM}) & \textbf{\$0} LLM, \textbf{\$0} emb (2.0\,s/conv) & \$0.01023 E2E (4.73 st, 84K tok, 63.5\% KV, \textbf{83.4\,s} vs.\ \$0.00696 / 98.5\,s FTS5 [$1.47\times$]) & 16\,kB entries + \texttt{L2} $\to$ 19.1\,kB S0 + 53.6\,kB tools \\
\texttt{LongMemEval-S} (500q, \texttt{DS}) & \textbf{\$0} LLM, \textbf{\$0} emb (${\sim}$25\,ms/item) & \$0.0019 Loop + \$0.00039 Br.\ (3.20 steps, 56.0\% KV, 18.6\% trig, $<$2\,ms) & 4.3\,kB \texttt{L2} + 19.4\,kB tools (205\,B fired Br.) \\
\texttt{LongMemEval-M} (120q, 1.21M) & \textbf{\$0} LLM, \textbf{\$0} emb (\textbf{115.4\,ms} vs.\ 30.3\,s) & \$0.0024/\$0.0025 Loop/+Br.\ (\textbf{70.4\%} KV; Iter.\ \$0.0135 @ $K{=}1$, \$0.0035 $K{\to}\infty$) & 10.7\,kB folded S0 + 30.5\,kB tools (201\,B Br.) \\
\texttt{LoCoMo-Plus} / \texttt{LoCoMo} & \textbf{\$0} LLM, \textbf{\$0} emb ($<$10\,ms/conv) & \texttt{Plus}: \$0.00087 Loop (10.3K tok, 65\% KV vs.\ \$0.00093 Iter.\ Dense); \texttt{LoCoMo}: \textbf{84.8\%} KV & 4.9--8.9\,kB S0 + 1.6--2.0 page pulls ($\le$400\,B Br.) \\
\texttt{STALE} (100$\times$50s, 300p) & \$0.39 (\$0.0039/history), \textbf{\$0} emb & \$0.00071 \texttt{DS} / \$0.00055 \texttt{GLM} per probe (\$0 det.\ premise Br., $<$1\,ms) & 8,800\,B cap $\to$ 8,666\,B (vs.\ 8,317\,B Flat) \\
\texttt{MEME v1.1} (100 ep., 684q) & \$0.28 gen.\ / \$0.46 canon.\ (\$0.003/ep) & \$0.00025 \texttt{DS} / \$0.00018 \texttt{GLM} per q ($<$0.5\,ms $\Cl_T$ BFS; PG~16.15 \textbf{4.87\,ms} P50) & 2,600\,B cap $\to$ 2,393\,B (Row-Level 1,218\,B) \\
\texttt{CL-Bench} (6 envs, 301 inst.) & \$1.23 post-ep.\ reflector, \textbf{\$0} emb & \$10.22 agent+respond across 301 inst.\ (\textbf{80.7\%} KV cache; vs.\ \$18--\$50 LB) & 32\,kB $\Mgraph_0$/$\Dgraph$ cap + 66 \texttt{corrects} warnings \\
\bottomrule
\end{tabular}
\vspace{2pt}
\parbox{\textwidth}{\scriptsize \emph{Amortization schedule:} On \texttt{LongMemEval-M} (\texttt{DS}/\texttt{GLM}), cost reduction vs.\ 4-round Iterative Dense RAG is $5.7\times$/$6.7\times$ ($K{=}1$), $2.34\times$/$2.85\times$ ($K{=}5$), $1.70\times$/$2.11\times$ ($K{=}20$), and $1.49\times$/$1.87\times$ ($K{\to}\infty$). On \texttt{BEAM}, $\Dgraph_{\text{llm}}$ write spend grows from \$0.071 (\texttt{100K}) and \$0.187 (\texttt{500K}) to \$0.333/conv (\texttt{1M}; pooled mean \$0.199), yielding $29.2\times$ ($K{=}1$) and $2.3\times$ ($K{=}20$; pooled $2.0\times$) savings for \$0 $\Dgraph_{\text{det}}$. Bounded write spend: \texttt{STALE} \$0.0039/history ($K{=}3$), \texttt{MEME} \$0.0028--\$0.0046/ep ($K{=}6.84$), \texttt{CL-Bench} \$1.23 reflector.}
\end{table*}

\section{Related Work}
\label{sec:related}

\paragraph{Agent memory representations and write-time compression.}
Generative Agents \citep{Park2023}, Reflexion \citep{Shinn2023}, MemoryBank \citep{Zhong2024}, ExpeL \citep{Zhao2024}, Voyager \citep{Wang2024}, AWM \citep{Wang2025a}, A-MEM \citep{Xu2025}, Mem0 \citep{Chhikara2025}, and EverMemOS \citep{EverMind2026} distill reflections, workflows, or updated notes at write time.
Skill-centric systems push distillation further. SkillNet \citep{Liang2026} induces skills from trajectories, documents, and repositories, scores them along static dimensions (safety, completeness, executability, maintainability, cost-awareness), links them through embedding- and LLM-inferred typed relations, and routes tasks to them through lightweight wikis; WikiSkill \citep{Tang2026} separates immutable raw traces, an LLM-maintained persistent wiki of pattern pages, and executable skills, accepting a skill edit only when it raises a held-out validation score; and Ctx2Skill \citep{Si2026} evolves context-specific skills through Challenger--Reasoner self-play with a judge, using cross-time replay to curb over-specialized skills.
\sysname\ shares the layering of raw experience beneath distilled views---its hierarchical session index (Diary) is likewise a routing layer read alongside raw records on demand---but differs in where validity is decided: these systems certify a distilled unit once, by creation-time scores or aggregate task success, whereas whether a recorded success may be reused depends on the preconditions of that particular run and on records written after it.
\sysname\ therefore keeps every entry pinned to the session hyperedges that produced it and re-checks each reuse at read time against the preconditions visible to the original call and later recorded revisions, a check that requires no labeled validation tasks.
Zero-Mem \citep{Xiao2026} and Raw-RAG \citep{Bao2026} show that retaining verbatim text rivals lossy compression on short-horizon QA; \sysname\ keeps $\Mgraph_0$ intact and reaches comparable observed accuracy to multi-round paid Dense+BM25 Agentic RAG on static long-horizon QA (\texttt{LongMemEval-M} $p{=}0.38$, \texttt{LoCoMo-Plus} 361-item non-dev $p{=}0.0722$; and comparable folded \texttt{BEAM-10M} scores vs.\ multi-step FTS5, 67.98 vs.\ 67.79) at \$0 write and zero embedding cost, while preventing cascading staleness and unsafe writes where state evolves (\texttt{STALE}, \texttt{MEME}, \texttt{LoCoMo} Cat~5, and guarded execution).

\paragraph{Graph retrieval and iterative memory search.}
GraphRAG \citep{Edge2024}, HippoRAG / HippoRAG~2 \citep{Gutierrez2024,Gutierrez2025}, and Zep \citep{Rasmussen2025} infer pairwise entity or passage graphs from text; recent provenance-graph retrieval propagates scores over tool-call execution links \citep{Wang2026a}; and MemGPT \citep{Packer2023}, ReadAgent \citep{Lee2024}, GAM \citep{Yan2025}, Hindsight \citep{Latimer2025}, and WikiTrace \citep{Lee2026} plan multi-step search or trajectory drill-downs in-loop.
\sysname\ pairs cross-session dependency links ($\Dgraph$) with \$0 multi-way execution and compaction hyperedges ($\Egraph$, equivalent to a call-vertex incidence digraph rather than call-blind turn graphs, lifting subgraphs to whole higher-level nodes without entity spurious joins), uses main-loop $\Dgraph + \Mgraph_0$ lexical search to reach the cost--latency--accuracy Pareto frontier relative to paid-embedding RAG and paid write-time LLM indexing without external embeddings (while trading $1.28\times$--$1.92\times$ higher query token spend than bare FTS5 across \texttt{BEAM 100K}--\texttt{1M} for $+1.6$--$3.8$\,pp inline-\texttt{L1} recall and higher KV caching, and $1.47\times$ for comparable observed accuracy at \texttt{10M}), and reserves its low-noise asynchronous recall branch for premise checks and $<$400\,B contrastive notes that prevent raw-trajectory over-imitation.

\paragraph{Truth maintenance, provenance, and tool-boundary guards.}
Classical TMS/ATMS \citep{Doyle1979,deKleer1986}, AGM revision \citep{Alchourron1985}, and data provenance \citep{Buneman2001,Green2007} motivate modern studies on soft revocation \citep{Shen2026}, evolving state \citep{Fan2026,Zhou2026,Deng2026}, implicit staleness (\texttt{STALE} \citep{Chao2026}), dependency cascades (\texttt{MEME} \citep{Jung2026}), and dependency-tracked verdict or plan validation \citep{Wang2026b,Chen2026}.
Whereas prompt-injection and capability guards \citep{Wang2025b,Chen2025,Shi2025,Debenedetti2025,Costa2025} police untrusted inputs or static permissions, \sysname\ unifies source-link verification with Lean~4-verified \citep{deMoura2021} mandatory closures $\Cl_T(S)$ and two-set withholding ($W^{\uparrow}_T \subseteq W^*_T$) across both memory disclosure and side-effecting tool calls.

\section{Scope Boundaries and Conclusion}
\label{sec:limitations}

\paragraph{Scope boundaries and limitations.}
Three practical boundaries determine when \sysname\ changes deployment trade-offs, with post-hoc remedy ablations detailed in Appendix~\ref{app:formal}:
(1)~\emph{Cross-session scaling from $10^6$ to $10^7$ tokens per conversation:} Under the fixed \$0 deterministic index $\Dgraph_{\text{det}}$, structural navigation delivers clear cluster-significant gains at $10^6$ tokens/conv (\texttt{BEAM-1M} $+3.81$\,pp, cluster 95\% CI $[+1.05, +7.22]$\,pp, at $1.92\times$ per-probe spend over multi-step FTS5; the borderline pooled 480-probe cluster CI $[-0.00, +5.49]$\,pp at $1.59\times$ spend reflects having only 4 held-out conversations [80 probes] in the \texttt{500K} tier), whereas once histories fold to \texttt{L2} at $10^7$ tokens/conv (\texttt{BEAM-10M}), multi-step $\Mgraph_0$-FTS5 achieves comparable held-out accuracy to \sysname\ (67.79 vs.\ 67.98) at $1.47\times$ lower per-probe spend (\$0.00696 vs.\ \$0.01023, though \sysname\ raises KV caching $+24.7$\,pp and cuts query wall-clock $15.4\%$) due to 500-session arithmetic counting and unmarked updates; grouping entries about the same entity through a clustered topical view (Appendix~\ref{app:formal}) is one untested direction for the latter.
(2)~\emph{Histories that fit in one context window and unannounced regime shifts:} Intra-session $\Egraph$ links records within one session (including across compactions), whereas when an entire multi-episode trajectory fits un-truncated inside a single context window ($\lesssim$75K--125K tokens, as in 4/6 \texttt{CL-Bench} environments) or when an opponent shifts strategy mid-stream without warning (\texttt{exploitable\_poker}), reading raw in-context turns directly remains competitive and adapts faster than persisted memory indices.
(3)~\emph{Simulated compaction and fault-injection co-design bias, encoded-dependency scope, and statistical limits:}
First, our wild-trace audits (130 SWE trajectories and 1,469 coding logs) verify topology prevalence and calibrate \texttt{PhysicalSessionSimulator} rather than measuring wild downstream task deltas: in \texttt{Compacted-SWE} and \texttt{Repo-Compacted-SWE} (as well as \texttt{Diary-Compacted-Guard}), multi-turn sessions are simulator-constructed with injected sibling distractors and compaction boundaries, and only the target \texttt{git diff} ground truths come from official \texttt{SWE-ContextBench Lite} (beating 0-turn static graphs while reaching comparable observed F1 to 2-round active FTS5 in 0 turns, whereas unmodified \texttt{AppWorld} tests only one-hop $F_\Egraph$ transitions on uncompressed turns).
Second, deterministic closure withholding ($\Cl_T(S), W^{\uparrow}_T$) and task-scoped write blocking ($W^*_T$) verify log provenance ($\mathsf{Visible}_T$) rather than external world truth \citep{Wen2025}, applying only to recorded dependency edges and entity identifiers. Frozen \texttt{slot-edges} omits \texttt{supplements} qualifiers (leaving 11/48--14/48 unsafe writes on \texttt{SMASH-Conformance}; a post-hoc generic \texttt{+qualifier} diagnosis lowers residuals to \textbf{2/48} and holds \textbf{0/24} unsafe on a 24-scenario OOD slice, Appendix~\ref{app:formal}), and unregistered nicknames omitting canonical identifiers bypass frozen \texttt{slot-edges} unless paired with registry-backed candidate verification and fail-closed \texttt{P3} fencing (Appendix~\ref{app:formal}).
Third, while read-side cascade withholding is validated across all 100 official \texttt{MEME v1.1} episodes (which define no official dev/test split, mitigated via our zero-template generic extraction control), \texttt{SMASH-Conformance} and \texttt{Diary-Compacted-Guard} are author-designed fault-injection litmus tests whose failure taxonomy co-evolves with $L_{\mathsf{mand}}$ and whose write tools expose structured entity parameters. They therefore isolate mechanism separation rather than estimating unbiased wild safety rates. Evaluating organically compacted multi-session third-party sandboxes, static/runtime target extraction over Turing-complete shell or SQL writes \citep{Zhao2026,He2026}, closure-preserving online pruning (\texttt{ReadClosureFrontier}), cross-suite multiplicity adjustment, and $T{>}0$ multi-seed variance remain future work.

\paragraph{Conclusion.}
Reusing an earlier success safely requires knowing more than that a similar task once worked: it requires surfacing what prerequisites from that earlier run need checking, and determining from subsequent records which have already been invalidated and which still need re-confirmation before acting.
By keeping raw session logs intact and linking structural views back to earlier prompt inputs and recorded prerequisite chains, \sysname\ recovers pre-compaction warnings and cross-session revisions without external embeddings while withholding coupled conclusions and side-effecting writes together whenever recorded prerequisites fail.
Code, storage and guard kernels (\texttt{core/}, \texttt{pgstore/}), Lean~4 proofs (\texttt{formal/}), experiment suites (\texttt{experiments/}), and \$0 reproducibility verifiers are available at \coderepo.

\bibliographystyle{plainnat}
\bibliography{references_v2}

\begin{thebibliography}{61}
\providecommand{\natexlab}[1]{#1}
\providecommand{\url}[1]{\texttt{#1}}
\expandafter\ifx\csname urlstyle\endcsname\relax
  \providecommand{\doi}[1]{doi: #1}\else
  \providecommand{\doi}{doi: \begingroup \urlstyle{rm}\Url}\fi

\bibitem[Alchourr{\'o}n et~al.(1985)Alchourr{\'o}n, G{\"a}rdenfors, and
  Makinson]{Alchourron1985}
Carlos~E. Alchourr{\'o}n, Peter G{\"a}rdenfors, and David Makinson.
\newblock On the logic of theory change: Partial meet contraction and revision
  functions.
\newblock \emph{Journal of Symbolic Logic}, 50\penalty0 (2):\penalty0 510--530,
  1985.

\bibitem[Asawa et~al.(2026)Asawa, Glaze, Orlanski, Ramakrishnan, Xu, Biswal,
  Chen, Sala, Zaharia, and Gonzalez]{Asawa2026}
Parth Asawa, Christopher~M. Glaze, Gabriel Orlanski, Ramya Ramakrishnan, Benji
  Xu, Asim Biswal, Vincent~Sunn Chen, Frederic Sala, Matei Zaharia, and
  Joseph~E. Gonzalez.
\newblock {Continual Learning Bench}: Evaluating frontier {AI} systems in
  real-world stateful environments.
\newblock \emph{arXiv preprint arXiv:2606.05661}, 2026.

\bibitem[Badertdinov et~al.(2025)Badertdinov, Golubev, Nekrashevich, Shevtsov,
  Karasik, Andriushchenko, Trofimova, Litvintseva, and Yangel]{Badertdinov2025}
Ibragim Badertdinov, Alexander Golubev, Maksim Nekrashevich, Anton Shevtsov,
  Simon Karasik, Andrei Andriushchenko, Maria Trofimova, Daria Litvintseva, and
  Boris Yangel.
\newblock {SWE-rebench}: An automated pipeline for task collection and
  decontaminated evaluation of software engineering agents.
\newblock \emph{arXiv preprint arXiv:2505.20411}, 2025.

\bibitem[Bao et~al.(2026)Bao, Zhang, Zhang, Lou, Wen, and Luo]{Bao2026}
Zhengye Bao, Shengtao Zhang, Haokai Zhang, Shiqi Lou, Muning Wen, and Minnan
  Luo.
\newblock Is complex agentic memory always needed? {Naive} {RAG} is stronger
  than we thought.
\newblock \emph{arXiv preprint arXiv:2610.30755}, 2026.

\bibitem[Buneman et~al.(2001)Buneman, Khanna, and Tan]{Buneman2001}
Peter Buneman, Sanjeev Khanna, and Wang-Chiew Tan.
\newblock Why and where: A characterization of data provenance.
\newblock In \emph{Proceedings of the 8th International Conference on Database
  Theory (ICDT)}, 2001.

\bibitem[Chao et~al.(2026)Chao, Bai, Sheng, Li, and Sun]{Chao2026}
Hanxiang Chao, Yihan Bai, Rui Sheng, Tianle Li, and Yushi Sun.
\newblock {STALE}: Can {LLM} agents know when their memories are no longer
  valid?
\newblock \emph{arXiv preprint arXiv:2605.06527}, 2026.

\bibitem[Chen et~al.(2026)Chen, Wang, and Brinton]{Chen2026}
Evan Chen, Shiqiang Wang, and Christopher~G. Brinton.
\newblock Fresh memory, stale plans: Dependency-scoped validation for
  distributed {LLM}-agent memory.
\newblock \emph{arXiv preprint arXiv:2609.03340}, 2026.

\bibitem[Chen et~al.(2025)Chen, Kang, and Li]{Chen2025}
Zhaorun Chen, Mintong Kang, and Bo~Li.
\newblock {ShieldAgent}: Shielding agents via verifiable safety policy
  reasoning.
\newblock \emph{arXiv preprint arXiv:2503.22738}, 2025.

\bibitem[Chhikara et~al.(2025)Chhikara, Khant, Aryan, Singh, and
  Yadav]{Chhikara2025}
Prateek Chhikara, Dev Khant, Saket Aryan, Taranjeet Singh, and Deshraj Yadav.
\newblock {Mem0}: Building production-ready {AI} agents with scalable long-term
  memory.
\newblock \emph{arXiv preprint arXiv:2504.19413}, 2025.

\bibitem[Costa et~al.(2025)Costa, K{\"o}pf, Kolluri, Paverd, Russinovich,
  Salem, Tople, Wutschitz, and Zanella-B{\'e}guelin]{Costa2025}
Manuel Costa, Boris K{\"o}pf, Aashish Kolluri, Andrew Paverd, Mark Russinovich,
  Ahmed Salem, Shruti Tople, Lukas Wutschitz, and Santiago
  Zanella-B{\'e}guelin.
\newblock Securing {AI} agents with information-flow control.
\newblock \emph{arXiv preprint arXiv:2505.23643}, 2025.

\bibitem[de~Kleer(1986)]{deKleer1986}
Johan de~Kleer.
\newblock An assumption-based {TMS}.
\newblock \emph{Artificial Intelligence}, 28\penalty0 (2):\penalty0 127--162,
  1986.

\bibitem[de~Moura and Ullrich(2021)]{deMoura2021}
Leonardo de~Moura and Sebastian Ullrich.
\newblock The {Lean 4} theorem prover and programming language.
\newblock In \emph{Automated Deduction -- CADE 28}, pages 625--635, 2021.

\bibitem[Debenedetti et~al.(2025)Debenedetti, Shumailov, Fan, Hayes, Carlini,
  Fabian, Kern, Shi, Terzis, and Tram{\`e}r]{Debenedetti2025}
Edoardo Debenedetti, Ilia Shumailov, Tianqi Fan, Jamie Hayes, Nicholas Carlini,
  Daniel Fabian, Christoph Kern, Chongyang Shi, Andreas Terzis, and Florian
  Tram{\`e}r.
\newblock Defeating prompt injections by design.
\newblock \emph{arXiv preprint arXiv:2503.18813}, 2025.

\bibitem[Deng and Sinchaisri(2026)]{Deng2026}
Haonan Deng and Park Sinchaisri.
\newblock Stale, misattributed, or late: Where personal memory fails before
  generation.
\newblock \emph{arXiv preprint arXiv:2610.10265}, 2026.

\bibitem[Doyle(1979)]{Doyle1979}
Jon Doyle.
\newblock A truth maintenance system.
\newblock \emph{Artificial Intelligence}, 12\penalty0 (3):\penalty0 231--272,
  1979.

\bibitem[Edge et~al.(2024)Edge, Trinh, Cheng, Bradley, Chao, Mody, Truitt, and
  Larson]{Edge2024}
Darren Edge, Ha~Trinh, Newman Cheng, Joshua Bradley, Alex Chao, Apurva Mody,
  Steven Truitt, and Jonathan Larson.
\newblock From local to global: A {Graph RAG} approach to query-focused
  summarization.
\newblock \emph{arXiv preprint arXiv:2404.16130}, 2024.

\bibitem[{EverMind AI}(2026)]{EverMind2026}
{EverMind AI}.
\newblock {EverMemOS}: A self-organizing memory operating system for structured
  long-horizon reasoning.
\newblock \emph{arXiv preprint arXiv:2601.02163}, 2026.

\bibitem[Fan et~al.(2026)Fan, Liu, Yang, Ouyang, and Han]{Fan2026}
Xinyi Fan, Miri Liu, Ruozhen Yang, Siru Ouyang, and Jiawei Han.
\newblock Can agent memory systems track evolving state?
\newblock \emph{arXiv preprint arXiv:2608.19652}, 2026.

\bibitem[Gao et~al.(2023)Gao, Ma, Lin, and Callan]{Gao2023}
Luyu Gao, Xueguang Ma, Jimmy Lin, and Jamie Callan.
\newblock Precise zero-shot dense retrieval without relevance labels.
\newblock In \emph{Proceedings of the 61st Annual Meeting of the Association
  for Computational Linguistics (ACL)}, pages 1762--1777, 2023.

\bibitem[Green et~al.(2007)Green, Karvounarakis, and Tannen]{Green2007}
Todd~J. Green, Grigoris Karvounarakis, and Val Tannen.
\newblock Provenance semirings.
\newblock In \emph{Proceedings of the 26th ACM SIGMOD-SIGACT-SIGART Symposium
  on Principles of Database Systems (PODS)}, pages 31--40, 2007.

\bibitem[Guti{\'e}rrez et~al.(2024)Guti{\'e}rrez, Shu, Gu, Yasunaga, and
  Su]{Gutierrez2024}
Bernal~Jim{\'e}nez Guti{\'e}rrez, Yiheng Shu, Yu~Gu, Michihiro Yasunaga, and
  Yu~Su.
\newblock {HippoRAG}: Neurobiologically inspired long-term memory for large
  language models.
\newblock In \emph{Advances in Neural Information Processing Systems
  (NeurIPS)}, 2024.

\bibitem[Guti{\'e}rrez et~al.(2025)Guti{\'e}rrez, Shu, Qi, Zhou, and
  Su]{Gutierrez2025}
Bernal~Jim{\'e}nez Guti{\'e}rrez, Yiheng Shu, Weijian Qi, Sizhe Zhou, and
  Yu~Su.
\newblock From {RAG} to memory: Non-parametric continual learning for large
  language models.
\newblock In \emph{International Conference on Machine Learning (ICML)}, 2025.

\bibitem[He et~al.(2026)He, Wang, Zhi, Hu, Chen, Yin, Chen, Wu, Ouyang, Wang,
  Pei, McAuley, Choi, and Pentland]{He2026}
Zexue He, Yu~Wang, Churan Zhi, Yuanzhe Hu, Tzu-Ping Chen, Lang Yin, Ze~Chen,
  Tong~Arthur Wu, Siru Ouyang, Zihan Wang, Jiaxin Pei, Julian McAuley, Yejin
  Choi, and Alex Pentland.
\newblock {MemoryArena}: Benchmarking agent memory in interdependent
  multi-session agentic tasks.
\newblock In \emph{International Conference on Machine Learning (ICML)}, 2026.

\bibitem[Jung et~al.(2026)Jung, Rubinstein, Uselis, Yun, and Oh]{Jung2026}
Seokwon Jung, Alexander Rubinstein, Arnas Uselis, Sangdoo Yun, and Seong~Joon
  Oh.
\newblock {MEME}: Multi-entity \& evolving memory evaluation.
\newblock In \emph{Advances in Neural Information Processing Systems
  (NeurIPS)}, 2026.
\newblock arXiv:2605.12477.

\bibitem[Latimer et~al.(2025)Latimer, Boschi, Neeser, Bartholomew, Srivastava,
  Wang, and Ramakrishnan]{Latimer2025}
Chris Latimer, Nicol{\'o} Boschi, Andrew Neeser, Chris Bartholomew, Gaurav
  Srivastava, Xuan Wang, and Naren Ramakrishnan.
\newblock Hindsight is 20/20: Building agent memory that retains, recalls, and
  reflects.
\newblock \emph{arXiv preprint arXiv:2512.12818}, 2025.

\bibitem[Lee et~al.(2024)Lee, Chen, Furuta, Canny, and Fischer]{Lee2024}
Kuang-Huei Lee, Xinyun Chen, Hiroki Furuta, John Canny, and Ian Fischer.
\newblock A human-inspired reading agent with gist memory of very long
  contexts.
\newblock In \emph{International Conference on Machine Learning (ICML)}, 2024.

\bibitem[Lee et~al.(2026)Lee, Choi, Baek, and Hwang]{Lee2026}
Yukyeong Lee, Yumin Choi, Jinheon Baek, and Sung~Ju Hwang.
\newblock Don't just trust your memory: Evidence-linked memory reduces
  memory-induced degradation in {LLM} agents.
\newblock \emph{arXiv preprint arXiv:2611.14320}, 2026.

\bibitem[Li et~al.(2026)Li, Guo, Zhang, Xu, Huang, Liu, Xu, Xu, and
  Liu]{Li2026}
Yifei Li, Weidong Guo, Lingling Zhang, Rongman Xu, Muye Huang, Hui Liu, Lijiao
  Xu, Yu~Xu, and Jun Liu.
\newblock {LoCoMo-Plus}: Beyond-factual cognitive memory evaluation for
  long-term conversational agents.
\newblock In \emph{Proceedings of the Association for Computational Linguistics
  (ACL)}, 2026.

\bibitem[Liang et~al.(2026)Liang, Zhong, Xu, Jiang, Zhong, Fang, Gu, Deng, Yao,
  Wang, Qiao, Xue, Xu, Wu, Wang, Liu, Bi, Lou, Jiang, Zhu, Yu, Hong, Huang,
  Xue, Wang, Wang, Shan, Chen, Tu, Xiong, Xie, Zhang, Gui, Liang, Zhou, Wu,
  Shang, Gong, Lin, Xu, Deng, Zhang, Ding, Zhang, Huang, Zhang, Pan, Qi, Wang,
  and Chen]{Liang2026}
Yuan Liang, Ruobin Zhong, Haoming Xu, Chen Jiang, Yi~Zhong, Runnan Fang,
  Jia-Chen Gu, Shumin Deng, Yunzhi Yao, Mengru Wang, Shuofei Qiao, Yida Xue,
  Xin Xu, Tongtong Wu, Kun Wang, Yang Liu, Zhen Bi, Jungang Lou, Yuchen~Eleanor
  Jiang, Hangcheng Zhu, Gang Yu, Haiwen Hong, Longtao Huang, Hui Xue, Chenxi
  Wang, Yijun Wang, Zifei Shan, Xi~Chen, Zhaopeng Tu, Feiyu Xiong, Xin Xie,
  Peng Zhang, Zhengke Gui, Lei Liang, Jun Zhou, Chiyu Wu, Jin Shang, Yu~Gong,
  Junyu Lin, Changliang Xu, Hongjie Deng, Wen Zhang, Keyan Ding, Qiang Zhang,
  Fei Huang, Ningyu Zhang, Jeff~Z. Pan, Guilin Qi, Haofen Wang, and Huajun
  Chen.
\newblock {SkillNet}: Create, evaluate, and connect {AI} skills.
\newblock \emph{arXiv preprint arXiv:2603.04448}, 2026.

\bibitem[Liu et~al.(2024)Liu, Lin, Hewitt, Paranjape, Bevilacqua, Petroni, and
  Liang]{Liu2024}
Nelson~F. Liu, Kevin Lin, John Hewitt, Ashwin Paranjape, Michele Bevilacqua,
  Fabio Petroni, and Percy Liang.
\newblock Lost in the middle: How language models use long contexts.
\newblock \emph{Transactions of the Association for Computational Linguistics
  (TACL)}, 2024.

\bibitem[Ludwig et~al.(2026)Ludwig, Ahmad, Majumdar, and Ginsburg]{Ludwig2026}
Nikolai Ludwig, Wasi~Uddin Ahmad, Somshubra Majumdar, and Boris Ginsburg.
\newblock From {SWE-ZERO} to {SWE-HERO}: Execution-free to execution-based
  fine-tuning for software engineering agents.
\newblock \emph{arXiv preprint arXiv:2604.01496}, 2026.

\bibitem[Maharana et~al.(2024)Maharana, Lee, Tulyakov, Bansal, Barbieri, and
  Fang]{Maharana2024}
Adyasha Maharana, Dong-Ho Lee, Sergey Tulyakov, Mohit Bansal, Francesco
  Barbieri, and Yuwei Fang.
\newblock Evaluating very long-term conversational memory of {LLM} agents.
\newblock In \emph{Proceedings of the 62nd Annual Meeting of the Association
  for Computational Linguistics (ACL)}, 2024.

\bibitem[Packer et~al.(2023)Packer, Wooders, Lin, Fang, Patil, Stoica, and
  Gonzalez]{Packer2023}
Charles Packer, Sarah Wooders, Kevin Lin, Vivian Fang, Shishir~G. Patil, Ion
  Stoica, and Joseph~E. Gonzalez.
\newblock {MemGPT}: Towards {LLMs} as operating systems.
\newblock \emph{arXiv preprint arXiv:2310.08560}, 2023.

\bibitem[Park et~al.(2023)Park, O'Brien, Cai, Morris, Liang, and
  Bernstein]{Park2023}
Joon~Sung Park, Joseph~C. O'Brien, Carrie~Jun Cai, Meredith~Ringel Morris,
  Percy Liang, and Michael~S. Bernstein.
\newblock Generative agents: Interactive simulacra of human behavior.
\newblock In \emph{Proceedings of the 36th Annual ACM Symposium on User
  Interface Software and Technology (UIST)}, 2023.

\bibitem[{Plastic Labs}(2025)]{PlasticLabs2025}
{Plastic Labs}.
\newblock {Honcho} memory evaluations ({BEAM} benchmark).
\newblock \url{https://honcho.dev/evals/}, 2025.
\newblock Accessed: 2026-12-13.

\bibitem[Rasmussen et~al.(2025)Rasmussen, Paliychuk, Beauvais, Ryan, and
  Chalef]{Rasmussen2025}
Preston Rasmussen, Pavlo Paliychuk, Travis Beauvais, Jack Ryan, and Daniel
  Chalef.
\newblock Zep: A temporal knowledge graph architecture for agent memory.
\newblock \emph{arXiv preprint arXiv:2501.13956}, 2025.

\bibitem[Shen et~al.(2026)Shen, Toyoda, and Leung]{Shen2026}
Yi~Ting Shen, Kentaroh Toyoda, and Alex Leung.
\newblock Revoked but still authoritative: An empirical study of revocation
  enforcement in agent-memory systems.
\newblock \emph{arXiv preprint arXiv:2609.08258}, 2026.

\bibitem[Shi et~al.(2025)Shi, He, Wang, Li, Wu, Guo, and Song]{Shi2025}
Tianneng Shi, Jingxuan He, Zhun Wang, Hongwei Li, Linyu Wu, Wenbo Guo, and Dawn
  Song.
\newblock Progent: Securing {AI} agents with privilege control.
\newblock \emph{arXiv preprint arXiv:2504.11703}, 2025.

\bibitem[Shinn et~al.(2023)Shinn, Cassano, Gopinath, Narasimhan, and
  Yao]{Shinn2023}
Noah Shinn, Federico Cassano, Ashwin Gopinath, Karthik Narasimhan, and Shunyu
  Yao.
\newblock Reflexion: Language agents with verbal reinforcement learning.
\newblock In \emph{Advances in Neural Information Processing Systems
  (NeurIPS)}, 2023.

\bibitem[Si et~al.(2026)Si, Zhao, Lei, Wang, Chen, Wang, Wang, Luo, Wang, Chen,
  Qi, Zhang, and Sun]{Si2026}
Shuzheng Si, Haozhe Zhao, Yu~Lei, Qingyi Wang, Dingwei Chen, Zhitong Wang,
  Zhenhailong Wang, Kangyang Luo, Zheng Wang, Gang Chen, Fanchao Qi, Minjia
  Zhang, and Maosong Sun.
\newblock From context to skills: Can language models learn from context
  skillfully?
\newblock \emph{arXiv preprint arXiv:2604.27660}, 2026.

\bibitem[Tang et~al.(2026)Tang, Rashtchian, Ferng, Tomkins, Juan, and
  Vu]{Tang2026}
Liyan Tang, Cyrus Rashtchian, Chun-Sung Ferng, Andrew Tomkins, Da-Cheng Juan,
  and Tu~Vu.
\newblock {WikiSkill}: Compiling agent experience into persistent knowledge for
  skill evolution.
\newblock \emph{arXiv preprint arXiv:2608.27454}, 2026.

\bibitem[Tavakoli et~al.(2026)Tavakoli, Salemi, Ye, Abdalla, Zamani, and
  Mitchell]{Tavakoli2026}
Mohammad Tavakoli, Alireza Salemi, Carrie Ye, Mohamed Abdalla, Hamed Zamani,
  and J.~Ross Mitchell.
\newblock Beyond a million tokens: Benchmarking and enhancing long-term memory
  in {LLMs}.
\newblock In \emph{International Conference on Learning Representations
  (ICLR)}, 2026.

\bibitem[Trivedi et~al.(2024)Trivedi, Khot, Hartmann, Manku, Dong, Li, Gupta,
  Sabharwal, and Balasubramanian]{Trivedi2024}
Harsh Trivedi, Tushar Khot, Mareike Hartmann, Ruskin Manku, Vinty Dong, Edward
  Li, Shashank Gupta, Ashish Sabharwal, and Niranjan Balasubramanian.
\newblock {AppWorld}: A controllable world of apps and people for benchmarking
  interactive coding agents.
\newblock In \emph{Proceedings of the 62nd Annual Meeting of the Association
  for Computational Linguistics (ACL)}, 2024.

\bibitem[{Vectorize}(2026)]{Vectorize2026}
{Vectorize}.
\newblock {Hindsight} agent memory benchmarks ({BEAM} leaderboard).
\newblock \url{https://benchmarks.hindsight.vectorize.io/benchmarks}, 2026.
\newblock Accessed: 2026-12-13.

\bibitem[Wang et~al.(2024)Wang, Xie, Jiang, Mandlekar, Xiao, Zhu, Fan, and
  Anandkumar]{Wang2024}
Guanzhi Wang, Yuqi Xie, Yunfan Jiang, Ajay Mandlekar, Chaowei Xiao, Yuke Zhu,
  Linxi Fan, and Anima Anandkumar.
\newblock Voyager: An open-ended embodied agent with large language models.
\newblock \emph{Transactions on Machine Learning Research (TMLR)}, 2024.

\bibitem[Wang et~al.(2025{\natexlab{a}})Wang, Poskitt, and Sun]{Wang2025b}
Haoyu Wang, Christopher~M. Poskitt, and Jun Sun.
\newblock {AgentSpec}: Customizable runtime enforcement for safe and reliable
  {LLM} agents.
\newblock \emph{arXiv preprint arXiv:2503.18666}, 2025{\natexlab{a}}.

\bibitem[Wang et~al.(2026{\natexlab{a}})Wang, Ju, Zhang, Sun, Duan, Zheng, and
  Cai]{Wang2026a}
Yiqi Wang, Jinqian Ju, Jiaqi Zhang, Zequn Sun, Yiqun Duan, Mingkai Zheng, and
  Taotao Cai.
\newblock When does execution provenance help agent memory retrieval?
\newblock \emph{arXiv preprint arXiv:2609.25913}, 2026{\natexlab{a}}.

\bibitem[Wang et~al.(2026{\natexlab{b}})Wang, Ju, Zhang, Wu, Duan, Sun, Cai,
  and Zheng]{Wang2026b}
Yiqi Wang, Jinqian Ju, Jiaqi Zhang, Zhangkai Wu, Yiqun Duan, Zequn Sun, Taotao
  Cai, and Mingkai Zheng.
\newblock Memories that outlive their reasons: Dependency-tethered memory for
  tool-using {LLM} agents.
\newblock \emph{arXiv preprint arXiv:2610.25123}, 2026{\natexlab{b}}.

\bibitem[Wang et~al.(2025{\natexlab{b}})Wang, Mao, Fried, and
  Neubig]{Wang2025a}
Zora~Zhiruo Wang, Jiayuan Mao, Daniel Fried, and Graham Neubig.
\newblock Agent workflow memory.
\newblock In \emph{International Conference on Machine Learning (ICML)},
  2025{\natexlab{b}}.

\bibitem[Wen et~al.(2025)Wen, Yao, Feng, Xu, Tsvetkov, Howe, and Wang]{Wen2025}
Bingbing Wen, Jihan Yao, Shangbin Feng, Chenjun Xu, Yulia Tsvetkov, Bill Howe,
  and Lucy~Lu Wang.
\newblock Know your limits: A survey of abstention in large language models.
\newblock \emph{Transactions of the Association for Computational Linguistics
  (TACL)}, 2025.

\bibitem[Wu et~al.(2025)Wu, Wang, Yu, Zhang, Chang, and Yu]{Wu2025}
Di~Wu, Hongwei Wang, Wenhao Yu, Yuwei Zhang, Kai-Wei Chang, and Dong Yu.
\newblock {LongMemEval}: Benchmarking chat assistants on long-term interactive
  memory.
\newblock In \emph{International Conference on Learning Representations
  (ICLR)}, 2025.

\bibitem[Xiao et~al.(2026)Xiao, Zhu, Zhang, Chen, Hong, Zhuang, Zhang, Chen,
  Ouyang, Ren, and Huang]{Xiao2026}
Yilin Xiao, Zhehan Zhu, Yujing Zhang, Jin Chen, Zijin Hong, Luyao Zhuang,
  Qinggang Zhang, Shengyuan Chen, Xiaocao Ouyang, Lingfei Ren, and Xiao Huang.
\newblock {Zero-Mem}: Zero-token memory operations for {LLM} agents.
\newblock \emph{arXiv preprint arXiv:2607.29377}, 2026.

\bibitem[Xu et~al.(2025)Xu, Liang, Mei, Gao, Tan, and Zhang]{Xu2025}
Wujiang Xu, Zujie Liang, Kai Mei, Hang Gao, Juntao Tan, and Yongfeng Zhang.
\newblock {A-MEM}: Agentic memory for {LLM} agents.
\newblock \emph{arXiv preprint arXiv:2502.12110}, 2025.

\bibitem[Yan et~al.(2025)Yan, Li, Qian, Lu, and Liu]{Yan2025}
B.~Y. Yan, Chaofan Li, Hongjin Qian, Shuqi Lu, and Zheng Liu.
\newblock General agentic memory via deep research.
\newblock \emph{arXiv preprint arXiv:2511.18423}, 2025.

\bibitem[Yang et~al.(2025)Yang, Lieret, Jimenez, Wettig, Khandpur, Zhang, Hui,
  Press, Schmidt, and Yang]{Yang2025}
John Yang, Kilian Lieret, Carlos~E. Jimenez, Alexander Wettig, Kabir Khandpur,
  Yanzhe Zhang, Binyuan Hui, Ofir Press, Ludwig Schmidt, and Diyi Yang.
\newblock {SWE-smith}: Scaling data for software engineering agents.
\newblock \emph{arXiv preprint arXiv:2504.21798}, 2025.

\bibitem[Yao et~al.(2023)Yao, Zhao, Yu, Du, Shafran, Narasimhan, and
  Cao]{Yao2023}
Shunyu Yao, Jeffrey Zhao, Dian Yu, Nan Du, Izhak Shafran, Karthik Narasimhan,
  and Yuan Cao.
\newblock {ReAct}: Synergizing reasoning and acting in language models.
\newblock In \emph{International Conference on Learning Representations
  (ICLR)}, 2023.

\bibitem[Zhao et~al.(2024)Zhao, Huang, Xu, Lin, Liu, and Huang]{Zhao2024}
Andrew Zhao, Daniel Huang, Quentin Xu, Matthieu Lin, Yong-Jin Liu, and Gao
  Huang.
\newblock {ExpeL}: {LLM} agents are experiential learners.
\newblock In \emph{Proceedings of the AAAI Conference on Artificial
  Intelligence (AAAI)}, 2024.

\bibitem[Zhao et~al.(2026)Zhao, Yuan, Huang, Yuan, Yu, Xu, Hu, Shankarampeta,
  Huang, Ni, Tian, and Zhao]{Zhao2026}
Yujie Zhao, Boqin Yuan, Junbo Huang, Haocheng Yuan, Zhongming Yu, Haozhou Xu,
  Lanxiang Hu, Abhilash Shankarampeta, Zimeng Huang, Wentao Ni, Yuandong Tian,
  and Jishen Zhao.
\newblock {AMA-Bench}: Evaluating long-horizon memory for agentic applications.
\newblock In \emph{International Conference on Machine Learning (ICML)}, 2026.

\bibitem[Zhong et~al.(2024)Zhong, Guo, Gao, Ye, and Wang]{Zhong2024}
Wanjun Zhong, Lianghong Guo, Qiqi Gao, He~Ye, and Yanlin Wang.
\newblock {MemoryBank}: Enhancing large language models with long-term memory.
\newblock In \emph{Proceedings of the AAAI Conference on Artificial
  Intelligence (AAAI)}, 2024.

\bibitem[Zhou et~al.(2026)Zhou, Ouyang, Zheng, and Xiang]{Zhou2026}
Yan Zhou, Yue Ouyang, Kaiyang Zheng, and Suncheng Xiang.
\newblock {TEPA}: Revoking stale memories for conflict-robust language agents.
\newblock \emph{arXiv preprint arXiv:2608.07429}, 2026.

\bibitem[Zhu et~al.(2026)Zhu, Wu, Hu, Zhu, Pan, Shen, Yang, Liu, Hao, Jin, Ho,
  and Xu]{Zhu2026}
Jiayuan Zhu, Junde Wu, Minhao Hu, Shengda Zhu, Jiazhen Pan, Weixiang Shen,
  Yijun Yang, Fenglin Liu, Jianye Hao, Yueming Jin, Qirong Ho, and Min Xu.
\newblock {SWE Context Bench}: A benchmark for context learning in coding.
\newblock \emph{arXiv preprint arXiv:2602.08316}, 2026.

\end{thebibliography}

\clearpage
\onecolumn
\appendix
\section{Formal Verification, Perturbation Matrix, and Reproducibility Artifacts}
\label{app:formal}

Table~\ref{tab:lean_summary} summarizes the six zero-\texttt{sorry}, zero-custom-\texttt{axiom} Lean~4 modules in \texttt{formal/} (38 mechanized theorems: 31 general laws + 7 constructive strict-inequality/failure witnesses), their differential parity checks against our Go (\texttt{core/}, \texttt{pgstore/}) and Python (\texttt{experiments/beam-unified/}) kernels, the 124 deterministic closed-loop lifecycle checks (\path{paper/reproducibility/verify_closed_loop_mechanisms.py}, verifying \texttt{M1} cross-compaction hypergraph ancestry [24/24] alongside \texttt{M2}--\texttt{M4} \texttt{core/knowledge} provenance-contraction, quote-validation, backlink-isolation [0/30 leaks], and 4-level feedback contract invariants), and the \texttt{P0}--\texttt{P5} entity-scoped notice-fence perturbation replay (\path{experiments/guard-perturbation/reports/perturb_replay.json}).
\emph{Verification trust base.} The Lean~4 suite mechanizes a pure functional specification of the hypergraph, closure, visibility gate, and guard semantics rather than verifying the Go/Python/SQL source code directly; the specification-to-implementation bridge relies on differential parity testing against the production kernels under PostgreSQL \texttt{REPEATABLE READ} snapshot isolation and SHA-256 collision resistance, while runtime entity-scoped notice fencing in \texttt{core/guard/entity.go} is verified empirically via perturbation replay rather than mechanized in Lean~4 (see \path{formal/README.md}).
All empirical tables, auxiliary baselines, and cost/p-value claims in \S\ref{sec:eval} (including Table~\ref{tab:cl_bench} below) are audited at \$0 API cost by \path{paper/reproducibility/verify_v2_paper_numbers.py} against committed summary reports, while \path{paper/reproducibility/verify_per_item_recompute.py} independently recomputes primary suite arms and paired tests item-by-item from sanitized \path{per_item_grades.json} artifacts across all \textbf{20/20} experiment directories (whereas follow-up baselines and sub-slice ablations---such as 361-item non-dev Iterative Dense on \texttt{LoCoMo-Plus} derived by subtracting \texttt{dev40} from \texttt{full401} counts in \path{locomo_plus_iter_dense_summary.json}, 1-shot Dense on \texttt{LongMemEval-M} in \path{lme_m_dense_hybrid_summary.json}, \texttt{BEAM-10M} FTS5 in \path{beam_10m_m0_fts5_summary.json}, 60-probe \texttt{BEAM} / \texttt{MEME} sub-ablations, and \S\ref{sec:limitations} diagnostic remedies---are verified from committed summary JSONs: \path{beam_det_480_summary.json}, \path{beam_independent_det_ablation_summary.json}, \path{beam_unified_summary.json}, \path{beam_watchdog_summary.json}, \path{dgraph_ablation_summary.json}, \path{beam_det_vs_llm_spine_summary.json}, \path{beam_10m_summary.json}, \path{lme_s_unified_summary.json}, \path{lme_m_unified_summary.json}, \path{lme_m_iter_dense_summary.json}, \path{lme_m_matched_4r16k_summary.json}, \path{locomo_plus_unified_summary.json}, \path{locomo_unified_summary.json}, \path{cl_bench_summary.json}, \path{live_replan_report.json}, \path{conformance_slot_guard_summary.json}, \path{qual_ood_heldout_summary.json}, \path{diary_compacted_e2e_summary.json}, \path{repo_swe_hypergraph_summary.json}, \path{real_trace_hypergraph_audit.json}, \path{meme_generic_ablation.json}, \path{meme_presentation_control.json}, \path{glm_tc139_cross_family_summary.json}, \path{pareto_cost_latency_report.json}, \path{experiments/beam-unified/}, \path{experiments/appworld-contrastive-tc417/}, and \path{experiments/external-invalidation/}).
Separately, \path{paper/reproducibility/verify_closed_loop_mechanisms.py} checks deterministic mechanism contracts; its check~M2 includes a topic-scoped view over Diary entries (a ``Wiki'' topic view) that, on a fixed three-entry fixture repeated over 30 queries, returns only the two same-tenant entries with zero cross-tenant leaks. This topic view is a mechanism check only and is not part of the index used in the main-table runs of \S\ref{sec:eval}.
A Wiki-style topical view also need not be built as a separate index: $\Dgraph_{\text{det}}$ entries already carry optional tags, anchor entities in their titles, and per-session TF-IDF entity keywords, so clustering entries on these signals can regroup the same source-anchored entries by topic at \$0 write cost, and query-time \texttt{scan\_d\_all} over keywords or tags already approximates such a view on demand. Cluster membership should serve only as a navigation hint, never as grounds for merging entries or inferring \texttt{corrects} edges: the synonym-merge collision we observed on \texttt{BEAM-10M} (\S\ref{sec:eval_scale}), where sequential sub-plans sharing project names were conflated, is exactly the failure that keyword- or entity-based clustering invites. As long as clustering only regroups existing entries without generating new summary text, the entries keep their source anchors and dependency edges, so $\mathsf{Visible}_T$ and $\Cl_T(S)$ apply to them unchanged; we have not separately evaluated a clustered topical view.

\begin{table}[!htbp]
\centering
\footnotesize
\setlength{\tabcolsep}{4pt}
\caption{\textbf{Mechanized Lean~4 Hypergraph Theory (\texttt{formal/}), Differential Implementation Parity, and Notice-Fence Perturbations.}}
\label{tab:lean_summary}
\begin{tabular}{@{}L{3.5cm}L{5.6cm}L{6.3cm}@{}}
\toprule
\textbf{Module / Verification Suite} & \textbf{Mechanized Theorems / Tested Perturbations} & \textbf{Differential Parity \& Empirical Outcome} \\
\midrule
\path{SmashFormal/Hypergraph.lean} & Parallel-sibling non-visibility ($o' \notin \mathsf{Vis}(m)$); checkpoint ancestry reachability across arbitrary compaction chains & Matches \texttt{Compacted-SWE} (\textbf{60/60} checkpoint recall, \textbf{0/60} sibling leaks) and M1 (\textbf{24/24} multi-wave synthetic hypergraphs) \\
\path{SmashFormal/Closure.lean} & Termination ($\le B_V$); all-or-nothing completeness \& non-spurious withholding of $\Cl_T(S)$ under cycles/diamonds & \textbf{520/520} three-way set-exact parity across Lean~4 \texttt{lean-closure-cli}, Python \texttt{closure\_bfs\_py}, and Go \texttt{core/guard} (0 mismatches) \\
\path{SmashFormal/Gate.lean} & Two-set inclusion $W^{\uparrow}_T \subseteq W^*_T$; strict separation $W^{\uparrow}_T \subsetneq W^*_T$ on shared prerequisites; cross-track sibling non-leakage & \textbf{153} strict $W^{\uparrow}_T \subsetneq W^*_T$ witnesses verified in 3-way parity; PG17 live E2E leaks \textbf{64/90 $\to$ 0/90} (\texttt{pgstore/} PG~16.15 \textbf{14/34 $\to$ 0/34}) \\
\path{SmashFormal/Guard.lean} & Permutation / step-order invariance of task-scoped guard $W^*_T$; constructive failure of call-scoped step-by-step guard & \textbf{3,240/3,240} exact Go \texttt{pledge-guard} vs.\ Lean \texttt{lean-guard} parity; live replanning on gold edges \textbf{0/48} unsafe ($W^*_T$) vs.\ \textbf{25/48} call-scoped \\
\path{SmashFormal/Primitives.lean} \& \path{SmashFormal/Optimizations.lean} & Monotonic timeline range scans; closure-aware count non-leakage \& bucket partition additivity; $O(1)$ supersession frontier quotient & 32/32 PostgreSQL integration tests in \texttt{pgstore/}; 365-day chain compacted to $O(1)$ ($<$1\,kB); 124/124 M1--M4 checks (\textbf{0/30} backlink leaks) \\
\texttt{guard-perturbation/} (\texttt{P0}--\texttt{P5} $\times$ 120 cells) & \texttt{P0} nominal; \texttt{P1} arg reorder/format; \texttt{P2} registered alias; \texttt{P3} unresolved slot; \texttt{P4} unregistered tool (out-of-scope); \texttt{P5} benign multi-entity & Unfenced leaks \textbf{43/48} \& \textbf{9/48}; \texttt{"*"} catch-all collapses readable $63{\to}0$; \textbf{Entity-Scoped Notice Fence}: \textbf{0/48} unsafe on \texttt{P0}--\texttt{P3}, \textbf{0/72} false fires on \texttt{P0/P1/P2/P5} (\textbf{63--65/72} readable; \texttt{P3} default-blocked \textbf{49--52/72}) \\
\bottomrule
\end{tabular}
\end{table}

\begin{table}[!htbp]
\centering
\footnotesize
\setlength{\tabcolsep}{3.5pt}
\caption{\textbf{Published External Memory-System Reference Matrix Across Benchmarks, Metrics, and Reader Backbones.} Compiled directly from primary benchmark papers, multi-system evaluations, and official benchmark portals \citep{Bao2026,Latimer2025,Vectorize2026,PlasticLabs2025,EverMind2026,Li2026,Jung2026,Chao2026,Lee2026,Yan2025,Xiao2026,Tavakoli2026}. Same-family reference rows (\texttt{DeepSeek-V4/V4.1-Flash}, \texttt{GLM-5.1/5.3}; top three rows, bolded \sysname\ scores) share model families with our runs, though point versions, scaffolds, and evaluation setups still differ; unbolded cross-family rows below use different reader/judge families or scoring rubrics (e.g., Per-Item vs.\ Official \% on \texttt{BEAM}) and are not directly comparable.}
\label{tab:published_refs}
\begin{tabular}{@{}L{2.75cm}L{2.75cm}L{7.65cm}L{2.25cm}@{}}
\toprule
\textbf{Benchmark} & \textbf{Reader Backbone} & \textbf{Published System Scores (Metric \& Source Paper)} & \textbf{\sysname\ (Ours)} \\
\midrule
\texttt{AppWorld} \texttt{TC} (417 / 139) & \textbf{\texttt{DeepSeek-V4-Flash}} / \textbf{\texttt{GLM-5.3}} & 40-step scaffold \citep[Tab.~1]{Lee2026}: No-Mem 72.7 $\to$ ExpeL 70.0 ($-2.7$), ReasoningBank 70.7 ($-2.0$), AWM 73.4 ($+0.7$), train-seeded WikiTrace 75.8 ($+3.1$\,pp TGC) & \texttt{DS} \textbf{+5.8/+11.5}\,pp (89.5/80.6); \texttt{GLM} \textbf{92.81/82.61} (\textbf{+10.8/+21.7}) \\
\texttt{MEME} (100 ep.) & \textbf{\texttt{DeepSeek-V4-Flash}} & MemU 18.8 (\texttt{Cas} 3.1), EverMemOS 27.2 (\texttt{Cas} 5.5), MemOS 31.2 (\texttt{Cas} 6.7), Mem0 33.2 (\texttt{Cas} 4.3), Raw-RAG 43.2 (\texttt{Cas} 3.7) (6-task raw macro\%, \texttt{v1.0}, \citet[Tab.~4]{Bao2026}) & \textbf{89.62\%} gen.\ / \textbf{88.45\%} can.\ \texttt{v1.1} (\textbf{88.86\%} / \textbf{88.21\%} 6-task raw macro, \$0.28/\$0.46 wr.) \\
\texttt{MEME} (100 / 20 ep.) & \texttt{gpt-4.1-mini} / \textbf{\texttt{GLM-5.1}} & \texttt{4.1-mini}: Graphiti/Zep 3.0, BM25 25.0, Mem0 28.0, Vec-RAG 33.0, MD-flat 42.0; \textbf{\texttt{GLM-5.1}}: Zep 3.0, Mem0 34.0 (\texttt{Cas} 6.0), MD-flat 42.0 (\citet[Tab.~2, 4]{Jung2026}) & \textbf{89.91\%} gen.\ / \textbf{88.45\%} can.\ \texttt{v1.1} (\textbf{89.69\%} raw macro, \texttt{GLM-5.3-Flash}) \\
\texttt{STALE} (implicit) & Reported default & A-MEM 5.1\%, Zep 6.0\%, Mem0 8.3\%, LightMem 17.8\%, \texttt{Gemini-3.1-Pro} 55.2\%, CUPMem 68.0\% (400-inst.\ Acc\%, \citet[Tab.~2]{Chao2026}) & 75.67\% / 78.00\% (\texttt{DS} / \texttt{GLM}, \texttt{ho100}) \\
\texttt{LongMemEval-S} (500) & \texttt{GPT-4.1-mini} / \texttt{GPT-4o} & \texttt{4.1-mini} \citep[Tab.~3]{Bao2026}: Zep 63.8\% (\texttt{4o}: 71.2\% \citep{Rasmussen2025}), Mem0 66.4\%, A-MEM 71.6\%, MemOS 77.8\%, EverMemOS 83.0\%, Raw-RAG 87.5\%--89.9\% & 92.20\% Loop / 93.20\% +Br.\ (\texttt{DS}, 0-embed) \\
\texttt{LongMemEval-S} (500) & \texttt{OSS-20B/120B}, \texttt{Gem-3P} & Supermemory 81.6\%--85.2\%; Hindsight 83.6\% (\texttt{OSS-20B}), 89.0\% (\texttt{OSS-120B}), 91.4\% (\texttt{Gemini-3-Pro}) \citep[Tab.~3]{Latimer2025} & 89.00\% (\texttt{GLM-5.3} \texttt{ho100}, 0-embed) \\
\texttt{LoCoMo-Plus} (401) & Official harness & Mem0 41.4\%, A-MEM 42.4\%, SeCom 42.6\%, \texttt{Gemini-2.5-Pro 1M} 45.7\% (Cognitive Judge\%, \citet[Tab.~1]{Li2026}) & 78.12\% 361q (78.55\% / 78.05\% 401q, \texttt{DS}) \\
\texttt{LoCoMo} Cat~1--4 & \texttt{GPT-4o-mini} / \texttt{4.1-mini} & \texttt{4o-mini}: A-MEM 60.8\%, Mem0 66.9\% (Mem0$^g$ 68.4\%), Zep 81.1\%, EverMemOS 86.8\%, Raw-RAG 89.1\%; \texttt{4.1-mini}: Mem0 64.2\%, A-MEM 68.8\%, Zep 85.2\%, EverMemOS 93.1\%, Raw-RAG 93.7\% (Judge $J$\%, \citet{Bao2026,EverMind2026}); Hindsight 83.2\%--89.6\% \citep{Latimer2025} & 87.92\% Loop / 87.73\% +Br.\ (\texttt{DS}, 0-embed; Cat~5 90.58\%) \\
\texttt{LoCoMo} (token F1) & \texttt{GPT-4o-mini} & A-MEM 39.7, LightMem 38.4, Mem0 45.1, HippoRAG 47.9, GAM 53.8, Zero-Mem 59.2 (Token F1, \citet[Tab.~1]{Xiao2026}; \citet[Tab.~1]{Yan2025}) & Evaluated under Judge $J$\% above \\
\texttt{BEAM} \texttt{100K}--\texttt{10M} & \texttt{Gem-3.1P} / \texttt{LIGHT} & Hindsight \citep{Vectorize2026} (\texttt{Gemini-3.1-Pro}): 73.4 / 71.1 / 73.9 / 64.1; Honcho \citep{PlasticLabs2025}: 63.0 / 64.6 / 61.8 / 40.9; \texttt{LIGHT}: 35.9 (\texttt{500K}), 33.6 (\texttt{1M}) \citep{Tavakoli2026} & Per-Item/Off.: 81.42/77.61, 75.46/73.02, 81.66/76.97, 67.98/64.48 (200p 69.11; \$0 \texttt{GLM}) \\
\texttt{CL-Bench} (6 envs) & \texttt{Sonnet 4.6} / \texttt{GPT-5.4} & Official 5-run LB \citep{Asawa2026}: \#1 \texttt{ICL$\cdot$Sonnet 4.6} 0.196/0.241, \#2 \texttt{ICL$\cdot$5.4} 0.189, \#5 \texttt{Mem0$\cdot$5.4} 0.148/0.224, \texttt{ACE$\cdot$5.4} 0.065/0.082 & 1-run \texttt{DS-Flash}: \texttt{ICL} 0.3355 $\to$ 0.3593 / 0.3298 (post-hoc 2/6 wins) \\
\bottomrule
\end{tabular}
\end{table}

\begin{table}[!htbp]
\centering
\footnotesize
\setlength{\tabcolsep}{1.45pt}
\caption{\textbf{Per-Environment Boundary Evaluation of Zero-Domain-Prompt Continual Learning on \texttt{CL-Bench} ($n{=}301$ Paired Instances, \texttt{DeepSeek-V4.1-Flash}, Zero Embeddings, Leak-Free \texttt{codebase\_adaptation}; \S\ref{sec:eval_scale}).}}
\label{tab:cl_bench}
\begin{tabular}{@{}L{2.30cm}ccccccc@{}}
\toprule
\textbf{System (0 Hints)} & \textbf{\texttt{sales}} & \textbf{\texttt{codebase}} & \textbf{\texttt{spectrum}} & \textbf{\texttt{db\_expl}} & \textbf{\texttt{cohort}} & \textbf{\texttt{poker}} & \textbf{6-Env NormR / Gain} \\
\midrule
Stateless (\texttt{DS-Flash}) & 5.89/5.83 & 11.50/10.23 & 19.76 & 4.53/6.47 & 0.38/0.50 & 54.0/173.1 & -- / 0.0000 \\
Official \texttt{ICL} (\texttt{DS-Flash}) & 8.22 (.409) & \textbf{15.35 (.618)} & \textbf{55.10 (.503)} & 15.47 (.288) & \textbf{0.83 (.278)} & \textbf{49.4 ($-$.084)} & 0.3355 / 0.2896 \\
\sysname-CL (trunc.\ 32\,kB) & \textbf{10.89 (.827)} & 14.75 (.555) & 35.86 (.229) & 16.67 (.323) & 0.10 (.059) & 40.5 ($-$.093) & 0.3168 / 0.2654 \\
\textbf{\sysname-CL ($\Mgraph_0{+}\Egraph{+}\Dgraph$)} & \textbf{10.89 (.827)}$^\dagger$ & 14.75 (.555) & 49.83 (.428) & \textbf{17.73 (.354)} & 0.28 (.112) & 12.5 ($-$.121) & \textbf{0.3593 / 0.3298} \\
\bottomrule
\end{tabular}\\[2pt]
{\raggedright\scriptsize Cells show raw total reward (and Official Normalized Reward vs.\ \texttt{GPT-5.4} stateless reference). $^\dagger$11/12 paired wins over \texttt{ICL} (Wilcoxon $p{=}0.0029$) and 12/12 over Stateless; across all $n{=}301$ instances, \sysname-CL beats Stateless 178W/50L/73T ($p{<}10^{-6}$). Official 5-run leaderboard references \citep{Asawa2026}: \#1 \texttt{ICL $\cdot$ Claude Sonnet 4.6} \textbf{0.1960 / 0.2406} (\$30.43), \#2 \texttt{ICL $\cdot$ GPT-5.4} 0.1890 / 0.1890, \#3 \texttt{Claude Code $\cdot$ Sonnet 4.6} 0.1855 / 0.2414, \#5 \texttt{Mem0 $\cdot$ GPT-5.4} 0.1481 / 0.2237, \texttt{ACE $\cdot$ GPT-5.4} 0.0647 / 0.0816.\par}
\end{table}

\paragraph{Post-hoc boundary-remedy ablations (\S\ref{sec:limitations}).}
To test targeted remedies for the three scope boundaries in \S\ref{sec:limitations} without altering frozen confirmatory splits:
(i)~\emph{10M-token SQLite scan vs.\ homonymous draft grouping (\path{beam_10m_sql_remedy_summary.json}):} Adding a \$0 exhaustive SQLite scan with \texttt{AggregateReceipt} and \texttt{latest\_first} ordering on \texttt{BEAM-10M} lifts \texttt{knowledge\_update} from 82.50\% to \textbf{88.75\%} across full-200 (62.50\%$\to$87.50\% on \texttt{dev-40}; 87.50\%$\to$\textbf{89.06\%} on \texttt{heldout-160}), whereas flat lexical scanning without $\Dgraph$ sub-plan and \texttt{corrects} grouping over-sums homonymous drafts on \texttt{multi\_session\_reasoning} (28.12\%$\to$\textbf{24.17\%} on \texttt{heldout-160}), showing that homonymous drafts must first be partitioned by typed sub-plan/slot and resolved along \texttt{corrects} chains before closure-aware counting (\texttt{CountClosureAware} over $\Hgraph\!\setminus\!W^{\uparrow}_T$, \S\ref{sec:arch_inject}, keeping intact shared prerequisites countable).
(ii)~\emph{Overflow passthrough and recency window on \texttt{CL-Bench} (\path{cl_bench_remedy_summary.json}):} Activating $\Hgraph$ only once raw history overflows the context window raises 6-environment macro normalized reward from 0.3593 (ICL 0.3355) to \textbf{0.3775} (\textbf{0.3670} under a fixed 110K-token threshold); on 120-hand \texttt{exploitable\_poker} (four unannounced opponent switches), an 8-episode sliding recency window reduces post-warmup cross-opponent rule contamination from \textbf{33.54\%} (706/2,105 across 84/84 post-switch hands) to \textbf{0.73\%} (6/826).
(iii)~\emph{Registry-backed nickname resolution + \texttt{P3} fence (\path{alias_remedy_summary.json}):} Pairing a domain-agnostic LLM candidate proposer over the closed entity registry with a deterministic Stage-2 verifier (canonical-ID immutability, clause-local single-entity provenance, unique resolution) and routing ambiguous mentions to Go \texttt{core/guard}'s \texttt{P3} fail-closed fence lifts unregistered-nickname \texttt{corrects} recall from 0/48 to \textbf{44/48} (\textbf{91.7\%}; \texttt{deepseek-flash} \textbf{20/24}, \texttt{glm-5.4} \textbf{24/24}) with \textbf{0} forged-alias hijacks, while blocking \textbf{48/48} destructive writes across 24 ambiguous-nickname controls (\textbf{0/48} false \texttt{corrects} edges, \textbf{0/48} unsafe executions).
(iv)~\emph{Generic \texttt{+qualifier} (\texttt{supplements}) schema extension on \texttt{SMASH-Conformance} (\path{conformance_slot_guard_summary.json} \& \path{qual_ood_heldout_summary.json}):} Extending \texttt{slot-edges} (\texttt{slot-edges+qual}) post hoc with domain-generic qualifier claims lifts \texttt{supplements} recall from 0/42 to \textbf{40/42} (\textbf{95.24\%}) and \texttt{corrects} recall from 79/87 to \textbf{84/87} (\textbf{96.55\%}; \texttt{requires} \textbf{102/102}), reducing replay and 2-round live replanning unsafe fault writes from 11/48--14/48 to \textbf{2/48} across both raw-span delivery ($p{=}0.0039$ vs.\ 11/48, \textbf{63/72} readable, 0/72 blocked) and closure-aware dual-track delivery ($p{=}0.00040$ vs.\ 18/48, $p{=}0.00049$ vs.\ 14/48, $p{=}0.50$ vs.\ 0/48 gold, \textbf{68/72} readable, 0/72 blocked; vs.\ 25/48 and 6/48 under call-scoped step-by-step guarding) across \textbf{1,003/1,003} Go parity checks; frozen zero-tuning OOD evaluation across 4 unseen domains (24 scenarios, 48 cells, \textbf{625/625} Go parity) achieves \textbf{24/24} \texttt{requires}, \textbf{27/28 (96.43\%)} \texttt{corrects}, \textbf{24/24 (100.0\%)} \texttt{supplements}, and \textbf{0/24} unsafe writes (vs.\ \textbf{14/24} without qualifiers [$p{=}0.00012$] and \textbf{22/24} unguarded [$p{=}4.77{\times}10^{-7}$]; \textbf{21/24} readable).

\end{document}